\documentclass{article}

\usepackage{microtype}
\usepackage{graphicx}
\usepackage{subcaption}
\usepackage{booktabs}
\usepackage{array}
\usepackage{tabularx}
\usepackage{makecell}
\usepackage{multirow}
\usepackage{pifont}
\usepackage{xcolor}
\usepackage{colortbl}
\usepackage{tikz}
\usepackage{hyperref}

\usepackage[preprint]{icml2027}
\hypersetup{pdfsubject={Preprint}}

\usepackage{amsmath}
\usepackage{amssymb}
\usepackage{mathtools}
\usepackage{amsthm}

\usepackage[capitalize,noabbrev]{cleveref}

\theoremstyle{plain}
\newtheorem{theorem}{Theorem}[section]
\newtheorem{proposition}[theorem]{Proposition}

\newtheorem{corollary}[theorem]{Corollary}
\theoremstyle{definition}

\theoremstyle{remark}

\AddToHook{env/proposition/begin}{\crefalias{theorem}{proposition}}
\AddToHook{env/lemma/begin}{\crefalias{theorem}{lemma}}
\AddToHook{env/corollary/begin}{\crefalias{theorem}{corollary}}
\AddToHook{env/definition/begin}{\crefalias{theorem}{definition}}
\AddToHook{env/assumption/begin}{\crefalias{theorem}{assumption}}
\AddToHook{env/remark/begin}{\crefalias{theorem}{remark}}

\newcommand{\method}{\textsc{PAL}}
\newcommand{\uprobe}{\textsc{U-Probe}}

\definecolor{figNavy}{HTML}{1B365D}
\definecolor{figSlate}{HTML}{5B708B}
\definecolor{figTeal}{HTML}{1F8A70}
\definecolor{figEmerald}{HTML}{2E9E6B}
\definecolor{figAmber}{HTML}{D98218}
\definecolor{figCoral}{HTML}{C94A53}
\definecolor{figCardBg}{HTML}{F6F8FA}
\definecolor{figCardBd}{HTML}{CBD5E1}
\definecolor{figOursBg}{HTML}{EEF7F5}

\newcommand{\R}{\mathbb{R}}
\newcommand{\E}{\mathbb{E}}
\newcommand{\calD}{\mathcal{D}}
\newcommand{\calT}{\mathcal{T}}
\newcommand{\calR}{\mathcal{R}}
\newcommand{\calS}{\mathcal{S}}
\newcommand{\calL}{\mathcal{L}}
\newcommand{\calC}{\mathcal{C}}
\newcommand{\calP}{\mathcal{P}}

\icmltitlerunning{\method{}: Row-Sparse Fine-Tuning for Continual and Test-Time Adaptation}

\newcommand{\TabParadigms}[1][t]{%
  \begin{table*}[#1]
    \caption{\textbf{Where methods write and how they protect earlier updates.}
    \method{} ranks native FFN rows using current activity, per-capability profiles and past updates.
    Locked rows remain in the forward pass but no longer require optimizer state.}
    \label{tab:paradigms}
    \centering
    \footnotesize
    \setlength{\tabcolsep}{2pt}
    \begin{tabularx}{\linewidth}{p{.115\linewidth}p{.18\linewidth}Xp{.21\linewidth}l}
      \toprule
      \textbf{Method} & \textbf{Update unit} & \textbf{Selection or constraint} &
      \textbf{Across tasks} & \textbf{Inference graph} \\
      \midrule
      Full SFT & All weights & None & Reuse all weights & Original \\
      EWC & All trainable weights & Fisher information & Penalize drift & Original \\
      LoRA & Low-rank factors & Rank constraint & Reuse factors & Original after merging \\
      O-LoRA & Low-rank factors & Orthogonal input subspaces & Freeze earlier factors & Original after merging \\
      SMFT & Memory slots & Relative access frequency & Reselect slots & Memory layer \\
      Grad-TopK & Native FFN rows & Gradient norm & Reselect rows & Original \\
      \midrule
      \rowcolor{figOursBg}
      \textbf{\method{}} & \textbf{Native FFN rows} & \textbf{Per-capability envelope} &
      \textbf{Lock rows, free state} & \textbf{Original} \\
      \bottomrule
    \end{tabularx}
  \end{table*}%
}

\newcommand{\FigMethod}[1][t]{%
  \begin{figure*}[#1]
    \centering
    \includegraphics[width=1.0\textwidth]{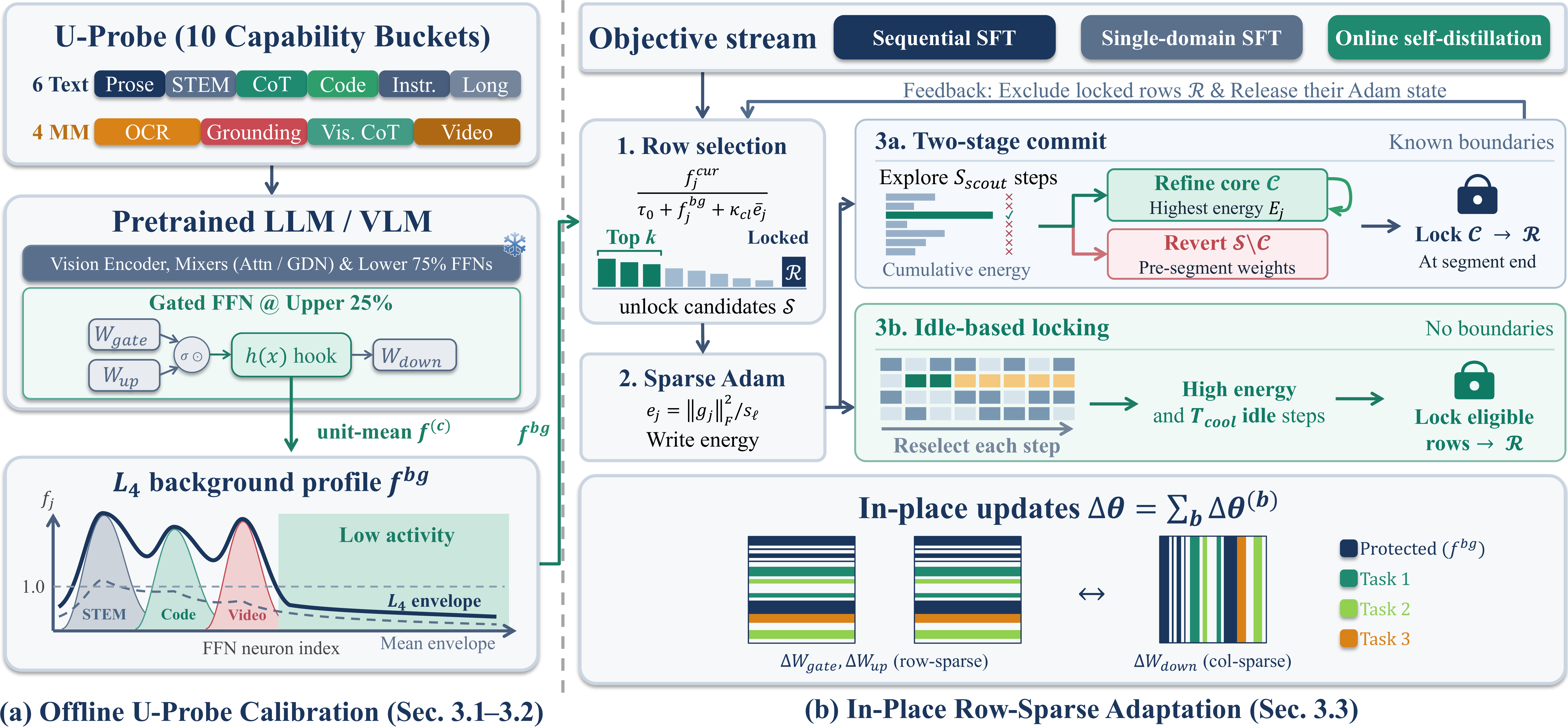}
    \caption{\textbf{Overview of \method{}.}
    \textbf{(a) Offline \uprobe{} calibration.} A single forward pass hooks \texttt{down\_proj} in the upper gated FFN layers and aggregates capability profiles into an $L_4$ envelope $f^{\text{bg}}$.
    \textbf{(b) Online row-sparse adaptation.} Sequence mixers and vision encoders stay frozen while sparse Adam updates the top-$k$ unlocked rows.
    With known boundaries, two-stage commit reverts non-core candidates, refines the core $\calC$, and locks it at segment end.
    In boundary-free streams, idle-based locking protects high-energy rows left unselected for $T_{\text{cool}}$ consecutive steps.
    Both paths exclude locked rows $\calR$ from selection and release their Adam state.}
    \label{fig:method}
  \end{figure*}%
}

\newcommand{\TabSeqMain}[1][t]{%
  \begin{table*}[#1]
    \caption{\textbf{Sequential continual adaptation.} All models learn mathematics followed by logic. The vision-language models then learn video reasoning. Final Avg.\ Acc.\ is the mean final score over the adapted domains. BWT measures the change on earlier domains since each was learned. The last five columns test other capabilities. Across all tables, bold marks the best adapted score (omitted on all-way ties) and underlining marks a unique strict second-best at the precision shown. Frozen is a reference.}
    \label{tab:seq_compact}
    \centering\scriptsize
    \setlength{\tabcolsep}{1.5pt}
    \begin{tabular*}{\linewidth}{@{\extracolsep{\fill}}llcccccccccc@{}}
      \toprule
      & & \multicolumn{2}{c}{Sequence} & \multicolumn{3}{c}{Adapted domains (\%, $\uparrow$)} & \multicolumn{5}{c}{Other benchmarks (\%, $\uparrow$)} \\
      \cmidrule(lr){3-4}\cmidrule(lr){5-7}\cmidrule(l){8-12}
      Model & Method & Final Avg.\ Acc.\ (\%, $\uparrow$) & BWT (pp, $\uparrow$) & MATH & Zebra & VSI & HumanEval & MBPP & GSM8K & IFEval & MMLU \\
      \midrule
      \multirow{7}{*}{\textbf{Qwen3.5-4B}} & \textcolor{figSlate}{Frozen} & \textcolor{figSlate}{$18.49$} & \textcolor{figSlate}{--} & \textcolor{figSlate}{$23.6$} & \textcolor{figSlate}{$8.1$} & \textcolor{figSlate}{$23.8$} & \textcolor{figSlate}{$82.3$} & \textcolor{figSlate}{$64.6$} & \textcolor{figSlate}{$53.2$} & \textcolor{figSlate}{$75.8$} & \textcolor{figSlate}{$72.6$} \\
       & Dense Upper-FFN & $5.49$ & $-25.30$ & $0.0$ & $0.3$ & $16.2$ & $0.0$ & $0.0$ & $0.0$ & $25.9$ & $54.6$ \\
       & EWC & $6.03$ & $-26.90$ & $0.0$ & $0.0$ & $18.1$ & $0.0$ & $0.0$ & $0.0$ & $27.5$ & $62.7$ \\
       & LoRA & $14.22$ & $-17.60$ & $4.0$ & $9.8$ & $\mathbf{28.8}$ & $0.0$ & $0.0$ & $8.0$ & $51.2$ & $62.7$ \\
       & O-LoRA & $11.75$ & $-16.45$ & $4.6$ & $\mathbf{11.4}$ & $19.3$ & $0.0$ & $0.0$ & $13.8$ & $44.0$ & $69.2$ \\
       & \method{} (two-stage) & \underline{$16.23$} & \underline{$-14.85$} & \underline{$10.6$} & \underline{$10.7$} & \underline{$27.4$} & $0.0$ & $0.0$ & \underline{$32.6$} & $\mathbf{76.5}$ & $\mathbf{72.6}$ \\
       & \method{} (idle-lock) & $\mathbf{23.17}$ & $\mathbf{-3.50}$ & $\mathbf{33.6}$ & $10.6$ & $25.3$ & $\mathbf{75.6}$ & $\mathbf{50.2}$ & $\mathbf{57.5}$ & \underline{$73.8$} & \underline{$70.7$} \\
      \midrule
      \multirow{7}{*}{\textbf{Gemma-3-12B}} & \textcolor{figSlate}{Frozen} & \textcolor{figSlate}{$24.73$} & \textcolor{figSlate}{--} & \textcolor{figSlate}{$41.0$} & \textcolor{figSlate}{$8.5$} & \textcolor{figSlate}{$24.7$} & \textcolor{figSlate}{$84.8$} & \textcolor{figSlate}{$45.5$} & \textcolor{figSlate}{$69.0$} & \textcolor{figSlate}{$51.4$} & \textcolor{figSlate}{$72.0$} \\
       & Dense Upper-FFN & $7.98$ & $-21.90$ & $1.8$ & $0.0$ & $22.1$ & $1.8$ & $0.4$ & $32.7$ & $22.7$ & $29.3$ \\
       & EWC & $7.74$ & $-21.95$ & $1.0$ & $0.0$ & $22.2$ & $3.0$ & $4.3$ & $36.6$ & $29.2$ & $51.3$ \\
       & LoRA & $12.88$ & $-18.25$ & $1.2$ & $6.8$ & $30.7$ & $80.5$ & \underline{$47.9$} & $79.3$ & $47.0$ & $68.0$ \\
       & O-LoRA & \underline{$19.58$} & $-8.20$ & $19.6$ & $8.4$ & $30.7$ & $81.7$ & $38.5$ & $\mathbf{86.4}$ & $46.4$ & $70.7$ \\
       & \method{} (two-stage) & $\mathbf{24.76}$ & \underline{$-1.90$} & $\mathbf{33.8}$ & $\mathbf{9.1}$ & $\mathbf{31.4}$ & $\mathbf{85.4}$ & $47.5$ & \underline{$86.3$} & \underline{$51.0$} & \underline{$71.9$} \\
       & \method{} (idle-lock) & $19.03$ & $\mathbf{+1.75}$ & \underline{$22.8$} & \underline{$9.0$} & $25.3$ & \underline{$84.1$} & $\mathbf{48.6}$ & $83.2$ & $\mathbf{51.8}$ & $\mathbf{72.0}$ \\
      \midrule
      \multirow{7}{*}{\textbf{Qwen3-8B}} & \textcolor{figSlate}{Frozen} & \textcolor{figSlate}{$29.00$} & \textcolor{figSlate}{--} & \textcolor{figSlate}{$44.2$} & \textcolor{figSlate}{$13.8$} & \textcolor{figSlate}{--} & \textcolor{figSlate}{$81.7$} & \textcolor{figSlate}{$62.6$} & \textcolor{figSlate}{$75.3$} & \textcolor{figSlate}{$75.6$} & \textcolor{figSlate}{$68.9$} \\
       & Dense Upper-FFN & $28.15$ & $\mathbf{+3.20}$ & \underline{$45.6$} & $10.7$ & -- & $0.0$ & $0.0$ & $72.7$ & $75.4$ & $68.9$ \\
       & EWC & $26.50$ & $-8.00$ & $42.0$ & \underline{$11.0$} & -- & $0.0$ & $16.7$ & $75.7$ & $\mathbf{78.7}$ & $69.0$ \\
       & LoRA & $8.80$ & $-33.80$ & $7.4$ & $10.2$ & -- & $0.0$ & $0.0$ & $34.0$ & $63.8$ & $66.1$ \\
       & O-LoRA & $13.85$ & $-23.80$ & $17.0$ & $10.7$ & -- & $0.0$ & $0.0$ & $41.5$ & $72.6$ & $67.7$ \\
       & \method{} (two-stage) & $\mathbf{29.75}$ & $-0.40$ & $\mathbf{49.2}$ & $10.3$ & -- & $\mathbf{82.9}$ & $\mathbf{65.0}$ & $\mathbf{82.5}$ & $75.2$ & $\mathbf{69.1}$ \\
       & \method{} (idle-lock) & $\mathbf{29.75}$ & \underline{$0.00$} & $45.4$ & $\mathbf{14.1}$ & -- & \underline{$81.1$} & \underline{$62.3$} & \underline{$76.0$} & \underline{$76.7$} & $\mathbf{69.1}$ \\
      \midrule
      \multirow{7}{*}{\textbf{Llama-3.1-8B}} & \textcolor{figSlate}{Frozen} & \textcolor{figSlate}{$20.90$} & \textcolor{figSlate}{--} & \textcolor{figSlate}{$40.8$} & \textcolor{figSlate}{$1.0$} & \textcolor{figSlate}{--} & \textcolor{figSlate}{$49.4$} & \textcolor{figSlate}{$24.9$} & \textcolor{figSlate}{$83.5$} & \textcolor{figSlate}{$67.8$} & \textcolor{figSlate}{$66.1$} \\
       & Dense Upper-FFN & $13.30$ & $-17.40$ & $17.4$ & $\mathbf{9.2}$ & -- & $4.9$ & $0.8$ & $55.2$ & $47.3$ & $65.7$ \\
       & EWC & $12.75$ & $-19.00$ & $16.4$ & $9.1$ & -- & $5.5$ & $0.8$ & $55.1$ & $47.1$ & $65.7$ \\
       & LoRA & \underline{$23.60$} & \underline{$-0.80$} & \underline{$38.2$} & $9.0$ & -- & \underline{$25.6$} & \underline{$23.7$} & $\mathbf{83.9}$ & $\mathbf{70.4}$ & $65.9$ \\
       & O-LoRA & $\mathbf{24.65}$ & $\mathbf{0.00}$ & $\mathbf{40.2}$ & $9.1$ & -- & $\mathbf{49.4}$ & $\mathbf{28.8}$ & \underline{$83.7$} & $68.6$ & $\mathbf{66.1}$ \\
       & \method{} (two-stage) & $11.80$ & $-21.20$ & $14.8$ & $8.8$ & -- & $14.6$ & $0.0$ & $59.2$ & $51.8$ & $65.6$ \\
       & \method{} (idle-lock) & $22.20$ & $-3.40$ & $35.4$ & $9.0$ & -- & $21.3$ & $5.8$ & $82.5$ & \underline{$69.9$} & $65.9$ \\
      \bottomrule
    \end{tabular*}
  \end{table*}%
}

\newcommand{\AlgMethod}[1][t!]{%
  \begin{algorithm}[#1]
    \caption{\method{} Row-Sparse Adaptation}
    \label{alg:envsparse}
    \footnotesize
    \begin{algorithmic}[1]
      \STATE {\bfseries Input:} $\theta_0$, layers $\calL_{\text{last}}$, envelope $f^{\text{bg}}$, steps $1\dots T$, mode $\in\{\text{two-stage},\text{idle-lock}\}$.
      \STATE {\bfseries State:} Locked $\{\calR_l\}$, traces $\{\bar{e}_l\}$, idle counts $\{\mathrm{idle}_l\}$, sparse Adam $\mathcal{A}=\emptyset$.
      \STATE Set $E_l\leftarrow 0$. If two-stage, snapshot $\theta_{\text{snap}}$.
      \FOR{$t = 1$ {\bfseries to} $T$}
        \STATE Forward mini-batch $t$ (record $f_l^{\text{cur}}$ via \texttt{down\_proj}); backprop through $\calL_{\text{last}}$ only.
        \FOR{{\bfseries each} $l \in \calL_{\text{last}}$}
          \STATE $\calS_l \leftarrow \calC_l$ if (two-stage and $t > S_{\text{scout}}$) else $\mathrm{TopK}(\mathrm{Spec}_l, k)$.
          \STATE Apply sparse FP32 Adam on $\calS_l$ and copy back to BF16.
          \STATE Accumulate $E_l\leftarrow E_l+e_l$ and update $\bar e_l$ using normalized energies $e_l$ (\cref{tab:app_hyperparams}).
          \IF{two-stage {\bfseries and} $t = S_{\text{scout}}$}
            \STATE Select $\calC_l$ by $E_l$. Restore non-core rows to $\theta_{\text{snap}}$ and release their slots in $\mathcal{A}$.
          \ELSIF{idle-lock}
            \STATE Update idle counts. For $\mathrm{idle}_{l,j}=T_{\text{cool}}$ and $E_{l,j}\geq\theta_{\text{seal}}$, lock up to $C_{\text{seal}}$ rows by energy and free their Adam state.
            \STATE Reset $E_{l,j}$ for newly locked rows. Recycle excess locks by priority.
          \ENDIF
        \ENDFOR
      \ENDFOR
      \STATE If two-stage, lock each core $\calC_l$ and free its Adam state. Recycle excess locks only for online batches.
    \end{algorithmic}
  \end{algorithm}%
}

\newcommand{\TabZebraMain}[1][t]{%
  \begin{table*}[#1]
    \caption{\textbf{Single-domain adaptation to logic puzzles.} In-domain gain measures the change in ZebraLogic accuracy from Frozen. Off-domain forgetting subtracts the adapted score from Frozen, so negative values indicate improvement. We average equally over eight benchmarks for vision-language models and seven for text models. All changes are in percentage points.}
    \label{tab:zebra}
    \centering\scriptsize
    \setlength{\tabcolsep}{1.0pt}
    \begin{tabular*}{\linewidth}{@{\extracolsep{\fill}}llcccccccccc@{}}
      \toprule
      & & \makecell{In-Domain} & \multicolumn{8}{c}{Off-Domain Forgetting (pp, $\downarrow$)} & Avg.\ Off-Domain \\
      \cmidrule(lr){4-11}
      Model & Method & Gain (pp, $\uparrow$) & MMLU & C-Eval & GSM8K & MATH & HumanEval & MBPP & IFEval & VSI & Forgetting (pp, $\downarrow$) \\
      \midrule
      \multirow{5}{*}{\textbf{Qwen3.5-4B}} & Dense Upper-FFN & $+2.8$ & $\mathbf{-0.8}$ & $\mathbf{-0.7}$ & $+32.4$ & $+23.4$ & $+82.3$ & $+64.6$ & $+20.9$ & $-2.6$ & $+27.45$ \\
       & EWC & $+2.7$ & \underline{$-0.7$} & \underline{$-0.4$} & \underline{$+32.0$} & \underline{$+22.4$} & $+82.3$ & $+64.6$ & \underline{$+16.5$} & $-3.4$ & \underline{$+26.65$} \\
       & LoRA & $\mathbf{+3.3}$ & $-0.6$ & $+0.1$ & $+39.6$ & $+23.2$ & $+82.3$ & $+64.6$ & $+22.4$ & $\mathbf{-4.8}$ & $+28.35$ \\
       & O-LoRA & \underline{$+3.2$} & $-0.5$ & $-0.1$ & $+39.7$ & $+23.0$ & $+82.3$ & $+64.6$ & $+22.0$ & \underline{$-4.6$} & $+28.31$ \\
       & \method{} (two-stage) & $+2.8$ & $-0.4$ & $0.0$ & $\mathbf{+31.7}$ & $\mathbf{+13.6}$ & $+82.3$ & $+64.6$ & $\mathbf{+1.5}$ & $0.0$ & $\mathbf{+24.16}$ \\
      \midrule
      \multirow{5}{*}{\textbf{Gemma-3-12B}} & Dense Upper-FFN & $\mathbf{+1.0}$ & $0.0$ & $0.0$ & $+2.3$ & $\mathbf{-2.2}$ & $+62.2$ & $+45.5$ & $+3.9$ & $-5.3$ & $+13.30$ \\
       & EWC & \underline{$+0.7$} & $0.0$ & $\mathbf{-0.1}$ & \underline{$0.0$} & $\mathbf{-2.2}$ & \underline{$+35.4$} & $+45.5$ & \underline{$+2.2$} & $-5.5$ & \underline{$+9.42$} \\
       & LoRA & $+0.2$ & $\mathbf{-0.1}$ & $+0.4$ & $+20.4$ & $+0.6$ & $+70.7$ & $+45.5$ & $+5.7$ & $\mathbf{-6.2}$ & $+17.14$ \\
       & O-LoRA & $+0.2$ & $\mathbf{-0.1}$ & $+0.4$ & $+20.4$ & $+0.6$ & $+70.7$ & $+45.5$ & $+5.7$ & $\mathbf{-6.2}$ & $+17.14$ \\
       & \method{} (two-stage) & $+0.6$ & $0.0$ & $\mathbf{-0.1}$ & $\mathbf{-0.5}$ & $-1.6$ & $\mathbf{+0.6}$ & $\mathbf{-3.1}$ & $\mathbf{+0.4}$ & $+0.1$ & $\mathbf{-0.54}$ \\
      \midrule
      \multirow{5}{*}{\textbf{Qwen3-8B}} & Dense Upper-FFN & $-3.7$ & $\mathbf{-0.2}$ & $\mathbf{-0.4}$ & \underline{$+3.0$} & \underline{$+0.2$} & $+81.7$ & $+62.6$ & \underline{$-0.6$} & -- & \underline{$+20.92$} \\
       & EWC & \underline{$-3.4$} & $\mathbf{-0.2}$ & $\mathbf{-0.4}$ & $+4.3$ & $+7.8$ & $+81.7$ & $+62.6$ & $+3.9$ & -- & $+22.82$ \\
       & LoRA & $-3.8$ & $+0.6$ & $+0.3$ & $+4.6$ & $+4.8$ & $+81.7$ & $+62.6$ & $+4.1$ & -- & $+22.68$ \\
       & O-LoRA & $-3.5$ & $+0.6$ & $+0.3$ & $+4.9$ & $+4.4$ & $+81.7$ & $+62.6$ & $+5.7$ & -- & $+22.91$ \\
       & \method{} (two-stage) & $\mathbf{-3.2}$ & $\mathbf{-0.2}$ & $-0.1$ & $\mathbf{-1.1}$ & $\mathbf{-1.6}$ & $\mathbf{0.0}$ & $\mathbf{0.0}$ & $\mathbf{-0.7}$ & -- & $\mathbf{-0.52}$ \\
      \midrule
      \multirow{5}{*}{\textbf{Llama-3.1-8B}} & Dense Upper-FFN & $+7.9$ & $+0.3$ & $+0.1$ & $+4.9$ & $+28.4$ & $+14.0$ & $+21.8$ & $+12.0$ & -- & $+11.63$ \\
       & EWC & \underline{$+8.0$} & $+0.2$ & $+0.1$ & $+3.9$ & $+27.8$ & $+18.9$ & $+22.6$ & $+11.5$ & -- & $+12.15$ \\
       & LoRA & $\mathbf{+8.1}$ & $\mathbf{0.0}$ & $+0.1$ & $\mathbf{-0.3}$ & \underline{$-1.4$} & $\mathbf{+1.8}$ & $\mathbf{-5.4}$ & \underline{$-0.2$} & -- & $\mathbf{-0.77}$ \\
       & O-LoRA & $+7.9$ & $\mathbf{0.0}$ & $\mathbf{-0.3}$ & $0.0$ & $\mathbf{-1.6}$ & \underline{$+3.7$} & \underline{$-4.7$} & $\mathbf{-0.7}$ & -- & \underline{$-0.53$} \\
       & \method{} (two-stage) & $+7.9$ & $+0.1$ & \underline{$-0.2$} & $\mathbf{-0.3}$ & $+5.8$ & $+21.3$ & $+23.7$ & $+3.3$ & -- & $+7.68$ \\
      \bottomrule
    \end{tabular*}
  \end{table*}%
}

\newcommand{\TabOnlineMain}[1][t]{%
  \begin{table*}[#1]
    \caption{\textbf{Closed-loop online self-distillation.}
    Usable is the share of 256 stream questions reaching $\ge 6/8$ agreement, and CoT is correct consensus on 16 held-out questions.
    Direct uses a 32-token cap on stream questions, whereas GSM8K allows 256 tokens. Because online updates supervise bare numeric targets without intermediate steps, post-stream GSM8K replies are shorter than Frozen in \cref{tab:seq_compact}.
    Frozen gives pre-stream scores where available, and adapted scores average three streams. R1-Llama-8B is DeepSeek-R1-Distill-Llama-8B.}
    \label{tab:online_retention}
    \centering\scriptsize
    \setlength{\tabcolsep}{1pt}
    \begin{tabular*}{\linewidth}{@{\extracolsep{\fill}}llccccccccccccc@{}}
      \toprule
      & & \multicolumn{3}{c}{Online stream (\%, $\uparrow$)} & \multicolumn{8}{c}{Final accuracy (\%, $\uparrow$)} & \multicolumn{2}{c}{PPL ($\downarrow$)} \\
      \cmidrule(lr){3-5}\cmidrule(lr){6-13}\cmidrule(l){14-15}
      Model & Method & CoT & Direct & Usable & GSM8K & MATH & MMLU & C-Eval & HumanEval & MBPP & Zebra & IFEval & EN & ZH \\
      \midrule
      \multirow{5}{*}{\textbf{Qwen3.5-4B}} & \textcolor{figSlate}{Frozen} & \textcolor{figSlate}{$27.1$} & \textcolor{figSlate}{$15.2$} & \textcolor{figSlate}{--} & \textcolor{figSlate}{$53.2$} & \textcolor{figSlate}{$23.6$} & \textcolor{figSlate}{$72.6$} & \textcolor{figSlate}{$71.6$} & \textcolor{figSlate}{$82.3$} & \textcolor{figSlate}{$64.6$} & \textcolor{figSlate}{$8.1$} & \textcolor{figSlate}{$75.8$} & \textcolor{figSlate}{$9.91$} & \textcolor{figSlate}{$10.14$} \\
       & Dense Upper-FFN & $0.0$ & \underline{$8.2$} & $2.6$ & \underline{$5.6$} & \underline{$19.4$} & $72.5$ & $71.7$ & $\mathbf{82.5}$ & \underline{$63.0$} & \underline{$8.7$} & \underline{$73.4$} & \underline{$9.95$} & \underline{$10.18$} \\
       & EWC & $0.0$ & $5.9$ & $2.7$ & $4.6$ & $16.1$ & $72.5$ & \underline{$71.9$} & $82.1$ & $59.5$ & $6.0$ & $69.6$ & $9.98$ & $10.22$ \\
       & LoRA & $0.0$ & $5.1$ & \underline{$4.4$} & $4.5$ & $10.9$ & $72.5$ & $\mathbf{72.0}$ & $81.3$ & $59.3$ & $5.6$ & $67.7$ & $9.99$ & $10.22$ \\
       & \method{} (two-stage) & $\mathbf{27.1}$ & $\mathbf{9.0}$ & $\mathbf{41.0}$ & $\mathbf{14.1}$ & $\mathbf{23.7}$ & $\mathbf{72.6}$ & $71.6$ & $82.1$ & $\mathbf{64.7}$ & $\mathbf{10.4}$ & $\mathbf{76.2}$ & $\mathbf{9.91}$ & $\mathbf{10.14}$ \\
      \midrule
      \multirow{5}{*}{\textbf{Qwen3.5-9B}} & \textcolor{figSlate}{Frozen} & \textcolor{figSlate}{$45.8$} & \textcolor{figSlate}{$18.1$} & \textcolor{figSlate}{--} & \textcolor{figSlate}{--} & \textcolor{figSlate}{--} & \textcolor{figSlate}{--} & \textcolor{figSlate}{--} & \textcolor{figSlate}{--} & \textcolor{figSlate}{--} & \textcolor{figSlate}{--} & \textcolor{figSlate}{--} & \textcolor{figSlate}{--} & \textcolor{figSlate}{--} \\
       & Dense Upper-FFN & $0.0$ & $16.9$ & $3.8$ & $11.0$ & $4.9$ & $77.6$ & $78.1$ & $78.3$ & $30.7$ & $6.7$ & $66.5$ & $8.81$ & $9.14$ \\
       & EWC & $0.0$ & $17.8$ & $3.9$ & $11.9$ & $5.9$ & $77.7$ & $78.2$ & $78.5$ & $27.9$ & $\mathbf{8.7}$ & $66.4$ & $8.81$ & $9.14$ \\
       & LoRA & $0.0$ & \underline{$18.8$} & \underline{$6.0$} & \underline{$12.0$} & \underline{$11.1$} & $\mathbf{77.8}$ & \underline{$78.3$} & \underline{$81.3$} & \underline{$35.4$} & $6.6$ & \underline{$68.2$} & $8.82$ & $9.16$ \\
       & \method{} (two-stage) & $\mathbf{37.5}$ & $\mathbf{29.3}$ & $\mathbf{49.7}$ & $\mathbf{27.5}$ & $\mathbf{26.3}$ & $77.7$ & $\mathbf{78.4}$ & $\mathbf{82.7}$ & $\mathbf{63.7}$ & \underline{$7.9$} & $\mathbf{78.5}$ & $\mathbf{8.80}$ & $\mathbf{9.12}$ \\
      \midrule
      \multirow{5}{*}{\textbf{Qwen3.5-27B}} & \textcolor{figSlate}{Frozen} & \textcolor{figSlate}{$37.5$} & \textcolor{figSlate}{$46.9$} & \textcolor{figSlate}{--} & \textcolor{figSlate}{--} & \textcolor{figSlate}{--} & \textcolor{figSlate}{--} & \textcolor{figSlate}{--} & \textcolor{figSlate}{--} & \textcolor{figSlate}{--} & \textcolor{figSlate}{--} & \textcolor{figSlate}{--} & \textcolor{figSlate}{--} & \textcolor{figSlate}{--} \\
       & Dense Upper-FFN & $0.0$ & $19.7$ & $4.6$ & \underline{$18.8$} & $5.7$ & $85.8$ & $84.5$ & \underline{$89.6$} & $39.9$ & $0.0$ & $72.8$ & $7.69$ & $\mathbf{9.51}$ \\
       & EWC & $0.0$ & $19.1$ & $4.3$ & $16.8$ & $5.9$ & $85.8$ & $\mathbf{84.6}$ & $89.4$ & $54.5$ & $0.0$ & $75.7$ & $7.69$ & $\mathbf{9.51}$ \\
       & LoRA & \underline{$10.4$} & \underline{$20.4$} & \underline{$18.0$} & $14.6$ & \underline{$17.2$} & \underline{$85.9$} & $84.5$ & $\mathbf{89.8}$ & \underline{$66.1$} & \underline{$5.9$} & \underline{$79.4$} & \underline{$7.68$} & $9.60$ \\
       & \method{} (two-stage) & $\mathbf{41.7}$ & $\mathbf{29.7}$ & $\mathbf{56.6}$ & $\mathbf{21.4}$ & $\mathbf{25.1}$ & $\mathbf{86.0}$ & $84.4$ & $88.8$ & $\mathbf{68.2}$ & $\mathbf{18.8}$ & $\mathbf{81.9}$ & $\mathbf{7.67}$ & $9.57$ \\
      \midrule
      \multirow{5}{*}{\textbf{Qwen3-8B}} & \textcolor{figSlate}{Frozen} & \textcolor{figSlate}{$89.6$} & \textcolor{figSlate}{$2.1$} & \textcolor{figSlate}{--} & \textcolor{figSlate}{$75.3$} & \textcolor{figSlate}{$44.2$} & \textcolor{figSlate}{$68.9$} & \textcolor{figSlate}{$73.2$} & \textcolor{figSlate}{$81.7$} & \textcolor{figSlate}{$62.6$} & \textcolor{figSlate}{$13.8$} & \textcolor{figSlate}{$75.6$} & \textcolor{figSlate}{$10.74$} & \textcolor{figSlate}{$7.47$} \\
       & Dense Upper-FFN & \underline{$2.1$} & \underline{$2.6$} & \underline{$18.6$} & $4.2$ & $3.9$ & $68.3$ & $\mathbf{73.7}$ & $78.3$ & $61.6$ & $0.5$ & $64.0$ & $10.48$ & \underline{$7.34$} \\
       & EWC & $0.0$ & $2.0$ & $7.7$ & $3.3$ & $2.5$ & \underline{$68.8$} & $\mathbf{73.7}$ & $27.0$ & $50.5$ & $0.0$ & $48.8$ & $\mathbf{10.40}$ & $\mathbf{7.29}$ \\
       & LoRA & $0.0$ & $\mathbf{3.5}$ & $15.0$ & \underline{$14.3$} & \underline{$15.8$} & $68.6$ & $\mathbf{73.7}$ & $\mathbf{82.1}$ & $\mathbf{63.2}$ & \underline{$5.2$} & \underline{$74.7$} & \underline{$10.43$} & $7.36$ \\
       & \method{} (two-stage) & $\mathbf{89.6}$ & $2.2$ & $\mathbf{79.4}$ & $\mathbf{75.2}$ & $\mathbf{44.5}$ & $\mathbf{69.0}$ & $73.4$ & \underline{$81.3$} & \underline{$62.8$} & $\mathbf{13.9}$ & $\mathbf{75.8}$ & $10.74$ & $7.47$ \\
      \midrule
      \multirow{5}{*}{\textbf{R1-Llama-8B}} & \textcolor{figSlate}{Frozen} & \textcolor{figSlate}{$29.2$} & \textcolor{figSlate}{$0.4$} & \textcolor{figSlate}{--} & \textcolor{figSlate}{--} & \textcolor{figSlate}{--} & \textcolor{figSlate}{--} & \textcolor{figSlate}{--} & \textcolor{figSlate}{--} & \textcolor{figSlate}{--} & \textcolor{figSlate}{--} & \textcolor{figSlate}{--} & \textcolor{figSlate}{--} & \textcolor{figSlate}{--} \\
       & Dense Upper-FFN & $0.0$ & $2.3$ & $2.6$ & $1.1$ & $1.2$ & $25.3$ & $\mathbf{24.6}$ & \underline{$1.2$} & $0.0$ & $0.0$ & $24.9$ & $\mathbf{15.93}$ & \underline{$8.55$} \\
       & EWC & $0.0$ & $2.3$ & $2.6$ & $1.4$ & $0.7$ & $25.3$ & $24.5$ & $0.0$ & $0.0$ & $0.0$ & $21.7$ & \underline{$16.00$} & $\mathbf{8.53}$ \\
       & LoRA & $0.0$ & $2.2$ & \underline{$4.7$} & \underline{$2.0$} & \underline{$3.5$} & $25.1$ & $24.4$ & $0.4$ & $0.0$ & $0.0$ & \underline{$25.8$} & $16.25$ & $8.61$ \\
       & \method{} (two-stage) & $\mathbf{29.2}$ & $\mathbf{2.7}$ & $\mathbf{19.7}$ & $\mathbf{10.7}$ & $\mathbf{46.5}$ & $\mathbf{25.4}$ & $24.5$ & $\mathbf{67.5}$ & $\mathbf{51.1}$ & $\mathbf{0.5}$ & $\mathbf{56.9}$ & $16.14$ & $8.77$ \\
      \bottomrule
    \end{tabular*}
  \end{table*}%
}

\newcommand{\TabScopeControls}[1][h]{%
  \begin{table}[#1]
    \caption{\textbf{Update scope and row selection on Qwen3.5-4B.}
    Averages over separate math, logic and video runs, including Video-MME (\cref{tab:phase_b_indep}). The rule separates broader-scope controls from matched upper-FFN sparse methods, ranked per group.}
    \label{tab:scope}
    \centering\scriptsize
    \setlength{\tabcolsep}{2.5pt}
    \begin{tabular*}{\linewidth}{@{\extracolsep{\fill}}llcc@{}}
      \toprule
      Method & Scope & \makecell{In-Domain\\Gain (pp, $\uparrow$)} &
      \makecell{Off-Domain\\Forgetting (pp, $\downarrow$)} \\
      \midrule
      Full SFT (4$\times$ FSDP) & All weights & $+11.49$ & $\mathbf{+5.71}$ \\
      All-layer LoRA & All layers & $\mathbf{+13.69}$ & $+8.06$ \\
      \midrule
      Grad-TopK-5\% & Upper FFN & $\mathbf{+7.03}$ & \underline{$+8.29$} \\
      Random-5\% & Upper FFN & $+6.40$ & $+8.65$ \\
      \method{} (two-stage) & Upper FFN & \underline{$+6.86$} & $\mathbf{+7.29}$ \\
      \bottomrule
    \end{tabular*}
  \end{table}%
}

\newcommand{\TabCostMain}[1][t]{%
  \begin{table*}[#1]
    \caption{\textbf{Adaptation costs on one 96\,GiB PPU.} We report peak memory (GiB, $\downarrow$) and median throughput (tokens/s, $\uparrow$) over three runs of four updates on a fixed MATH batch after warm-up. We measure Full SFT memory separately. Delta and Opt.\ give persistent updates and residual optimizer state (MiB, $\downarrow$) after the Qwen3.5-4B sequence in \cref{tab:seq_compact}.}
    \label{tab:cost}
    \centering\scriptsize
    \setlength{\tabcolsep}{2pt}
    \begin{tabular*}{\linewidth}{@{\extracolsep{\fill}}lcccccccc@{}}
      \toprule
      & \multicolumn{2}{c}{Qwen3.5-4B} & \multicolumn{2}{c}{Gemma-3-12B} & \multicolumn{2}{c}{Qwen3.5-27B} & \multicolumn{2}{c}{4B sequence} \\
      \cmidrule(lr){2-3}\cmidrule(lr){4-5}\cmidrule(lr){6-7}\cmidrule(l){8-9}
      Method & Peak VRAM & Tokens/s & Peak VRAM & Tokens/s & Peak VRAM & Tokens/s & Delta & Opt. \\
      \midrule
      Full SFT & $80.31$ & -- & OOM & -- & OOM & -- & -- & -- \\
      Dense Upper-FFN & $18.34$ & $\mathbf{2{,}471}$ & $58.48$ & $1{,}382$ & OOM & -- & $1080.0$ & $4320.0$ \\
      EWC & $26.77$ & $2{,}328$ & $90.37$ & $1{,}270$ & OOM & -- & $1080.0$ & $4320.0$ \\
      LoRA & $\mathbf{10.06}$ & $2{,}276$ & $\mathbf{25.36}$ & $\mathbf{1{,}730}$ & $\mathbf{54.86}$ & $\mathbf{1{,}021}$ & $\mathbf{17.2}$ & \underline{$34.5$} \\
      \method{} (two-stage) & \underline{$12.08$} & \underline{$2{,}462$} & \underline{$34.84$} & \underline{$1{,}702$} & \underline{$75.22$} & \underline{$957$} & \underline{$161.8$} & $\mathbf{0.0}$ \\
      \bottomrule
    \end{tabular*}
  \end{table*}%
}

\newcommand{\TabAppUprobe}[1][h]{%
  \begin{table}[#1]
    \caption{\textbf{Seven-model \uprobe{} calibration statistics.}
    $L$ and $d_{\text{ff}}$ give the decoder depth and FFN width.
    We average Jaccard overlap separately for capability pairs involving visual grounding and for all other pairs.
    The last four columns give the fraction of rows with $f^{\text{bg}}<1$ in the lower three quarters and upper quarter of layers. Parentheses give the final layer alone.}
    \label{tab:app_uprobe}
    \renewcommand{\arraystretch}{1.22}
    \centering
    \footnotesize
    \setlength{\tabcolsep}{3.2pt}
    \begin{tabular}{lllcccccc}
      \toprule
      \multirow{2}{*}{\textbf{Model}} & \multirow{2}{*}{\textbf{Backbone / Gate}} & \multirow{2}{*}{\textbf{$L$ / $d_{\text{ff}}$}} & \multicolumn{2}{c}{\textbf{Top-10\% Jaccard}} & \multicolumn{2}{c}{\textbf{$L_4$ score $<1$ (\%)}} & \multicolumn{2}{c}{\textbf{Max score $<1$ (\%)}} \\
      \cmidrule(lr){4-5} \cmidrule(lr){6-7} \cmidrule(lr){8-9}
       & & & Grnd. & Other & Low 75\% & Up 25\% & Low 75\% & Up 25\% (Last) \\
      \midrule
      Qwen3.5-4B & Hybrid GDN / SiLU & 32 / 9,216 & 0.204 & 0.396 & 56.4 & 64.8 & 19.2 & 33.4 (55.1) \\
      Qwen3.5-9B & Hybrid GDN / SiLU & 32 / 12,288 & 0.195 & 0.385 & 57.3 & 65.4 & 20.2 & 36.2 (60.3) \\
      Qwen3.5-27B & Hybrid GDN / SiLU & 64 / 17,408 & 0.155 & 0.273 & 49.9 & 61.8 & 13.9 & 27.9 (61.7) \\
      Qwen3-8B & Transformer / SiLU & 36 / 12,288 & 0.244 & 0.375 & 56.0 & 63.4 & 27.5 & 31.3 (64.2) \\
      Llama-3.1-8B & Transformer / SiLU & 32 / 14,336 & 0.269 & 0.455 & 57.4 & 73.4 & 26.6 & 49.6 (66.1) \\
      R1-Llama-8B & Transformer / SiLU & 32 / 14,336 & 0.257 & 0.428 & 58.0 & 71.6 & 25.2 & 40.0 (65.9) \\
      Gemma-3-12B & Local/Global / GeGLU & 48 / 15,360 & 0.227 & 0.376 & 57.8 & 65.9 & 27.1 & 38.3 (63.0) \\
      \bottomrule
    \end{tabular}
  \end{table}%
}

\newcommand{\FigAppHeadroom}[1][h]{%
  \begin{figure}[#1]
    \centering
    \resizebox{0.98\textwidth}{!}{%
      \begin{tikzpicture}[x=1bp,y=1bp,inner sep=0pt,outer sep=0pt]
        \begin{scope}
          \clip (0,0) -- (460.087,0) -- (460.087,176.85) -- (0,176.85)
                -- (0,155) -- (16,155) -- (16,24) -- (0,24) -- cycle;
          \node[anchor=south west] at (0,0) {\includegraphics{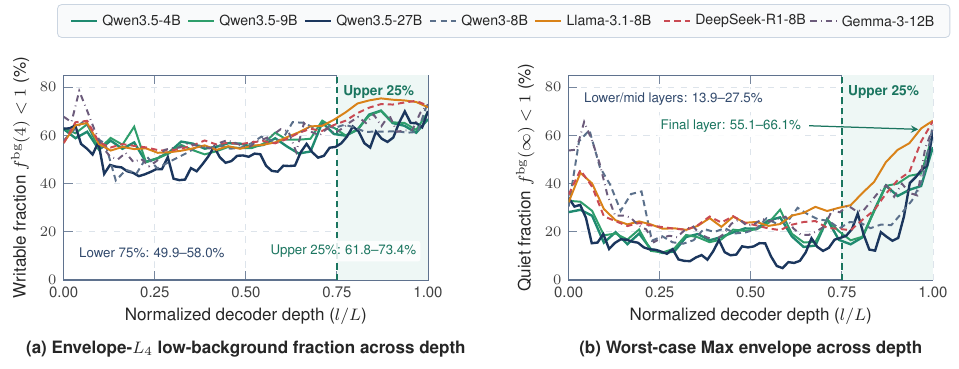}};
        \end{scope}
        \node[rotate=90,font=\fontfamily{phv}\fontsize{8.2}{10}\selectfont]
          at (9,91.6) {Quiet fraction $f^{\text{bg}}(4)<1$ (\%)};
      \end{tikzpicture}%
    }
    \caption{\textbf{Fraction of FFN rows with low background activity across decoder layers.}
    The shaded teal region marks the upper 25\% layers $\calL_{\text{last}}$ targeted by \method{}.
    \textbf{(a)} Under the $L_4$ envelope, the fraction of rows with scores below one is higher in the upper quarter than in the preceding layers.
    \textbf{(b)} Under maximum aggregation, a row counts toward this fraction only if its activation is below the layer mean in every bucket.}
    \label{fig:app_headroom}
  \end{figure}%
}

\newcommand{\FigAppJaccard}[1][h]{%
  \begin{figure}[#1]
    \centering
    \includegraphics[width=0.98\textwidth]{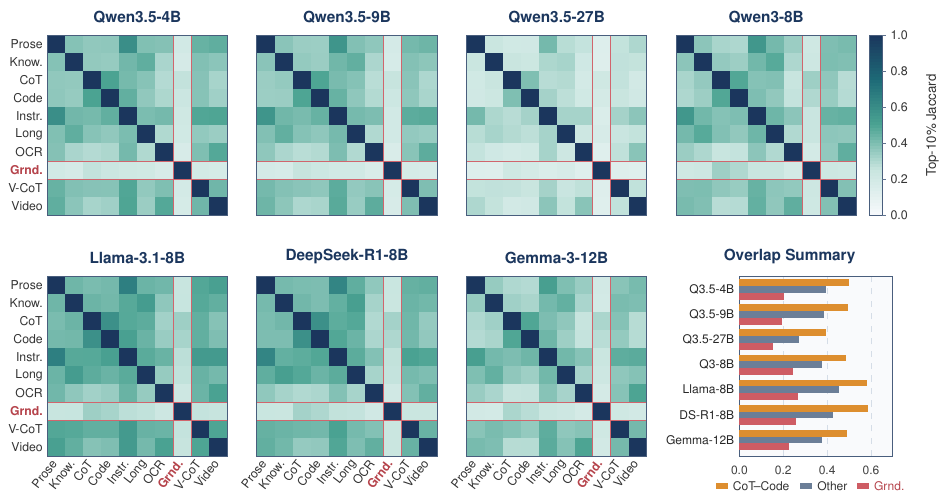}
    \caption{\textbf{Cross-capability top-10\% FFN neuron overlap across all seven checkpoints.}
    Panels 1--7 show pairwise Jaccard overlap averaged across decoder layers. The coral frame marks comparisons involving visual grounding (\texttt{Grnd.}).
    Panel 8 compares mean overlap for reasoning and code, for pairs excluding grounding, and for pairs involving grounding.}
    \label{fig:app_jaccard}
  \end{figure}%
}

\newcommand{\TabAppProbeSources}[1][htbp]{%
  \begin{table}[#1]
    \caption{\textbf{\uprobe{} composition.} Each bucket contains 256 examples, for a total of 2,560. Wikipedia passages come from the \href{https://huggingface.co/datasets/wikimedia/wikipedia}{November 2023 snapshot}.}
    \label{tab:probe_sources}
    \centering
    \small
    \begin{tabular}{@{}lp{0.69\linewidth}@{}}
      \toprule
      \textbf{Capability} & \textbf{Calibration sources} \\
      \midrule
      Multilingual prose & FineWeb-Edu \citep{penedo2024fineweb}, FineWeb-Edu-Chinese v2.1 \citep{yu2025opencsg}, and Wikipedia (de, es, fr, ja) \\
      World and STEM knowledge & OpenBookQA \citep{mihaylov2018openbook} and the MMLU auxiliary training split \citep{hendrycks2021mmlu} \\
      Mathematical reasoning & NuminaMath-CoT \citep{li2024numina} and math examples from the T\"ulu 3 SFT mixture \citep{lambert2024tulu} \\
      Code and formal syntax & CodeFeedback-Filtered-Instruction \citep{zheng2024codefeedback} \\
      Instructions and tool use & T\"ulu 3 SFT mixture \citep{lambert2024tulu} and xLAM function-calling data \citep{liu2024apigen} \\
      Long-context retrieval & English Wikipedia passages used for evidence retrieval and extractive summarization \\
      Captioning and OCR & COCO captions from ShareGPT4V via FineVision \citep{chen2024sharegpt} and DocVQA \citep{mathew2021docvqa} \\
      Visual grounding & RefCOCO boxes \citep{yu2016refcoco} and PixMo-Points annotations \citep{deitke2025pixmo} \\
      Visual reasoning & Image questions and explanations from ScienceQA \citep{lu2022scienceqa} \\
      Video question answering & FineVideo temporal questions \citep{farre2024finevideo}, with eight frames per clip \\
      \bottomrule
    \end{tabular}
  \end{table}%
}

\newcommand{\TabAppHardVsSoft}[1][htbp]{%
  \begin{table}[#1]
    \caption{\textbf{Locking on Qwen3.5-4B.} We average final accuracy over mathematics, MBPP, logic and video reasoning.}
    \label{tab:app_hard_vs_soft}
    \centering\small
    \begin{tabular*}{\linewidth}{@{\extracolsep{\fill}}lcccccc@{}}
      \toprule
      & & \multicolumn{5}{c}{Final accuracy (\%, $\uparrow$)} \\
      \cmidrule(l){3-7}
      Variant & Learning rate & MATH & MBPP & ZebraLogic & VSI-Bench & Avg. \\
      \midrule
      Soft penalty, $\beta=1$ & 1e-4 & 6.20 & 0.00 & \textbf{11.40} & 29.56 & 11.79 \\
      Soft penalty, $\beta=4$ & 1e-4 & \underline{8.40} & 0.00 & 11.10 & \underline{30.61} & \underline{12.53} \\
      Hard two-stage locking & 3e-5 & \textbf{19.40} & 0.00 & \underline{11.20} & \textbf{32.65} & \textbf{15.81} \\
      \bottomrule
    \end{tabular*}
  \end{table}%
}

\newcommand{\FigAppOnlineDynamics}[1][htbp]{%
  \begin{figure}[#1]
    \centering
    \includegraphics[width=0.92\textwidth]{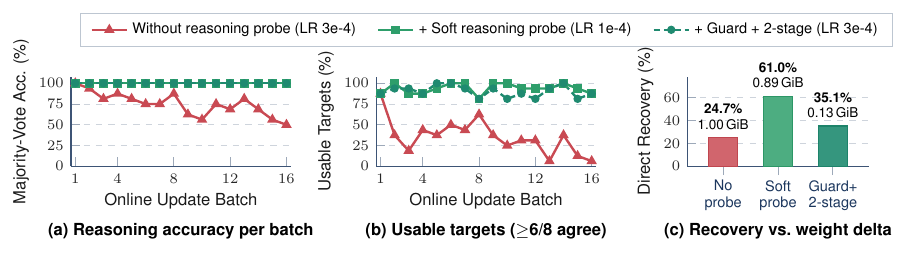}
    \caption{\textbf{Live self-distillation on Qwen3.5-4B.}
    Each batch contains 16 questions.
    \textbf{(a)} We score the most frequent numerical answer over eight samples on every question.
    \textbf{(b)} Only answers with at least six votes qualify as targets.
    \textbf{(c)} We measure direct recovery and the size of the weight delta after the last batch.}
    \label{fig:phase_c_selfcot}
  \end{figure}%
}

\newcommand{\TabAppTargeted}[1][htbp]{%
  \begin{table}[#1]
    \caption{\textbf{Reasoning protection and two-stage commit on Qwen3.5-4B.}
    Late accuracy covers batches 13--16. Target yield covers all 256 questions. Recovery is measured on the 231 initial direct-answer errors. Opt.\ and Delta report final optimizer state and persistent weight changes.}
    \label{tab:app_targeted}
    \renewcommand{\arraystretch}{1.18}
    \centering\footnotesize
    \setlength{\tabcolsep}{2.0pt}
    \begin{tabular*}{\linewidth}{@{\extracolsep{\fill}}lcccccccc@{}}
      \toprule
      Reasoning & Two-stage & LR & Late vote & Target & Direct & Opt. & Delta & EN / ZH \\
      protection & commit & & acc.\ (\%, $\uparrow$) & yield (\%, $\uparrow$) & rec.\ (\%, $\uparrow$) & (MiB, $\downarrow$) & (MiB, $\downarrow$) & $\Delta$PPL ($\downarrow$) \\
      \midrule
      None       & No  & 3e-4 & 64.06 & 35.55 & 24.68 & 4,101 & 1,025 & $+0.09/+0.18$ \\
      Soft probe & No  & 1e-4 & \textbf{100.00} & \textbf{93.75} & \textbf{61.04} & 3,654 & 914 & \underline{$-0.06/-0.19$} \\
      Hard guard & No  & 1e-4 & \textbf{100.00} & \underline{91.02} & \underline{43.72} & 3,410 & 853 & $-0.01/-0.08$ \\
      \midrule
      None       & Yes & 3e-4 & \textbf{100.00} & 89.84 & 16.02 & \textbf{0} & \textbf{116} & $-0.05/-0.10$ \\
      Hard guard & Yes & 3e-4 & \textbf{100.00} & 90.23 & 35.06 & \textbf{0} & \underline{132} & $\mathbf{-0.15/-0.26}$ \\
      \bottomrule
    \end{tabular*}
  \end{table}%
}

\newcommand{\TabAppProtocol}[1][htbp]{%
  \begin{table}[#1]
    \caption{\textbf{Training and evaluation protocols.} \method{} selects approximately $5\%$ of the hidden coordinates in each adapted FFN as candidates. The upper quarter of decoder blocks is eligible for updates.}
    \label{tab:app_protocol}
    \centering\small
    \setlength{\tabcolsep}{4pt}
    \begin{tabular}{@{}>{\raggedright\arraybackslash}p{0.16\linewidth}p{0.38\linewidth}p{0.41\linewidth}@{}}
      \toprule
      Setting & Data & Adaptation protocol \\
      \midrule
      Sequential and single-domain & 512 MATH training problems, 512 puzzles from the Emulated-Inc logic grid training pool and, for vision-language models, 256 spatial questions from SPAR-7M. &
      Two shuffled epochs per domain with one update per batch of 16. Two-stage commit selects 5\% candidate rows in each of the first two batches and truncates their union (up to about 10\% of rows) by cumulative gradient energy $E_l$ to a fixed 5\% domain core for all remaining updates. Idle-based locking uses a cooldown of 12 steps and locks up to 32 rows per layer per step. \\
      \midrule
      Online self-distillation & Three disjoint streams of 256 GSM8K training questions. The same 16 held-out questions measure correct consensus before and after each stream. &
      Sample eight trajectories per question with temperature 0.6, top-$p$ 0.95 and up to 2,048 tokens. For each batch with accepted targets, run one exploratory step and three refinement steps with $Q=256$ and $\rho=0.60$. \\
      \midrule
      Efficiency & One fixed batch of 16 MATH examples for timing. A separate Qwen3.5-4B stream measures state over 128 batches. &
      Run four updates on one 96\,GiB PPU. Measure training throughput over the entire update interval. Retry out-of-memory baselines separately with CPU offloading. \\
      \bottomrule
    \end{tabular}
  \end{table}%
}

\newcommand{\TabAppHyperparams}[1][!htbp]{%
  \begin{table}[#1]
    \caption{\textbf{Hyperparameters for the main supervised and online experiments.}
    Row counts are per adapted layer of width $d_{\text{ff}}$. The user memory pilot and the targeted experiment in \cref{app:targeted_selfcot} use separate configurations.}
    \label{tab:app_hyperparams}
    \centering\small
    \renewcommand{\arraystretch}{1.23}
    \setlength{\tabcolsep}{3pt}
    \begin{tabular*}{\linewidth}{@{\extracolsep{\fill}}llll@{}}
      \toprule
      \textbf{Row selection and locking} & Supervised two-stage & Online two-stage & Idle-based locking \\
      \midrule
      Candidate count $k$ & $\lfloor d_{\text{ff}}/20\rfloor$ & $\mathrm{round}(d_{\text{ff}}/20)$ & $\mathrm{round}(d_{\text{ff}}/20)$ \\
      Selection schedule & First two batches & First step of each batch & Every step \\
      Rows retained & Top $k$ by energy & $\rho=0.60$, $Q=256$ & All selected rows \\
      Refinement & Rest of domain & Three steps & No fixed core \\
      When to lock & End of domain & End of batch & $T_{\text{cool}}=12$ idle steps \\
      Rows locked & Domain core & Batch core & $E_{l,j}\geq 4$, up to 32 \\
      Lock recycling & None & At batch end & At each step \\
      \bottomrule
    \end{tabular*}

    \medskip
    \begin{tabular*}{\linewidth}{@{\extracolsep{\fill}}lll@{}}
      \toprule
      \textbf{Shared settings} & Value & Scope \\
      \midrule
      Adapted layers & Last $\lceil L/4\rceil$ of $L$ blocks & Gate, up and down projections \\
      Background profile & $p=4$ & \uprobe{} envelope in \cref{eq:envelope} \\
      Row score & $\tau_0=0.05$, $\kappa_{\text{cl}}=1$ & All three modes in \cref{eq:spec} \\
      Write history & Decay $0.9995$ per step & All three modes \\
      Lock priority & Decay $0.995$, cap $\alpha=0.85$ & Online two-stage and idle-based locking \\
      \midrule
      \textbf{Optimizer and baselines} & Value & Scope \\
      \midrule
      Adam / AdamW & $\beta_1=0.9$, $\beta_2=0.999$, $\epsilon=10^{-8}$ & Sparse rows / dense and adapter weights \\
      Schedule & Constant LR, no weight decay & All methods \\
      EWC & $\lambda=10$, $\lambda_0=0.01$, $\gamma=0.95$ & Fixed pretrained anchor \\
      LoRA and O-LoRA & $r=\alpha_{\text{LoRA}}=16$, no dropout & Kaiming-uniform $A$, zero $B$ \\
      O-LoRA & Orthogonal projection & After each update \\
      \bottomrule
    \end{tabular*}
  \end{table}%
}

\newcommand{\TabAppSeqRates}[1][htbp]{%
  \begin{table}[#1]
    \caption{\textbf{Learning rates for the supervised sequences.} Rates are fixed across the domains of each sequence.}
    \label{tab:seq_rates}
    \centering\footnotesize
    \setlength{\tabcolsep}{3pt}
    \begin{tabular*}{\linewidth}{@{\extracolsep{\fill}}lcccccc@{}}
      \toprule
      Model & Dense Upper-FFN & EWC & LoRA & O-LoRA & Two-stage & Idle-lock \\
      \midrule
      Qwen3.5-4B & 1e-5 & 1e-5 & 3e-4 & 3e-4 & 3e-5 & 3e-4 \\
      Gemma-3-12B & 1e-5 & 1e-5 & 3e-4 & 3e-4 & 3e-5 & 3e-5 \\
      Qwen3-8B & 1e-5 & 3e-5 & 3e-4 & 3e-4 & 1e-5 & 1e-5 \\
      Llama-3.1-8B & 1e-6 & 1e-6 & 1e-5 & 1e-5 & 1e-5 & 1e-5 \\
      \bottomrule
    \end{tabular*}
  \end{table}%
}

\newcommand{\TabAppPhaseBSeq}[1][!htbp]{%
  \begin{table}[#1]
    \caption{\textbf{Final scores on all benchmarks after sequential adaptation.} Accuracy is reported in percent. A dash denotes an unavailable benchmark. Persistent storage and optimizer state appear separately in \cref{tab:seq_memory}.}
    \label{tab:phase_b_seq}
    \centering\scriptsize
    \setlength{\tabcolsep}{1pt}
    \begin{tabular*}{\linewidth}{@{\extracolsep{\fill}}llcccccccccccc@{}}
      \toprule
      & & \multicolumn{10}{c}{Final accuracy (\%, $\uparrow$)} & \multicolumn{2}{c}{PPL ($\downarrow$)} \\
      \cmidrule(lr){3-12}\cmidrule(l){13-14}
      Model & Method & MMLU & C-Eval & GSM8K & MATH & HumanEval & MBPP & Zebra & IFEval & VSI & Video-MME & EN & ZH \\
      \midrule
      \multirow{7}{*}{\textbf{Qwen3.5-4B}} & \textcolor{figSlate}{Frozen} & \textcolor{figSlate}{$72.6$} & \textcolor{figSlate}{$71.6$} & \textcolor{figSlate}{$53.2$} & \textcolor{figSlate}{$23.6$} & \textcolor{figSlate}{$82.3$} & \textcolor{figSlate}{$64.6$} & \textcolor{figSlate}{$8.1$} & \textcolor{figSlate}{$75.8$} & \textcolor{figSlate}{$23.8$} & \textcolor{figSlate}{$56.6$} & \textcolor{figSlate}{$9.91$} & \textcolor{figSlate}{$10.14$} \\
       & Dense Upper-FFN & $54.6$ & $56.6$ & $0.0$ & $0.0$ & $0.0$ & $0.0$ & $0.3$ & $25.9$ & $16.2$ & $39.8$ & $10.84$ & $11.01$ \\
       & EWC & $62.7$ & $62.4$ & $0.0$ & $0.0$ & $0.0$ & $0.0$ & $0.0$ & $27.5$ & $18.1$ & $45.4$ & $10.73$ & $10.82$ \\
       & LoRA & $62.7$ & $63.1$ & $8.0$ & $4.0$ & $0.0$ & $0.0$ & $9.8$ & $51.2$ & $\mathbf{28.8}$ & $45.7$ & $10.38$ & $10.55$ \\
       & O-LoRA & $69.2$ & \underline{$67.5$} & $13.8$ & $4.6$ & $0.0$ & $0.0$ & $\mathbf{11.4}$ & $44.0$ & $19.3$ & $50.8$ & \underline{$10.14$} & \underline{$10.24$} \\
       & \method{} (two-stage) & $\mathbf{72.6}$ & $\mathbf{70.4}$ & \underline{$32.6$} & \underline{$10.6$} & $0.0$ & $0.0$ & \underline{$10.7$} & $\mathbf{76.5}$ & \underline{$27.4$} & $\mathbf{54.2}$ & $\mathbf{9.96}$ & $\mathbf{10.05}$ \\
       & \method{} (idle-lock) & \underline{$70.7$} & $66.7$ & $\mathbf{57.5}$ & $\mathbf{33.6}$ & $\mathbf{75.6}$ & $\mathbf{50.2}$ & $10.6$ & \underline{$73.8$} & $25.3$ & \underline{$52.5$} & $10.54$ & $10.31$ \\
      \midrule
      \multirow{7}{*}{\textbf{Gemma-3-12B}} & \textcolor{figSlate}{Frozen} & \textcolor{figSlate}{$72.0$} & \textcolor{figSlate}{$58.8$} & \textcolor{figSlate}{$69.0$} & \textcolor{figSlate}{$41.0$} & \textcolor{figSlate}{$84.8$} & \textcolor{figSlate}{$45.5$} & \textcolor{figSlate}{$8.5$} & \textcolor{figSlate}{$51.4$} & \textcolor{figSlate}{$24.7$} & \textcolor{figSlate}{--} & \textcolor{figSlate}{$10.66$} & \textcolor{figSlate}{$9.88$} \\
       & Dense Upper-FFN & $29.3$ & $37.6$ & $32.7$ & $1.8$ & $1.8$ & $0.4$ & $0.0$ & $22.7$ & $22.1$ & -- & $10.63$ & $8.40$ \\
       & EWC & $51.3$ & $51.3$ & $36.6$ & $1.0$ & $3.0$ & $4.3$ & $0.0$ & $29.2$ & $22.2$ & -- & $10.57$ & $8.51$ \\
       & LoRA & $68.0$ & $54.8$ & $79.3$ & $1.2$ & $80.5$ & \underline{$47.9$} & $6.8$ & $47.0$ & $30.7$ & -- & \underline{$10.12$} & \underline{$8.19$} \\
       & O-LoRA & $70.7$ & $57.1$ & $\mathbf{86.4}$ & $19.6$ & $81.7$ & $38.5$ & $8.4$ & $46.4$ & $30.7$ & -- & $\mathbf{10.00}$ & $\mathbf{8.08}$ \\
       & \method{} (two-stage) & \underline{$71.9$} & $\mathbf{58.6}$ & \underline{$86.3$} & $\mathbf{33.8}$ & $\mathbf{85.4}$ & $47.5$ & $\mathbf{9.1}$ & \underline{$51.0$} & $\mathbf{31.4}$ & -- & $10.26$ & $9.07$ \\
       & \method{} (idle-lock) & $\mathbf{72.0}$ & \underline{$58.3$} & $83.2$ & \underline{$22.8$} & \underline{$84.1$} & $\mathbf{48.6}$ & \underline{$9.0$} & $\mathbf{51.8}$ & $25.3$ & -- & $10.20$ & $9.00$ \\
      \midrule
      \multirow{7}{*}{\textbf{Qwen3-8B}} & \textcolor{figSlate}{Frozen} & \textcolor{figSlate}{$68.9$} & \textcolor{figSlate}{$73.2$} & \textcolor{figSlate}{$75.3$} & \textcolor{figSlate}{$44.2$} & \textcolor{figSlate}{$81.7$} & \textcolor{figSlate}{$62.6$} & \textcolor{figSlate}{$13.8$} & \textcolor{figSlate}{$75.6$} & \textcolor{figSlate}{--} & \textcolor{figSlate}{--} & \textcolor{figSlate}{$10.74$} & \textcolor{figSlate}{$7.47$} \\
       & Dense Upper-FFN & $68.9$ & $73.0$ & $72.7$ & \underline{$45.6$} & $0.0$ & $0.0$ & $10.7$ & $75.4$ & -- & -- & $10.12$ & $7.17$ \\
       & EWC & $69.0$ & \underline{$73.5$} & $75.7$ & $42.0$ & $0.0$ & $16.7$ & \underline{$11.0$} & $\mathbf{78.7}$ & -- & -- & $10.20$ & $7.24$ \\
       & LoRA & $66.1$ & $71.6$ & $34.0$ & $7.4$ & $0.0$ & $0.0$ & $10.2$ & $63.8$ & -- & -- & $\mathbf{10.00}$ & $\mathbf{7.05}$ \\
       & O-LoRA & $67.7$ & $72.4$ & $41.5$ & $17.0$ & $0.0$ & $0.0$ & $10.7$ & $72.6$ & -- & -- & $\mathbf{10.00}$ & $\mathbf{7.05}$ \\
       & \method{} (two-stage) & $\mathbf{69.1}$ & $\mathbf{73.6}$ & $\mathbf{82.5}$ & $\mathbf{49.2}$ & $\mathbf{82.9}$ & $\mathbf{65.0}$ & $10.3$ & $75.2$ & -- & -- & $10.53$ & $7.39$ \\
       & \method{} (idle-lock) & $\mathbf{69.1}$ & $73.0$ & \underline{$76.0$} & $45.4$ & \underline{$81.1$} & \underline{$62.3$} & $\mathbf{14.1}$ & \underline{$76.7$} & -- & -- & $10.61$ & $7.39$ \\
      \midrule
      \multirow{7}{*}{\textbf{Llama-3.1-8B}} & \textcolor{figSlate}{Frozen} & \textcolor{figSlate}{$66.1$} & \textcolor{figSlate}{$51.4$} & \textcolor{figSlate}{$83.5$} & \textcolor{figSlate}{$40.8$} & \textcolor{figSlate}{$49.4$} & \textcolor{figSlate}{$24.9$} & \textcolor{figSlate}{$1.0$} & \textcolor{figSlate}{$67.8$} & \textcolor{figSlate}{--} & \textcolor{figSlate}{--} & \textcolor{figSlate}{$9.51$} & \textcolor{figSlate}{$5.83$} \\
       & Dense Upper-FFN & $65.7$ & \underline{$51.6$} & $55.2$ & $17.4$ & $4.9$ & $0.8$ & $\mathbf{9.2}$ & $47.3$ & -- & -- & $9.51$ & $5.83$ \\
       & EWC & $65.7$ & $51.5$ & $55.1$ & $16.4$ & $5.5$ & $0.8$ & $9.1$ & $47.1$ & -- & -- & $9.51$ & $5.83$ \\
       & LoRA & $65.9$ & $51.1$ & $\mathbf{83.9}$ & \underline{$38.2$} & \underline{$25.6$} & \underline{$23.7$} & $9.0$ & $\mathbf{70.4}$ & -- & -- & $\mathbf{9.50}$ & $5.83$ \\
       & O-LoRA & $\mathbf{66.1}$ & $51.3$ & \underline{$83.7$} & $\mathbf{40.2}$ & $\mathbf{49.4}$ & $\mathbf{28.8}$ & $9.1$ & $68.6$ & -- & -- & $\mathbf{9.50}$ & $5.83$ \\
       & \method{} (two-stage) & $65.6$ & $51.3$ & $59.2$ & $14.8$ & $14.6$ & $0.0$ & $8.8$ & $51.8$ & -- & -- & $9.51$ & $5.83$ \\
       & \method{} (idle-lock) & $65.9$ & $\mathbf{51.7}$ & $82.5$ & $35.4$ & $21.3$ & $5.8$ & $9.0$ & \underline{$69.9$} & -- & -- & $\mathbf{9.50}$ & $5.83$ \\
      \bottomrule
    \end{tabular*}
  \end{table}%
}

\newcommand{\TabAppPhaseBIndep}[1][!htbp]{%
  \begin{table}[#1]
    \caption{\textbf{Average gains and forgetting across independent runs.}
    We average over all available off-domain accuracy scores, including Video-MME on Qwen3.5-4B. Positive forgetting denotes a loss.
    Parentheses exclude HumanEval and MBPP after logic training on Qwen3.5-4B. The final columns identify the largest individual drop.}
    \label{tab:phase_b_indep}
    \centering
    \footnotesize
    \setlength{\tabcolsep}{2pt}
    \begin{tabular*}{\linewidth}{@{\extracolsep{\fill}}llccccl@{}}
      \toprule
      \textbf{Model} & \textbf{Method} & \textbf{LR} & \textbf{In-Domain Gain} & \textbf{Forgetting} & \textbf{Worst Drop} & \textbf{Train $\to$ Test} \\
       & & & \textbf{(pp, $\uparrow$)} & \textbf{(pp, $\downarrow$)} & \textbf{(pp, $\downarrow$)} & \\
      \midrule
      \multirow{9}{*}{\textbf{Qwen3.5-4B}}
        & Dense Upper-FFN & 1e-5 & $+7.38$ & $+10.73$ ($+5.71$) & $82.32$ & Zebra $\to$ HumanEval \\
        & EWC & 1e-5 & $+7.31$ & $+10.52$ ($+5.48$) & $82.32$ & Zebra $\to$ HumanEval \\
        & LoRA & 3e-4 & $+4.96$ & $+9.67$ ($+4.57$) & $82.32$ & Zebra $\to$ HumanEval \\
        & O-LoRA & 3e-4 & $+5.99$ & $+9.76$ ($+4.67$) & $82.32$ & Zebra $\to$ HumanEval \\
        & Full SFT (4$\times$ FSDP) & 3e-6 & \underline{$+11.49$} & $\mathbf{+5.71}$ (\underline{$+2.87$}) & \underline{$64.20$} & Zebra $\to$ MBPP \\
        & All-layer LoRA & 1e-4 & $\mathbf{+13.69}$ & $+8.06$ ($+3.66$) & $\mathbf{63.81}$ & Zebra $\to$ MBPP \\
        & Grad-TopK-5\% (no bg) & 3e-5 & $+7.03$ & $+8.29$ ($+3.07$) & $82.32$ & Zebra $\to$ HumanEval \\
        & Random-5\% (no bg) & 3e-4 & $+6.40$ & $+8.65$ ($+3.47$) & $82.32$ & Zebra $\to$ HumanEval \\
        & \method{} (two-stage) & 3e-5 & $+6.86$ & \underline{$+7.29$} ($\mathbf{+2.00}$) & $82.32$ & Zebra $\to$ HumanEval \\
      \midrule
      \multirow{5}{*}{\textbf{Gemma-3-12B}}
        & Dense Upper-FFN & 1e-5 & $-1.81$ & $+4.31$ & $62.20$ & Zebra $\to$ HumanEval \\
        & EWC & 1e-5 & $-2.23$ & \underline{$+3.03$} & \underline{$45.53$} & Zebra $\to$ MBPP \\
        & LoRA & 3e-4 & $-0.25$ & $+4.83$ & $70.73$ & Zebra $\to$ HumanEval \\
        & O-LoRA & 3e-4 & \underline{$-0.13$} & $+4.84$ & $70.73$ & Zebra $\to$ HumanEval \\
        & \method{} (two-stage) & 3e-5 & $\mathbf{+0.91}$ & $\mathbf{-1.04}$ & $\mathbf{2.22}$ & VSI $\to$ IFEval \\
      \midrule
      \multirow{5}{*}{\textbf{Qwen3-8B}}
        & Dense Upper-FFN & 1e-5 & $-2.75$ & \underline{$+9.82$} & $81.71$ & Zebra $\to$ HumanEval \\
        & EWC & 3e-5 & $\mathbf{+1.20}$ & $+10.17$ & $81.71$ & Zebra $\to$ HumanEval \\
        & LoRA & 3e-4 & $-3.40$ & $+11.42$ & $81.71$ & Zebra $\to$ HumanEval \\
        & O-LoRA & 3e-4 & $-3.45$ & $+11.34$ & $81.71$ & Zebra $\to$ HumanEval \\
        & \method{} (two-stage) & 1e-5 & \underline{$+1.10$} & $\mathbf{-1.01}$ & $\mathbf{0.15}$ & MATH $\to$ C-Eval \\
      \midrule
      \multirow{5}{*}{\textbf{Llama-3.1-8B}}
        & Dense Upper-FFN & 1e-6 & $+1.25$ & $+5.22$ & $28.40$ & Zebra $\to$ MATH \\
        & EWC & 1e-6 & $+1.20$ & $+5.41$ & $27.80$ & Zebra $\to$ MATH \\
        & LoRA & 1e-5 & $\mathbf{+3.25}$ & $\mathbf{-0.40}$ & $\mathbf{2.33}$ & MATH $\to$ MBPP \\
        & O-LoRA & 1e-5 & $\mathbf{+3.25}$ & \underline{$-0.33$} & \underline{$3.66$} & Zebra $\to$ HumanEval \\
        & \method{} (two-stage) & 1e-5 & $+2.25$ & $+3.59$ & $23.74$ & Zebra $\to$ MBPP \\
      \bottomrule
    \end{tabular*}
  \end{table}%
}

\newcommand{\TabAppFullQwenFourB}[1][!htbp]{%
  \begin{table}[#1]
    \caption{\textbf{Single-domain adaptation on Qwen3.5-4B.} Shading marks the adapted domain. Within each training domain, bold marks the best score and underlining marks a unique runner-up.}
    \label{tab:phase_b_full_qwen4b}
    \renewcommand{\arraystretch}{1.32}
    \centering
    \footnotesize
    \setlength{\tabcolsep}{1.2pt}
    \begin{tabular*}{\linewidth}{@{\extracolsep{\fill}}ll*{12}{c}@{}}
      \toprule
      & & \multicolumn{10}{c}{Accuracy (\%, $\uparrow$)} & \multicolumn{2}{c}{PPL ($\downarrow$)} \\
      \cmidrule(lr){3-12}\cmidrule(l){13-14}
      Train & Method & MMLU & C-Eval & GSM8K & MATH & HumanEval & MBPP & Zebra & IFEval & VSI & Video-MME & EN & ZH \\
      \midrule
      -- & \textcolor{figSlate}{Frozen} & \textcolor{figSlate}{72.6} & \textcolor{figSlate}{71.6} & \textcolor{figSlate}{53.2} & \textcolor{figSlate}{23.6} & \textcolor{figSlate}{82.3} & \textcolor{figSlate}{64.6} & \textcolor{figSlate}{8.1} & \textcolor{figSlate}{75.8} & \textcolor{figSlate}{23.8} & \textcolor{figSlate}{56.6} & \textcolor{figSlate}{9.91} & \textcolor{figSlate}{10.14} \\
      \cmidrule(l){1-14}
      \multirow{9}{*}{MATH} & Dense Upper-FFN & 72.8 & 71.0 & 66.6 & \cellcolor{figOursBg}{42.0} & 80.5 & \underline{62.3} & 11.5 & 73.4 & 26.4 & 56.6 & 10.07 & 9.96 \\
       & EWC & 72.8 & 71.2 & 64.6 & \cellcolor{figOursBg}{41.8} & \textbf{82.9} & 61.1 & \textbf{11.7} & 75.0 & 26.4 & 56.9 & 10.07 & 9.97 \\
       & LoRA & 72.6 & 70.9 & 69.1 & \cellcolor{figOursBg}{36.2} & 81.1 & 59.5 & 6.5 & 76.9 & 27.8 & \underline{57.3} & 10.01 & 10.01 \\
       & O-LoRA & 72.6 & 70.7 & 70.1 & \cellcolor{figOursBg}{39.2} & 81.1 & 59.5 & 5.3 & 75.6 & 27.6 & 57.2 & 10.01 & 10.01 \\
       & Full SFT (4$\times$ FSDP) & \textbf{74.1} & \textbf{72.3} & \underline{76.7} & \cellcolor{figOursBg}{\underline{43.0}} & 62.8 & 55.3 & \textbf{11.7} & 66.5 & \underline{29.5} & \textbf{57.7} & \underline{9.93} & \underline{9.33} \\
       & All-layer LoRA & \underline{73.9} & 71.4 & \textbf{77.7} & \cellcolor{figOursBg}{\textbf{44.8}} & 58.5 & 52.9 & 10.9 & 68.2 & \textbf{34.3} & 56.7 & \textbf{9.88} & \textbf{9.29} \\
       & Grad-TopK-5\% (no bg) & 72.2 & 70.4 & 64.5 & \cellcolor{figOursBg}{42.8} & 78.0 & 61.5 & 9.5 & 76.9 & 27.2 & 56.0 & 10.05 & 9.97 \\
       & Random-5\% (no bg) & 71.7 & \underline{71.5} & 61.8 & \cellcolor{figOursBg}{33.8} & 78.0 & 61.1 & 0.9 & 72.1 & 28.1 & 56.3 & 10.52 & 10.75 \\
       & \method{} (two-stage) & 72.8 & 71.2 & 59.7 & \cellcolor{figOursBg}{41.4} & 81.1 & \textbf{62.6} & 10.4 & \textbf{77.3} & 25.5 & 56.6 & 9.94 & 10.01 \\
      \cmidrule(l){1-14}
      \multirow{9}{*}{Zebra} & Dense Upper-FFN & \textbf{73.4} & \textbf{72.3} & 20.8 & 0.2 & 0.0 & 0.0 & \cellcolor{figOursBg}{10.9} & 54.9 & 26.3 & 56.0 & 9.95 & 10.20 \\
       & EWC & \textbf{73.4} & \underline{72.1} & 21.2 & 1.2 & 0.0 & 0.0 & \cellcolor{figOursBg}{10.8} & 59.3 & 27.1 & 56.1 & 9.94 & 10.19 \\
       & LoRA & 73.2 & 71.5 & 13.6 & 0.4 & 0.0 & 0.0 & \cellcolor{figOursBg}{11.4} & 53.4 & \underline{28.6} & 55.6 & 9.94 & 10.24 \\
       & O-LoRA & 73.1 & 71.7 & 13.5 & 0.6 & 0.0 & 0.0 & \cellcolor{figOursBg}{11.3} & 53.8 & 28.4 & 55.9 & 9.94 & 10.24 \\
       & Full SFT (4$\times$ FSDP) & 73.1 & 71.4 & 21.2 & \textbf{10.2} & \textbf{64.0} & \underline{0.4} & \cellcolor{figOursBg}{\textbf{22.3}} & \underline{77.4} & \textbf{35.4} & \textbf{56.8} & 9.91 & \underline{10.10} \\
       & All-layer LoRA & 72.7 & 71.4 & 22.5 & 9.8 & \underline{20.1} & \textbf{0.8} & \cellcolor{figOursBg}{\underline{20.2}} & \textbf{78.4} & 23.9 & \underline{56.6} & \textbf{9.90} & \textbf{10.02} \\
       & Grad-TopK-5\% (no bg) & 73.3 & 71.7 & \underline{26.5} & 4.0 & 0.0 & 0.0 & \cellcolor{figOursBg}{10.9} & 73.8 & 23.1 & 56.2 & 9.96 & 10.22 \\
       & Random-5\% (no bg) & 71.8 & 70.1 & \textbf{42.8} & 3.2 & 0.0 & 0.0 & \cellcolor{figOursBg}{11.4} & 70.4 & 21.9 & 54.2 & 10.37 & 10.38 \\
       & \method{} (two-stage) & 73.0 & 71.6 & 21.5 & \underline{10.0} & 0.0 & 0.0 & \cellcolor{figOursBg}{10.9} & 74.3 & 23.8 & 56.4 & 9.91 & 10.14 \\
      \cmidrule(l){1-14}
      \multirow{9}{*}{VSI} & Dense Upper-FFN & 68.4 & 66.0 & 30.3 & 19.2 & 78.7 & 59.9 & 0.1 & 55.5 & \cellcolor{figOursBg}{24.7} & 48.7 & 9.97 & 10.28 \\
       & EWC & 68.3 & 66.0 & 30.7 & 18.6 & 77.4 & 59.9 & 0.1 & 54.5 & \cellcolor{figOursBg}{24.8} & 48.6 & 9.97 & 10.28 \\
       & LoRA & 70.1 & 66.6 & 37.1 & 23.4 & 80.5 & 61.1 & \underline{8.7} & 64.3 & \cellcolor{figOursBg}{22.8} & 50.4 & 9.96 & 10.22 \\
       & O-LoRA & 70.0 & 66.6 & 37.3 & 23.4 & 79.9 & 61.1 & 8.3 & 64.3 & \cellcolor{figOursBg}{23.0} & 50.3 & 9.96 & 10.22 \\
       & Full SFT (4$\times$ FSDP) & \textbf{72.7} & \textbf{72.3} & 22.0 & \textbf{27.8} & 71.3 & 63.8 & \textbf{11.0} & 73.9 & \cellcolor{figOursBg}{24.7} & \textbf{55.8} & \textbf{9.91} & \underline{10.13} \\
       & All-layer LoRA & 71.3 & 65.9 & 30.2 & 23.6 & 79.9 & 64.2 & 8.6 & \underline{76.7} & \cellcolor{figOursBg}{\textbf{31.5}} & 42.8 & \textbf{9.91} & 10.18 \\
       & Grad-TopK-5\% (no bg) & 67.7 & 66.2 & \underline{44.1} & 22.8 & \textbf{81.7} & 63.8 & 8.1 & 69.1 & \cellcolor{figOursBg}{22.9} & 49.3 & 9.94 & \textbf{10.10} \\
       & Random-5\% (no bg) & 66.8 & 66.3 & 41.1 & 23.8 & 81.1 & \textbf{65.0} & 7.9 & 70.4 & \cellcolor{figOursBg}{\underline{29.5}} & 49.3 & 10.00 & 10.15 \\
       & \method{} (two-stage) & \underline{71.6} & \underline{69.2} & \textbf{47.6} & \underline{24.0} & 81.1 & \underline{64.6} & 8.2 & \textbf{76.9} & \cellcolor{figOursBg}{23.8} & \underline{53.1} & \textbf{9.91} & 10.15 \\
      \bottomrule
    \end{tabular*}
  \end{table}%
}

\newcommand{\TabAppFullGemmaTwelveB}[1][!htbp]{%
  \begin{table}[#1]
    \caption{\textbf{Single-domain adaptation on Gemma-3-12B.} Shading marks the adapted domain. Within each training domain, bold marks the best score (omitted on all-way ties) and underlining marks a unique strict second-best.}
    \label{tab:phase_b_full_gemma12b}
    \renewcommand{\arraystretch}{1.06}
    \centering
    \footnotesize
    \setlength{\tabcolsep}{1.2pt}
    \begin{tabular*}{\linewidth}{@{\extracolsep{\fill}}ll*{11}{c}@{}}
      \toprule
      & & \multicolumn{9}{c}{Accuracy (\%, $\uparrow$)} & \multicolumn{2}{c}{PPL ($\downarrow$)} \\
      \cmidrule(lr){3-11}\cmidrule(l){12-13}
      Train & Method & MMLU & C-Eval & GSM8K & MATH & HumanEval & MBPP & Zebra & IFEval & VSI & EN & ZH \\
      \midrule
      -- & \textcolor{figSlate}{Frozen} & \textcolor{figSlate}{72.0} & \textcolor{figSlate}{58.8} & \textcolor{figSlate}{69.0} & \textcolor{figSlate}{41.0} & \textcolor{figSlate}{84.8} & \textcolor{figSlate}{45.5} & \textcolor{figSlate}{8.5} & \textcolor{figSlate}{51.4} & \textcolor{figSlate}{24.7} & \textcolor{figSlate}{10.66} & \textcolor{figSlate}{9.88} \\
      \cmidrule(l){1-13}
      \multirow{5}{*}{MATH} & Dense Upper-FFN & 72.1 & \textbf{59.4} & \underline{87.5} & \cellcolor{figOursBg}{\underline{36.4}} & 84.1 & \underline{50.2} & 8.4 & 50.6 & \textbf{26.2} & 10.38 & 8.80 \\
       & EWC & 72.1 & 59.2 & 86.0 & \cellcolor{figOursBg}{35.4} & 84.8 & \textbf{51.4} & 8.7 & 49.9 & 25.9 & 10.36 & 8.86 \\
       & LoRA & \textbf{72.2} & \underline{59.3} & \textbf{87.6} & \cellcolor{figOursBg}{35.8} & 84.8 & 46.7 & \underline{9.8} & \underline{50.8} & \underline{26.1} & \textbf{10.06} & \textbf{8.34} \\
       & O-LoRA & \textbf{72.2} & 59.2 & 87.3 & \cellcolor{figOursBg}{36.2} & 83.5 & 47.1 & \textbf{10.1} & 50.5 & 25.8 & \underline{10.07} & \textbf{8.34} \\
       & \method{} (two-stage) & 72.0 & 59.1 & 85.8 & \cellcolor{figOursBg}{\textbf{37.8}} & \textbf{86.0} & 48.6 & 8.8 & \textbf{51.2} & 25.9 & 10.35 & 9.33 \\
      \cmidrule(l){1-13}
      \multirow{5}{*}{Zebra} & Dense Upper-FFN & 72.0 & 58.8 & 66.7 & \textbf{43.2} & 22.6 & 0.0 & \cellcolor{figOursBg}{\textbf{9.5}} & 47.5 & 30.0 & \textbf{10.27} & \textbf{8.98} \\
       & EWC & \textbf{72.1} & \textbf{58.9} & \underline{69.0} & \textbf{43.2} & \underline{49.4} & 0.0 & \cellcolor{figOursBg}{\underline{9.2}} & \underline{49.2} & 30.1 & \underline{10.29} & 9.05 \\
       & LoRA & \textbf{72.1} & 58.5 & 48.6 & 40.4 & 14.0 & 0.0 & \cellcolor{figOursBg}{8.7} & 45.7 & \textbf{30.8} & 10.35 & 9.05 \\
       & O-LoRA & \textbf{72.1} & 58.5 & 48.6 & 40.4 & 14.0 & 0.0 & \cellcolor{figOursBg}{8.7} & 45.7 & \textbf{30.8} & 10.35 & 9.05 \\
       & \method{} (two-stage) & \textbf{72.1} & \textbf{58.9} & \textbf{69.5} & 42.6 & \textbf{84.1} & \textbf{48.6} & \cellcolor{figOursBg}{9.1} & \textbf{51.0} & 24.6 & 10.55 & 9.53 \\
      \cmidrule(l){1-13}
      \multirow{5}{*}{VSI} & Dense Upper-FFN & \textbf{72.1} & 58.2 & 57.4 & \underline{42.4} & 81.1 & \underline{48.6} & 8.3 & 41.8 & \cellcolor{figOursBg}{22.9} & \textbf{10.39} & \textbf{9.28} \\
       & EWC & \textbf{72.1} & 58.5 & 58.0 & \textbf{42.6} & 81.1 & 48.2 & 8.3 & 41.4 & \cellcolor{figOursBg}{22.9} & \textbf{10.39} & \textbf{9.28} \\
       & LoRA & 71.9 & 58.7 & \textbf{68.9} & 41.6 & 83.5 & 48.2 & 8.5 & 48.4 & \cellcolor{figOursBg}{28.9} & 10.40 & 9.30 \\
       & O-LoRA & 71.8 & \textbf{58.9} & 68.0 & 42.2 & \underline{84.1} & \textbf{49.0} & 8.5 & 48.4 & \cellcolor{figOursBg}{28.9} & 10.40 & 9.30 \\
       & \method{} (two-stage) & \textbf{72.1} & 58.7 & \underline{68.7} & 41.2 & \textbf{85.4} & 45.1 & \textbf{8.6} & \textbf{49.2} & \cellcolor{figOursBg}{\textbf{30.0}} & 10.64 & 9.84 \\
      \bottomrule
    \end{tabular*}
  \end{table}%
}

\newcommand{\TabAppFullTextEightB}[1][!htbp]{%
  \begin{table}[#1]
    \caption{\textbf{Single-domain adaptation on Qwen3-8B and Llama-3.1-8B.} Shading marks the adapted domain. Within each training domain, bold marks the best score and underlining marks a unique runner-up.}
    \label{tab:phase_b_full_text8b}
    \renewcommand{\arraystretch}{1.06}
    \centering
    \footnotesize
    \setlength{\tabcolsep}{1.2pt}
    \begin{tabular*}{\linewidth}{@{\extracolsep{\fill}}ll*{10}{c}@{}}
      \toprule
      & & \multicolumn{8}{c}{Accuracy (\%, $\uparrow$)} & \multicolumn{2}{c}{PPL ($\downarrow$)} \\
      \cmidrule(lr){3-10}\cmidrule(l){11-12}
      Train & Method & MMLU & C-Eval & GSM8K & MATH & HumanEval & MBPP & Zebra & IFEval & EN & ZH \\
      \midrule
      \multicolumn{12}{@{}l}{\textbf{Qwen3-8B}}\\
      -- & \textcolor{figSlate}{Frozen} & \textcolor{figSlate}{68.9} & \textcolor{figSlate}{73.2} & \textcolor{figSlate}{75.3} & \textcolor{figSlate}{44.2} & \textcolor{figSlate}{81.7} & \textcolor{figSlate}{62.6} & \textcolor{figSlate}{13.8} & \textcolor{figSlate}{75.6} & \textcolor{figSlate}{10.74} & \textcolor{figSlate}{7.47} \\
      \cmidrule(l){1-12}
      \multirow{5}{*}{MATH} & Dense Upper-FFN & 68.3 & \textbf{73.6} & \underline{82.8} & \cellcolor{figOursBg}{42.4} & \underline{83.5} & \textbf{64.2} & 12.3 & 75.4 & 10.16 & 7.16 \\
       & EWC & \underline{68.7} & \underline{73.3} & \textbf{84.2} & \cellcolor{figOursBg}{\textbf{50.0}} & \textbf{89.6} & 63.4 & \underline{12.9} & \textbf{76.3} & 10.12 & 7.16 \\
       & LoRA & 67.9 & 73.0 & 81.0 & \cellcolor{figOursBg}{41.2} & 81.1 & 62.6 & 9.5 & 74.9 & \textbf{10.01} & \textbf{7.03} \\
       & O-LoRA & 67.8 & 73.0 & 80.3 & \cellcolor{figOursBg}{40.8} & 82.9 & \textbf{64.2} & 8.9 & 75.6 & \textbf{10.01} & \textbf{7.03} \\
       & \method{} (two-stage) & \textbf{69.0} & 73.0 & 81.7 & \cellcolor{figOursBg}{\underline{49.6}} & 81.7 & 63.4 & \textbf{16.7} & \underline{76.0} & 10.55 & 7.41 \\
      \cmidrule(l){1-12}
      \multirow{5}{*}{Zebra} & Dense Upper-FFN & 69.1 & \textbf{73.6} & \underline{72.3} & \underline{44.0} & 0.0 & 0.0 & \cellcolor{figOursBg}{10.1} & \underline{76.2} & \textbf{10.54} & 7.32 \\
       & EWC & \textbf{69.2} & \textbf{73.6} & 71.0 & 36.4 & 0.0 & 0.0 & \cellcolor{figOursBg}{\underline{10.4}} & 71.7 & 10.66 & 7.28 \\
       & LoRA & 68.3 & 72.9 & 70.7 & 39.4 & 0.0 & 0.0 & \cellcolor{figOursBg}{10.0} & 71.5 & 10.56 & \textbf{7.26} \\
       & O-LoRA & 68.3 & 72.9 & 70.4 & 39.8 & 0.0 & 0.0 & \cellcolor{figOursBg}{10.3} & 69.9 & \underline{10.55} & \textbf{7.26} \\
       & \method{} (two-stage) & 69.1 & 73.3 & \textbf{76.3} & \textbf{45.8} & \textbf{81.7} & \textbf{62.6} & \cellcolor{figOursBg}{\textbf{10.6}} & \textbf{76.3} & 10.70 & 7.44 \\
      \midrule
      \multicolumn{12}{@{}l}{\textbf{Llama-3.1-8B}}\\
      -- & \textcolor{figSlate}{Frozen} & \textcolor{figSlate}{66.1} & \textcolor{figSlate}{51.4} & \textcolor{figSlate}{83.5} & \textcolor{figSlate}{40.8} & \textcolor{figSlate}{49.4} & \textcolor{figSlate}{24.9} & \textcolor{figSlate}{1.0} & \textcolor{figSlate}{67.8} & \textcolor{figSlate}{9.51} & \textcolor{figSlate}{5.83} \\
      \cmidrule(l){1-12}
      \multirow{5}{*}{MATH} & Dense Upper-FFN & 66.0 & 51.4 & 83.7 & \cellcolor{figOursBg}{35.4} & \textbf{56.7} & \underline{24.9} & 1.0 & 68.8 & 9.51 & 5.83 \\
       & EWC & 65.9 & 51.4 & 83.0 & \cellcolor{figOursBg}{35.2} & \underline{55.5} & \textbf{27.6} & 0.9 & \textbf{69.1} & 9.51 & 5.83 \\
       & LoRA & \textbf{66.1} & \textbf{51.6} & \underline{83.8} & \cellcolor{figOursBg}{\underline{39.2}} & 52.4 & 22.6 & 1.0 & 66.9 & \textbf{9.50} & 5.83 \\
       & O-LoRA & \textbf{66.1} & 51.5 & \textbf{84.0} & \cellcolor{figOursBg}{\textbf{39.4}} & 50.6 & 24.5 & \textbf{1.5} & 66.9 & \textbf{9.50} & 5.83 \\
       & \method{} (two-stage) & 65.9 & 51.5 & 82.1 & \cellcolor{figOursBg}{37.4} & 53.7 & 24.1 & \underline{1.4} & \underline{68.9} & \textbf{9.50} & 5.83 \\
      \cmidrule(l){1-12}
      \multirow{5}{*}{Zebra} & Dense Upper-FFN & 65.9 & 51.3 & 78.6 & 12.4 & 35.4 & 3.1 & \cellcolor{figOursBg}{8.9} & 55.8 & 9.51 & 5.83 \\
       & EWC & 65.9 & 51.3 & 79.5 & 13.0 & 30.5 & 2.3 & \cellcolor{figOursBg}{\underline{9.0}} & 56.4 & 9.51 & 5.83 \\
       & LoRA & \textbf{66.2} & 51.3 & \textbf{83.8} & \underline{42.2} & \textbf{47.6} & \textbf{30.4} & \cellcolor{figOursBg}{\textbf{9.1}} & \underline{68.0} & 9.51 & 5.83 \\
       & O-LoRA & \textbf{66.2} & \textbf{51.7} & 83.5 & \textbf{42.4} & \underline{45.7} & \underline{29.6} & \cellcolor{figOursBg}{8.9} & \textbf{68.6} & 9.51 & 5.83 \\
       & \method{} (two-stage) & 66.0 & \underline{51.6} & \textbf{83.8} & 35.0 & 28.0 & 1.2 & \cellcolor{figOursBg}{8.9} & 64.5 & 9.51 & 5.83 \\
      \bottomrule
    \end{tabular*}
  \end{table}%
}

\newcommand{\TabAppPhaseCSelfCot}[1][!htbp]{%
  \begin{table}[#1]
    \caption{\textbf{Closed-loop online self-distillation across five reasoning models (4B--27B) with 95\% $t$-intervals.}
    Entries average three disjoint 256-question GSM8K streams (all percentages). Best results per model are in \textbf{bold} and unique second-best are \underline{underlined}.}
    \label{tab:phase_c_selfcot}
    \renewcommand{\arraystretch}{1.15}
    \centering
    \footnotesize
    \setlength{\tabcolsep}{4.2pt}
    \begin{tabular}{@{}llccccc@{}}
      \toprule
      \textbf{Model} & \textbf{Method} & \textbf{Direct Before} & \textbf{Direct Revisit} & \textbf{Usable Targets} & \textbf{Held-out CoT} & \textbf{MATH-500} \\
       & & \textbf{(\%)} & \textbf{(\%, $\uparrow$)} & \textbf{($\ge$6/8, \%, $\uparrow$)} & \textbf{After (\%, $\uparrow$)} & \textbf{After (\%, $\uparrow$)} \\
      \midrule
      \multirow{4}{*}{\textbf{Qwen3.5-4B}}
        & Dense Upper-FFN & $15.2$ & \underline{$8.2$}\ $[3.2, 13.2]$ & $2.6\ [1.1, 4.1]$ & $0.0\ [0.0, 0.0]$ & \underline{$19.4$} \\
        & EWC & $15.2$ & $5.9\ [-3.8, 15.6]$ & $2.7\ [0.8, 4.7]$ & $0.0\ [0.0, 0.0]$ & $16.1$ \\
        & LoRA & $15.2$ & $5.1\ [3.1, 7.0]$ & \underline{$4.4$}\ $[2.9, 5.9]$ & $0.0\ [0.0, 0.0]$ & $10.9$ \\
        & \method{} (two-stage) & $15.2$ & $\mathbf{9.0}$\ $[3.8, 14.1]$ & $\mathbf{41.0}$\ $[35.2, 46.8]$ & $\mathbf{27.1}$\ $[18.1, 36.0]$ & $\mathbf{23.7}$ \\
      \midrule
      \multirow{4}{*}{\textbf{Qwen3.5-9B}}
        & Dense Upper-FFN & $18.1$ & $16.9\ [-0.2, 34.1]$ & $3.8\ [2.3, 5.3]$ & $0.0\ [0.0, 0.0]$ & $4.9$ \\
        & EWC & $18.1$ & $17.8\ [2.0, 33.6]$ & $3.9\ [2.9, 4.9]$ & $0.0\ [0.0, 0.0]$ & $5.9$ \\
        & LoRA & $18.1$ & \underline{$18.8$}\ $[-0.7, 38.2]$ & \underline{$6.0$}\ $[4.0, 8.0]$ & $0.0\ [0.0, 0.0]$ & \underline{$11.1$} \\
        & \method{} (two-stage) & $18.1$ & $\mathbf{29.3}$\ $[23.2, 35.4]$ & $\mathbf{49.7}$\ $[35.6, 63.9]$ & $\mathbf{37.5}$\ $[22.0, 53.0]$ & $\mathbf{26.3}$ \\
      \midrule
      \multirow{4}{*}{\textbf{Qwen3.5-27B}}
        & Dense Upper-FFN & $46.9$ & $19.7\ [10.9, 28.5]$ & $4.6\ [1.6, 7.5]$ & $0.0\ [0.0, 0.0]$ & $5.7$ \\
        & EWC & $46.9$ & $19.1\ [14.0, 24.3]$ & $4.3\ [2.6, 6.0]$ & $0.0\ [0.0, 0.0]$ & $5.9$ \\
        & LoRA & $46.9$ & \underline{$20.4$}\ $[14.9, 26.0]$ & \underline{$18.0$}\ $[-6.1, 42.0]$ & \underline{$10.4$}\ $[-13.3, 34.1]$ & \underline{$17.2$} \\
        & \method{} (two-stage) & $46.9$ & $\mathbf{29.7}$\ $[22.0, 37.4]$ & $\mathbf{56.6}$\ $[55.0, 58.3]$ & $\mathbf{41.7}$\ $[23.7, 59.6]$ & $\mathbf{25.1}$ \\
      \midrule
      \multirow{4}{*}{\textbf{Qwen3-8B}}
        & Dense Upper-FFN & $2.1$ & \underline{$2.6$}\ $[-0.4, 5.6]$ & \underline{$18.6$}\ $[4.7, 32.5]$ & \underline{$2.1$}\ $[-6.9, 11.0]$ & $3.9$ \\
        & EWC & $2.1$ & $2.0\ [0.0, 3.9]$ & $7.7\ [7.1, 8.2]$ & $0.0\ [0.0, 0.0]$ & $2.5$ \\
        & LoRA & $2.1$ & $\mathbf{3.5}$\ $[0.9, 6.1]$ & $15.0\ [12.5, 17.4]$ & $0.0\ [0.0, 0.0]$ & \underline{$15.8$} \\
        & \method{} (two-stage) & $2.1$ & $2.2\ [0.2, 4.2]$ & $\mathbf{79.4}$\ $[67.9, 91.0]$ & $\mathbf{89.6}$\ $[80.6, 98.5]$ & $\mathbf{44.5}$ \\
      \midrule
      \multirow{4}{*}{\textbf{R1-Llama-8B}}
        & Dense Upper-FFN & $0.4$ & $2.3$\ $[-0.6, 5.3]$ & $2.6\ [1.1, 4.1]$ & $0.0\ [0.0, 0.0]$ & $1.2$ \\
        & EWC & $0.4$ & $2.3$\ $[0.4, 4.3]$ & $2.6\ [0.6, 4.6]$ & $0.0\ [0.0, 0.0]$ & $0.7$ \\
        & LoRA & $0.4$ & $2.2\ [0.2, 4.2]$ & \underline{$4.7$}\ $[2.7, 6.6]$ & $0.0\ [0.0, 0.0]$ & \underline{$3.5$} \\
        & \method{} (two-stage) & $0.4$ & $\mathbf{2.7}$\ $[-0.2, 5.6]$ & $\mathbf{19.7}$\ $[10.7, 28.6]$ & $\mathbf{29.2}$\ $[-15.7, 74.0]$ & $\mathbf{46.5}$ \\
      \bottomrule
    \end{tabular}
  \end{table}%
}

\newcommand{\TabAppBgAblation}[1][!htbp]{%
  \begin{table}[#1]
    \caption{\textbf{Background calibration ablation on Qwen3.5-4B online self-distillation.}
    Entries are percentages averaged over three GSM8K streams ($\uparrow$). Bold marks the best score and underlining marks a unique runner-up.}
    \label{tab:bg_ablation}
    \centering
    \footnotesize
    \setlength{\tabcolsep}{6.0pt}
    \begin{tabular}{@{}lcccc@{}}
      \toprule
      \textbf{Background Calibration} & \textbf{Usable Targets (\%)} & \textbf{GSM8K Reas.\ (\%)} & \textbf{Direct Revisit (\%)} & \textbf{MATH-500 (\%)} \\
      \midrule
      None & 38.7 & 25.0 & \textbf{11.1} & 23.6 \\
      Mean ($L_1$) & \textbf{41.4} & 25.0 & \underline{9.5} & 23.1 \\
      Envelope ($L_4$, default) & 41.0 & \underline{27.1} & 9.0 & \underline{23.7} \\
      Maximum ($L_\infty$) & \underline{41.3} & \textbf{31.2} & 9.0 & \textbf{23.9} \\
      \bottomrule
    \end{tabular}
  \end{table}%
}

\newcommand{\TabAppSeqMemory}[1][htbp]{%
  \begin{table}[#1]
    \caption{\textbf{State at the end of each supervised sequence} (MiB, $\downarrow$). Delta counts persistent updates, including row indices for sparse updates. Opt.\ reports the optimizer tensors recorded by each method, which for sparse updates are the two Adam moments. It excludes FP32 master weights and separate EWC importance estimates.}
    \label{tab:seq_memory}
    \renewcommand{\arraystretch}{1.15}
    \centering\footnotesize
    \setlength{\tabcolsep}{2pt}
    \begin{tabular*}{\linewidth}{@{\extracolsep{\fill}}lcccccccc@{}}
      \toprule
      Method & \multicolumn{2}{c}{Qwen3.5-4B} & \multicolumn{2}{c}{Gemma-3-12B} & \multicolumn{2}{c}{Qwen3-8B} & \multicolumn{2}{c}{Llama-3.1-8B} \\
      \cmidrule(lr){2-3}\cmidrule(lr){4-5}\cmidrule(lr){6-7}\cmidrule(l){8-9}
      & Delta & Opt. & Delta & Opt. & Delta & Opt. & Delta & Opt. \\
      \midrule
      Dense Upper-FFN & $1080.0$ & $4320.0$ & $4050.0$ & $16200.0$ & $2592.0$ & $10368.0$ & $2688.0$ & $10752.0$ \\
      EWC & $1080.0$ & $4320.0$ & $4050.0$ & $16200.0$ & $2592.0$ & $10368.0$ & $2688.0$ & $10752.0$ \\
      LoRA & $\mathbf{17.2}$ & $34.5$ & $\mathbf{42.2}$ & $84.4$ & $\mathbf{27.0}$ & $54.0$ & $\mathbf{27.0}$ & $54.0$ \\
      O-LoRA & \underline{$51.8$} & $34.5$ & \underline{$126.6$} & $84.4$ & \underline{$54.0$} & $54.0$ & \underline{$54.0$} & $54.0$ \\
      \method{} (two-stage) & $161.8$ & $\mathbf{0.0}$ & $607.6$ & $\mathbf{0.0}$ & $259.1$ & $\mathbf{0.0}$ & $268.5$ & $\mathbf{0.0}$ \\
      \method{} (idle-lock) & $983.9$ & $3934.4$ & $3555.3$ & $14218.7$ & $2397.6$ & $9588.8$ & $2666.4$ & $10664.1$ \\
      \bottomrule
    \end{tabular*}
  \end{table}%
}

\newcommand{\TabAppPhaseDVram}[1][!htbp]{%
  \begin{table}[#1]
    \caption{\textbf{Single-PPU 96~GiB peak memory and four-step update time from 4B to 27B.}
    The upper block reports peak device memory (GiB) and median time (s) for four updates over three runs after warm-up. Full SFT contributes separate memory measurements only.
    The lower block reports CPU-offloaded runs ($^*$) in the order of device memory (GiB), four-step time (s), throughput (tokens/s) and host RSS (GiB).}
    \label{tab:phase_d_vram}
    \renewcommand{\arraystretch}{1.15}
    \centering
    \scriptsize
    \setlength{\tabcolsep}{4.6pt}
    \begin{tabular}{@{}lcccccccc@{}}
      \toprule
      \textbf{Method} & \multicolumn{2}{c}{\textbf{Qwen3.5-4B}} & \multicolumn{2}{c}{\textbf{Qwen3.5-9B}} & \multicolumn{2}{c}{\textbf{Gemma-3-12B}} & \multicolumn{2}{c}{\textbf{Qwen3.5-27B}} \\
      \cmidrule(lr){2-3} \cmidrule(lr){4-5} \cmidrule(lr){6-7} \cmidrule(lr){8-9}
       & Mem.\ $\downarrow$ & Time $\downarrow$ & Mem.\ $\downarrow$ & Time $\downarrow$ & Mem.\ $\downarrow$ & Time $\downarrow$ & Mem.\ $\downarrow$ & Time $\downarrow$ \\
      \midrule
      Full SFT & $80.31$ & -- & OOM & -- & OOM & -- & OOM & -- \\
      Dense Upper-FFN & $18.34$ & $\mathbf{6.37\,\text{s}}$ & $37.79$ & $7.86\,$s & $58.48$ & $11.39\,$s & OOM & -- \\
      EWC & $26.77$ & $6.76\,$s & $55.89$ & $8.54\,$s & $90.37$ & $12.39\,$s & OOM & -- \\
      LoRA & $\mathbf{10.06}$ & $6.91\,$s & $\mathbf{19.35}$ & $\mathbf{6.64\,\text{s}}$ & $\mathbf{25.36}$ & $\mathbf{9.10\,\text{s}}$ & $\mathbf{54.86}$ & $\mathbf{15.42\,\text{s}}$ \\
      \method{} (two-stage) & \underline{$12.08$} & \underline{$6.39\,$s} & \underline{$24.48$} & \underline{$6.97\,$s} & \underline{$34.84$} & \underline{$9.25\,$s} & \underline{$75.22$} & \underline{$16.45\,$s} \\
      \midrule
      \multicolumn{9}{@{}l}{\emph{CPU-offloaded reruns on the same 96~GiB accelerator (GPU GiB / 4-step Time / Throughput / Host RSS GiB):}} \\
      Full SFT$^*$ (opt+act) & \multicolumn{2}{c}{--} & \multicolumn{2}{c}{$17.53$ / $1{,}365.1\,$s / $11.5$ / $172.3$} & \multicolumn{2}{c}{$22.70$ / $1{,}757.4\,$s / $8.8$ / $232.1$} & \multicolumn{2}{c}{$50.96$ / $3{,}722.6\,$s / $4.2$ / $488.2$} \\
      Dense Upper-FFN$^*$ (opt) & \multicolumn{2}{c}{--} & \multicolumn{2}{c}{--} & \multicolumn{2}{c}{--} & \multicolumn{2}{c}{$54.11$ / $469.6\,$s / $33.5$ / $69.1$} \\
      EWC$^*$ (opt+Fisher) & \multicolumn{2}{c}{--} & \multicolumn{2}{c}{--} & \multicolumn{2}{c}{--} & \multicolumn{2}{c}{$54.11$ / $580.5\,$s / $27.1$ / $147.8$} \\
      \bottomrule
    \end{tabular}

    \parbox{0.96\textwidth}{\scriptsize
    For Qwen3-8B, four steps of \method{} take 5.44\,s at 2,894 tokens/s in 23.06\,GiB (vs.\ 5.22\,s in 16.72\,GiB for LoRA and 6.93\,s in 38.05\,GiB for Dense Upper-FFN).}
  \end{table}%
}

\newcommand{\FigAppPhaseDEff}[1][htbp]{%
  \begin{figure}[#1]
    \centering
    \includegraphics[width=0.92\textwidth]{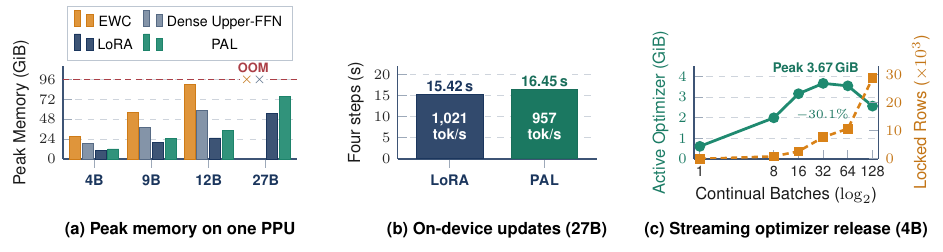}
    \caption{\textbf{Memory and runtime on one 96\,GiB PPU.}
    \textbf{(a)} Peak memory for the four methods timed in \cref{tab:phase_d_vram}. Dense Upper-FFN and EWC run out of memory at 27B.
    \textbf{(b)} Median time for four updates on Qwen3.5-27B with gradients accumulated on device. Labels inside the bars give throughput.
    \textbf{(c)} In a separate Qwen3.5-4B stream, idle-based locking releases Adam moments as rows are locked.}
    \label{fig:phase_d_eff}
  \end{figure}%
}

\newcommand{\TabAppGradCost}[1][!htbp]{%
  \begin{table}[#1]
    \caption{\textbf{Gradient computation in two-stage \method{}.} We replay the four updates in \cref{tab:cost} after warm-up. The first update selects the core. The next three compute FFN weight gradients either in full or only for the selected rows. Times and throughput are medians of three runs per on-device configuration. We time host accumulation once. Peak memory is the maximum over runs.}
    \label{tab:grad_cost}
    \renewcommand{\arraystretch}{1.15}
    \centering\footnotesize
    \setlength{\tabcolsep}{4pt}
    \begin{tabular*}{\linewidth}{@{\extracolsep{\fill}}lllccc@{}}
      \toprule
      Model & FP32 accumulation & Refinement gradients & Peak VRAM (GiB, $\downarrow$) & Four steps (s, $\downarrow$) & Tokens/s ($\uparrow$) \\
      \midrule
      \multirow{2}{*}{Qwen3.5-4B} & Device & Full matrices & \underline{$12.12$} & \underline{$6.38$} & \underline{$2{,}468$} \\
       & Device & Selected rows & $\mathbf{12.08}$ & $\mathbf{6.04}$ & $\mathbf{2{,}607}$ \\
      \midrule
      \multirow{3}{*}{Qwen3.5-27B} & Host & Full matrices & $\mathbf{59.82}$ & $258.69$ & $61$ \\
       & Device & Full matrices & $75.42$ & \underline{$20.51$} & \underline{$767$} \\
       & Device & Selected rows & \underline{$75.22$} & $\mathbf{16.36}$ & $\mathbf{962}$ \\
      \bottomrule
    \end{tabular*}
  \end{table}%
}

\newcommand{\TabAppCtxMem}[1][!htbp]{%
  \begin{table}[#1]
    \caption{\textbf{Recall after 32 sessions on Qwen3.5-4B.} Only Full Context sees the dialogue history at test time.
    Recall includes all 32 sessions. Protocol B skips two writes for all-layer LoRA and one for each other method.
    Dashes indicate missing evaluations. We rank adapted models within each protocol.}
    \label{tab:app_ctx_mem}
    \centering\footnotesize
    \setlength{\tabcolsep}{2.5pt}
    \begin{tabular*}{\linewidth}{@{\extracolsep{\fill}}llcccccccc@{}}
      \toprule
      & & & \multicolumn{2}{c}{Recall (\%, $\uparrow$)} & \multicolumn{3}{c}{General Capabilities (\%, $\uparrow$)} & \multicolumn{2}{c}{State (MiB, $\downarrow$)} \\
      \cmidrule(lr){4-5}\cmidrule(lr){6-8}\cmidrule(l){9-10}
      Protocol & Method & LR & Direct & Indirect & IFEval & HumanEval & GSM8K & Delta & End Opt. \\
      \midrule
      \multirow{2}{*}{\textcolor{figSlate}{Reference}}
       & \textcolor{figSlate}{Frozen} & -- & \textcolor{figSlate}{$0.0$} & \textcolor{figSlate}{$0.0$} & \textcolor{figSlate}{$75.8$} & \textcolor{figSlate}{$82.3$} & \textcolor{figSlate}{$53.2$} & \textcolor{figSlate}{$0.0$} & \textcolor{figSlate}{$0.0$} \\
       & \textcolor{figSlate}{Full Context} & -- & \textcolor{figSlate}{$96.9$} & \textcolor{figSlate}{$100.0$} & \textcolor{figSlate}{--} & \textcolor{figSlate}{--} & \textcolor{figSlate}{--} & \textcolor{figSlate}{$0.0$} & \textcolor{figSlate}{$0.0$} \\
      \midrule
      \multirow{5}{*}{\textbf{A. Dialogue}}
       & Dense Upper-FFN & 3e-5 & \underline{$3.1$} & $3.1$ & $60.1$ & $79.9$ & $50.4$ & $1080.0$ & $4320.0$ \\
       & LoRA (Upper-FFN) & 3e-4 & $0.0$ & $0.0$ & $74.7$ & \underline{$81.7$} & $58.2$ & $\mathbf{69.0}$ & \underline{$138.0$} \\
       & LoRA (All Linear) & 3e-4 & $0.0$ & $3.1$ & $31.4$ & $13.4$ & $19.3$ & $495.4$ & $990.8$ \\
       & \method{} (two-stage) & 3e-4 & $0.0$ & $0.0$ & $74.7$ & $80.5$ & \underline{$58.8$} & \underline{$431.4$} & $\mathbf{0.0}$ \\
       & \method{} (idle-lock) & 3e-4 & $\mathbf{6.3}$ & $\mathbf{6.3}$ & $\mathbf{78.6}$ & $\mathbf{82.9}$ & $\mathbf{59.7}$ & $967.0$ & $3438.0$ \\
      \midrule
      \multirow{5}{*}{\textbf{B. Generated QA}}
       & Dense Upper-FFN & 3e-6 & \underline{$31.3$} & \underline{$18.8$} & $\mathbf{78.7}$ & $\mathbf{82.9}$ & $51.3$ & $1080.0$ & $4320.0$ \\
       & LoRA (Upper-FFN) & 1e-4 & $9.4$ & $15.6$ & $76.2$ & $80.5$ & $49.7$ & $\mathbf{69.0}$ & \underline{$138.0$} \\
       & LoRA (All Linear) & 1e-4 & $6.3$ & $6.3$ & $73.0$ & $70.1$ & $22.7$ & $495.4$ & $990.8$ \\
       & \method{} (two-stage) & 3e-5 & $15.6$ & $15.6$ & $76.5$ & \underline{$82.3$} & $\mathbf{53.2}$ & \underline{$431.4$} & $\mathbf{0.0}$ \\
       & \method{} (idle-lock) & 1e-4 & $\mathbf{62.5}$ & $\mathbf{56.3}$ & \underline{$76.7$} & $81.7$ & \underline{$52.5$} & $997.6$ & $3583.1$ \\
      \bottomrule
    \end{tabular*}
  \end{table}%
}

\newcommand{\TabAppStagesMultimodal}[1][!htbp]{%
  \begin{table}[#1]
    \centering
    \caption{\textbf{Scores after each stage of the multimodal sequences.}
    M, L and V denote evaluation after mathematics, logic and video training, respectively.
    Scores are percentages. Bold marks the best value in each model block and underlining marks a unique runner-up.}
    \label{tab:stages}
    \footnotesize
    \setlength{\tabcolsep}{1.5pt}
    \begin{tabular*}{\linewidth}{@{\extracolsep{\fill}}l*{12}{c}@{}}
      \toprule
      &\multicolumn{3}{c}{MATH-500 $\uparrow$}&\multicolumn{2}{c}{ZebraLogic $\uparrow$}&\multicolumn{3}{c}{HumanEval $\uparrow$}&\multicolumn{3}{c}{MBPP $\uparrow$}&BWT $\uparrow$\\
      \cmidrule(lr){2-4}\cmidrule(lr){5-6}\cmidrule(lr){7-9}\cmidrule(lr){10-12}
      Method&M&L&V&L&V&M&L&V&M&L&V&(pp)\\
      \midrule
      \multicolumn{13}{@{}l}{\textbf{Qwen3.5-4B}}\\
      Dense Upper-FFN & $40.0$ & $8.2$ & $0.0$ & \underline{$10.9$} & $0.3$ & \underline{$81.1$} & $0.0$ & $0.0$ & $61.5$ & $0.0$ & $0.0$ & $-25.30$\\
      EWC & $\mathbf{43.2}$ & $9.0$ & $0.0$ & $10.6$ & $0.0$ & $\mathbf{82.3}$ & $0.0$ & $0.0$ & \underline{$61.9$} & $0.0$ & $0.0$ & $-26.90$\\
      LoRA & $38.2$ & $2.8$ & $4.0$ & $10.8$ & $9.8$ & $80.5$ & $0.0$ & $0.0$ & $60.3$ & $0.0$ & $0.0$ & $-17.60$\\
      O-LoRA & $37.6$ & $2.0$ & $4.6$ & $\mathbf{11.3}$ & $\mathbf{11.4}$ & $79.9$ & $0.0$ & $0.0$ & $59.1$ & $0.0$ & $0.0$ & $-16.45$\\
      \method{} (two-stage) & $40.2$ & \underline{$10.8$} & \underline{$10.6$} & $10.8$ & \underline{$10.7$} & $80.5$ & $0.0$ & $0.0$ & $\mathbf{63.4}$ & $0.0$ & $0.0$ & \underline{$-14.85$}\\
      \method{} (idle-lock) & \underline{$40.8$} & $\mathbf{38.6}$ & $\mathbf{33.6}$ & $10.4$ & $10.6$ & $79.3$ & $\mathbf{78.0}$ & $\mathbf{75.6}$ & $59.9$ & $\mathbf{51.8}$ & $\mathbf{50.2}$ & $\mathbf{-3.50}$\\
      \midrule
      \multicolumn{13}{@{}l}{\textbf{Gemma-3-12B}}\\
      Dense Upper-FFN & \underline{$36.4$} & $8.2$ & $1.8$ & \underline{$9.2$} & $0.0$ & $84.1$ & $0.6$ & $1.8$ & \underline{$50.2$} & $0.0$ & $0.4$ & $-21.90$\\
      EWC & $35.4$ & $5.8$ & $1.0$ & $\mathbf{9.5}$ & $0.0$ & $84.8$ & $9.1$ & $3.0$ & $\mathbf{51.4}$ & $0.0$ & $4.3$ & $-21.95$\\
      LoRA & $35.8$ & $2.4$ & $1.2$ & $8.7$ & $6.8$ & $84.8$ & $0.0$ & $80.5$ & $46.7$ & $0.0$ & \underline{$47.9$} & $-18.25$\\
      O-LoRA & $36.2$ & \underline{$29.8$} & $19.6$ & $8.2$ & $8.4$ & $83.5$ & $4.9$ & $81.7$ & $47.1$ & $0.0$ & $38.5$ & $-8.20$\\
      \method{} (two-stage) & $\mathbf{37.8}$ & $\mathbf{38.8}$ & $\mathbf{33.8}$ & $8.9$ & $\mathbf{9.1}$ & $\mathbf{86.0}$ & $\mathbf{85.4}$ & $\mathbf{85.4}$ & $48.6$ & $\mathbf{48.6}$ & $47.5$ & \underline{$-1.90$}\\
      \method{} (idle-lock) & $19.2$ & $20.8$ & \underline{$22.8$} & $9.1$ & \underline{$9.0$} & $84.8$ & \underline{$84.1$} & \underline{$84.1$} & $47.5$ & $\mathbf{48.6}$ & $\mathbf{48.6}$ & $\mathbf{+1.75}$\\
      \bottomrule
    \end{tabular*}
  \end{table}%
}

\newcommand{\TabAppStagesText}[1][!htbp]{%
  \begin{table}[#1]
    \centering
    \caption{\textbf{Scores after each stage of the text-only sequences.}
    M and L denote evaluation after mathematics and logic training, respectively.
    Scores are percentages. BWT is the change in MATH-500 from M to L.}
    \label{tab:stages_text}
    \footnotesize
    \setlength{\tabcolsep}{2pt}
    \begin{tabular*}{\linewidth}{@{\extracolsep{\fill}}l*{9}{c}@{}}
      \toprule
      &\multicolumn{2}{c}{MATH-500 $\uparrow$}&\multicolumn{2}{c}{ZebraLogic $\uparrow$}&\multicolumn{2}{c}{HumanEval $\uparrow$}&\multicolumn{2}{c}{MBPP $\uparrow$}&BWT $\uparrow$\\
      \cmidrule(lr){2-3}\cmidrule(lr){4-5}\cmidrule(lr){6-7}\cmidrule(lr){8-9}
      Method&M&L&M&L&M&L&M&L&(pp)\\
      \midrule
      \multicolumn{10}{@{}l}{\textbf{Qwen3-8B}}\\
      Dense Upper-FFN & $42.4$ & \underline{$45.6$} & $12.3$ & $10.7$ & \underline{$83.5$} & $0.0$ & $\mathbf{64.2}$ & $0.0$ & $\mathbf{+3.20}$\\
      EWC & $\mathbf{50.0}$ & $42.0$ & $12.9$ & \underline{$11.0$} & $\mathbf{89.6}$ & $0.0$ & $63.4$ & $16.7$ & $-8.00$\\
      LoRA & $41.2$ & $7.4$ & $9.5$ & $10.2$ & $81.1$ & $0.0$ & $62.6$ & $0.0$ & $-33.80$\\
      O-LoRA & $40.8$ & $17.0$ & $8.9$ & $10.7$ & $82.9$ & $0.0$ & $\mathbf{64.2}$ & $0.0$ & $-23.80$\\
      \method{} (two-stage) & \underline{$49.6$} & $\mathbf{49.2}$ & $\mathbf{16.7}$ & $10.3$ & $81.7$ & $\mathbf{82.9}$ & $63.4$ & $\mathbf{65.0}$ & $-0.40$\\
      \method{} (idle-lock) & $45.4$ & $45.4$ & \underline{$13.5$} & $\mathbf{14.1}$ & $82.3$ & \underline{$81.1$} & $63.0$ & \underline{$62.3$} & \underline{$0.00$}\\
      \midrule
      \multicolumn{10}{@{}l}{\textbf{Llama-3.1-8B}}\\
      Dense Upper-FFN & $34.8$ & $17.4$ & $1.0$ & $\mathbf{9.2}$ & $\mathbf{57.3}$ & $4.9$ & $\mathbf{25.7}$ & $0.8$ & $-17.40$\\
      EWC & $35.4$ & $16.4$ & $0.9$ & $9.1$ & $\mathbf{57.3}$ & $5.5$ & $23.7$ & $0.8$ & $-19.00$\\
      LoRA & \underline{$39.0$} & \underline{$38.2$} & $1.0$ & $9.0$ & $50.6$ & \underline{$25.6$} & $22.2$ & \underline{$23.7$} & \underline{$-0.80$}\\
      O-LoRA & $\mathbf{40.2}$ & $\mathbf{40.2}$ & $\mathbf{1.1}$ & $9.1$ & $51.2$ & $\mathbf{49.4}$ & $23.0$ & $\mathbf{28.8}$ & $\mathbf{0.00}$\\
      \method{} (two-stage) & $36.0$ & $14.8$ & $1.0$ & $8.8$ & $54.9$ & $14.6$ & \underline{$25.3$} & $0.0$ & $-21.20$\\
      \method{} (idle-lock) & $38.8$ & $35.4$ & $0.4$ & $9.0$ & $48.2$ & $21.3$ & $21.4$ & $5.8$ & $-3.40$\\
      \bottomrule
    \end{tabular*}
  \end{table}%
}

\newcommand{\FigAppParetoNorm}[1][!htbp]{%
  \begin{figure}[#1]
    \centering
    \includegraphics[width=0.95\textwidth]{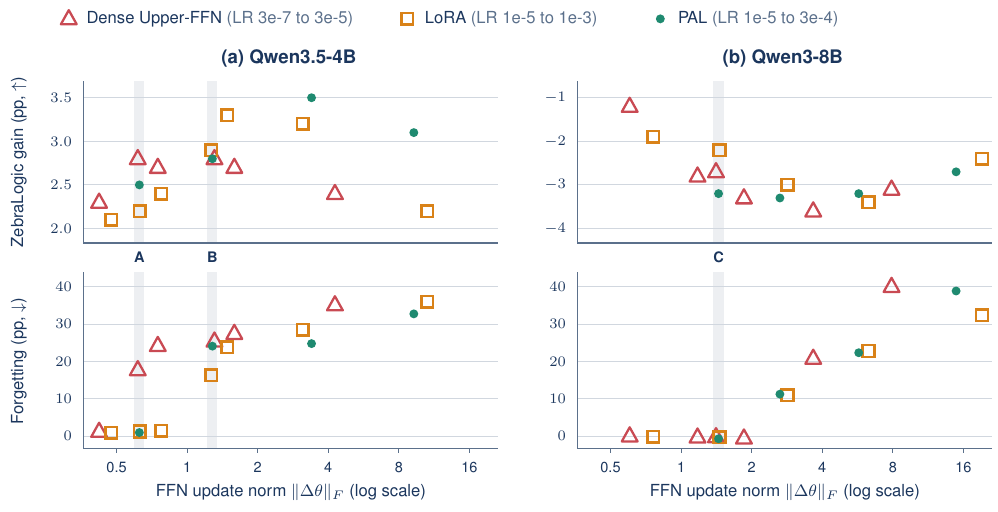}
    \caption{\textbf{ZebraLogic gain and off-domain forgetting across learning rates.}
    Each of 32 runs contributes one point per row. LR ranges span both models. Gain scales differ by model. Bands A--C mark the groups in \cref{tab:app_pareto_norm}.}
    \label{fig:app_pareto_norm}
  \end{figure}%
}

\newcommand{\TabAppParetoNorm}[1][!htbp]{%
  \begin{table}[#1]
    \caption{\textbf{ZebraLogic adaptation at matched update norms.}
    Each baseline norm is within $5\%$ of the \method{} norm in its group.
    Forgetting averages the drop from Frozen across eight off-domain tasks on 4B and seven on 8B.
    Negative values indicate an average improvement. HumanEval and IFEval show final scores.}
    \label{tab:app_pareto_norm}
    \centering\footnotesize
    \renewcommand{\arraystretch}{1.12}
    \setlength{\tabcolsep}{2pt}
    \begin{tabular*}{\linewidth}{@{\extracolsep{\fill}}llcccccc@{}}
      \toprule
      Group & Method & LR & Update norm & Logic gain & Forgetting & HumanEval & IFEval \\
       & & & $\|\Delta\theta\|_F$ & (pp, $\uparrow$) & (pp, $\downarrow$) & (\%, $\uparrow$) & (\%, $\uparrow$) \\
      \midrule
      \textbf{A} & Dense Upper-FFN & 2.124e-6 & 0.616 & $\mathbf{+2.80}$ & $+17.73$ & 25.6 & \textbf{75.0} \\
      Qwen3.5-4B & LoRA & 1.855e-5 & 0.628 & $+2.20$ & \underline{$+1.23$} & \underline{81.1} & \textbf{75.0} \\
       & \method{} (two-stage) & 1e-5 & 0.626 & \underline{$+2.50$} & $\mathbf{+0.94}$ & \textbf{82.3} & 74.9 \\
      \midrule
      \textbf{B} & Dense Upper-FFN & 7.079e-6 & 1.308 & $+2.80$ & $+25.39$ & 0.0 & 66.5 \\
      Qwen3.5-4B & LoRA & 7.618e-5 & 1.265 & $\mathbf{+2.90}$ & $\mathbf{+16.31}$ & \textbf{32.9} & \textbf{76.5} \\
       & \method{} (two-stage) & 3e-5 & 1.282 & $+2.80$ & \underline{$+24.06$} & 0.0 & \underline{74.1} \\
      \midrule
      \textbf{C} & Dense Upper-FFN & 1.645e-6 & 1.409 & \underline{$-2.70$} & $-0.21$ & \textbf{81.7} & 75.8 \\
      Qwen3-8B & LoRA & 3e-5 & 1.457 & $\mathbf{-2.20}$ & \underline{$-0.31$} & \textbf{81.7} & \underline{76.7} \\
       & \method{} (two-stage) & 1e-5 & 1.445 & $-3.20$ & $\mathbf{-0.73}$ & 81.1 & \textbf{77.3} \\
      \bottomrule
    \end{tabular*}
  \end{table}%
}

\newcommand{\FigAppParetoSelfCot}[1][!htbp]{%
  \begin{figure}[#1]
    \centering
    \includegraphics[width=0.95\textwidth]{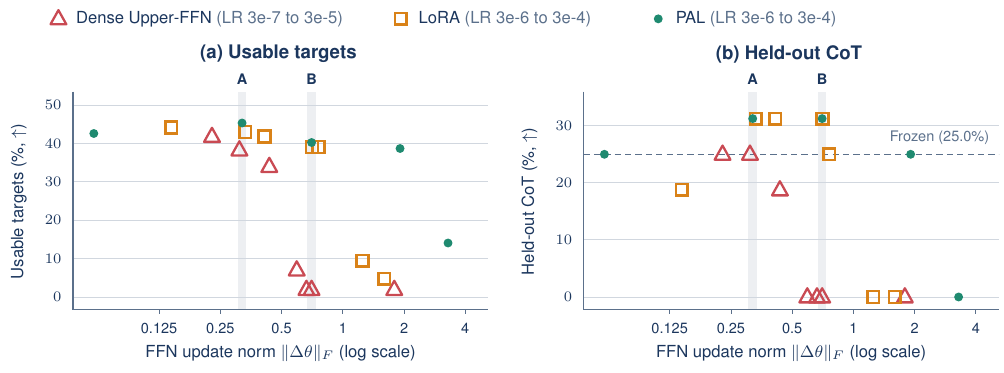}
    \caption{\textbf{Usable targets and held-out reasoning across learning rates on Qwen3.5-4B.}
    Each panel shows 19 runs. Bands A and B mark the $\pm5\%$ intervals around the \method{} norms in \cref{tab:app_pareto_selfcot}.}
    \label{fig:app_pareto_selfcot}
  \end{figure}%
}

\newcommand{\TabAppParetoSelfCot}[1][!htbp]{%
  \begin{table}[#1]
    \caption{\textbf{Closed-loop online self-distillation at matched update norms on Qwen3.5-4B.}
    Active batches contain at least one usable target. We measure yield over 256 stream questions and evaluate the last three columns after adaptation.
    Frozen reaches correct consensus on $25.0\%$ of 16 held-out questions and answers $14.1\%$ of stream questions correctly in direct mode.}
    \label{tab:app_pareto_selfcot}
    \centering\footnotesize
    \renewcommand{\arraystretch}{1.12}
    \setlength{\tabcolsep}{2pt}
    \begin{tabular*}{\linewidth}{@{\extracolsep{\fill}}llccccccc@{}}
      \toprule
      Group & Method & LR & Update norm & Active & Usable targets & Held-out CoT & Direct revisit & MATH-500 \\
       & & & $\|\Delta\theta\|_F$ & batches & (\%, $\uparrow$) & (\%, $\uparrow$) & (\%, $\uparrow$) & (\%, $\uparrow$) \\
      \midrule
      \multirow{3}{*}{\textbf{A}} & Dense Upper-FFN & 5.645e-7 & 0.310 & 16/16 & 38.3 & 25.0 & \textbf{8.6} & \textbf{23.8} \\
       & LoRA & 7.487e-6 & 0.331 & 16/16 & \underline{43.0} & \textbf{31.3} & \textbf{8.6} & 23.4 \\
       & \method{} (two-stage) & 1e-5 & 0.320 & 16/16 & \textbf{45.3} & \textbf{31.3} & 7.8 & \textbf{23.8} \\
      \midrule
      \multirow{3}{*}{\textbf{B}} & Dense Upper-FFN & 1.067e-5 & 0.702 & 1/16 & 2.0 & 0.0 & 6.6 & 6.8 \\
       & LoRA & 2.604e-5 & 0.706 & \textbf{16/16} & \underline{39.1} & \textbf{31.3} & \underline{7.4} & \textbf{24.6} \\
       & \method{} (two-stage) & 3e-5 & 0.702 & \textbf{16/16} & \textbf{40.2} & \textbf{31.3} & \textbf{9.0} & \underline{23.2} \\
      \bottomrule
    \end{tabular*}
  \end{table}%
}

\begin{document}

\twocolumn[
  \icmltitle{Profile, Adapt, Lock: Row-Sparse Fine-Tuning\texorpdfstring{\\}{ }%
    for Continual and Test-Time Adaptation}

  \icmlsetsymbol{corres}{$\dagger$}

  \begin{icmlauthorlist}
    \icmlauthor{Choo Sin Wai}{tsinghua,xpeng}
    \icmlauthor{Dake Zhong}{tsinghua,xpeng}
    \icmlauthor{Jingye Zhang}{tsinghua}
    \icmlauthor{Zirong Ding}{tsinghua}
    \icmlauthor{Kangjie Chen}{xpeng}
    \icmlauthor{Dongbin Zhang}{xpeng}
    \icmlauthor{Zhifang Liu}{tsinghua}
    \icmlauthor{Boyang Wang}{corres,xpeng}
    \icmlauthor{Haoqian Wang}{corres,tsinghua}
  \end{icmlauthorlist}

  \icmlaffiliation{tsinghua}{Tsinghua University}
  \icmlaffiliation{xpeng}{XPeng Motors}
  \icmlcorrespondingauthor{\newline\mbox{Boyang Wang}}{\href{mailto:wangby7@xiaopeng.com}{wangby7@xiaopeng.com}}
  \icmlcorrespondingauthor{\newline\mbox{Haoqian Wang}}{\href{mailto:wanghaoqian@tsinghua.edu.cn}{wanghaoqian@tsinghua.edu.cn}}
  \icmlkeywords{Continual Fine-Tuning, Sparse Fine-Tuning, Test-Time Adaptation, Foundation Models, Catastrophic Forgetting}

  \vskip 0.3in
]

\printAffiliationsAndNotice{%
  Choo Sin Wai \textless{}\href{mailto:caosw25@mails.tsinghua.edu.cn}{caosw25@mails.tsinghua.edu.cn}\textgreater{}\newline
}

\begin{abstract}
  Continual fine-tuning of foundation models must preserve both newly learned tasks and pretrained capabilities.
  We introduce \emph{Profile, Adapt, Lock} (\method{}), an in-place fine-tuning method that requires neither replay nor changes to the inference graph.
  In one forward pass over \uprobe{}, \method{} profiles row activity in the upper gated feed-forward layers across ten text and multimodal capabilities.
  An $L_p$ envelope highlights rows that specialize in a single skill.
  \method{} adapts rows that respond strongly to the new task and weakly to prior skills.
  Once a row is committed, \method{} locks its weights and releases its optimizer state.
  The row remains active in the forward pass.
  On continual sequences spanning mathematics, logic puzzles and video reasoning, two-stage \method{} beats all four supervised baselines in final average accuracy on three of four checkpoints, including both vision-language models, and yields the least off-domain forgetting after logic training alone.
  On these three models, only \method{} exceeds the frozen model while preserving code generation and instruction following, via two-stage commit on Gemma-3-12B and Qwen3-8B and idle-based locking on Qwen3.5-4B and Qwen3-8B.
  In closed-loop online self-distillation across five reasoning models, \method{} uniquely sustains the chain-of-thought consensus needed to generate reliable training targets.
\end{abstract}

\section{Introduction}
\label{sec:intro}

  \begin{figure}[t]
    \centering
    \resizebox{\columnwidth}{!}{\input{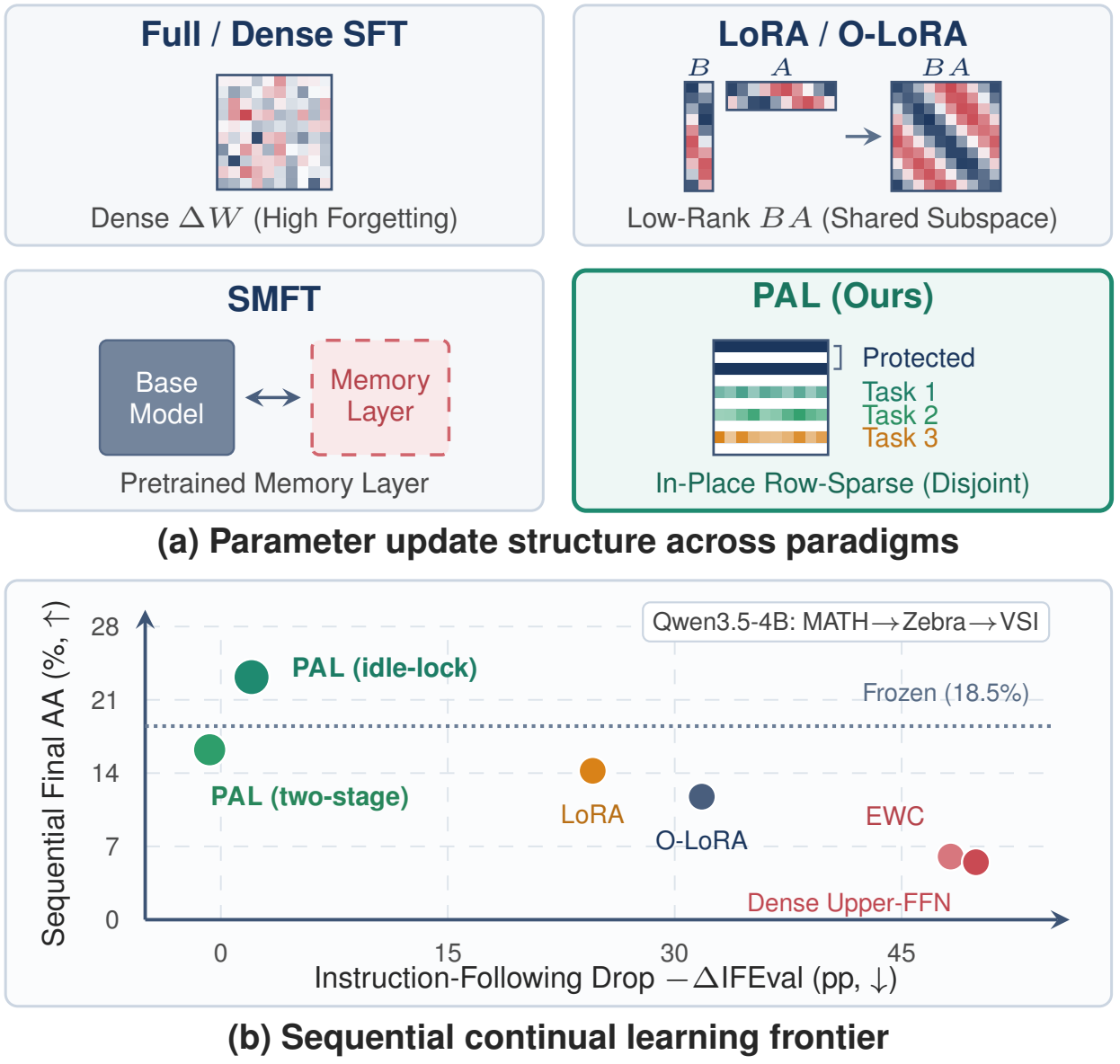}}
    \caption{\textbf{Where to update a pretrained model.}
    (a) \method{} selects rows within existing gated feed-forward layers.
    (b) After Qwen3.5-4B learns mathematics, logic puzzles and video reasoning in sequence, idle-based locking improves average accuracy over Frozen with little change in instruction following. Higher accuracy and smaller drops are better.}
    \label{fig:teaser}
  \end{figure}%

Consider a model that first learns to solve mathematics problems, then to return the solution to a logic puzzle as a JSON grid, and finally to reason about a scene in a video.
Each task changes what a useful answer looks like.
The grid format that makes a puzzle solution easy to verify can make an otherwise correct Python program fail to execute.
An evaluation restricted to the latest task would miss both this failure and any loss of the mathematics learned earlier.
Continual fine-tuning must therefore account for two kinds of retention, one on tasks encountered during adaptation and another on capabilities the model brought to the sequence.

\TabParadigms

One way to limit interference is to restrict where new information can be written.
Low-rank adapters \citep{hu2022lora,wang2023olora} reduce the number of trainable parameters, yet a low-rank update can still change every output coordinate.
EWC \citep{kirkpatrick2017overcoming} discourages changes to weights important to earlier tasks, but its importance estimates may miss skills absent from the adaptation stream.
Sparse memory fine-tuning \citep{lin2025smft} updates selected slots in a pretrained memory layer.

\method{} uses the feed-forward layers already present in a pretrained model as a sparse memory (\cref{tab:paradigms}).
We select rows that respond strongly to the new task and weakly to the capabilities we want to preserve.
Each hidden coordinate in a gated feed-forward network (FFN) controls how much one vector contributes to the layer output.
Changing that vector has little direct effect on inputs for which the coordinate is inactive.

A row used almost exclusively for code can appear inactive when its responses are averaged over a diverse collection of prompts.
A single-layer readout-drift analysis motivates measuring activity separately for each capability in a single pass over \uprobe{}.
An $L_p$ envelope gives greater weight to a row's strongest responses across capabilities, helping \method{} protect specialist rows as it selects where to write.

A row that was available at deployment may become important after the first task.
To protect newly learned weights, we use two forms of locking.
With known task boundaries, a short exploratory phase identifies a small set of rows to refine and lock.
Without boundaries, the model can continue to select different rows from batch to batch and lock heavily updated rows once they fall idle.
Locking a row releases its optimizer state while preserving the update in the model itself.
The resulting checkpoint needs no replay buffer, task identifier or additional inference module.

The two kinds of retention can diverge in practice.
On Qwen3-8B, dense fine-tuning of the upper FFNs improves mathematics accuracy during logic training, yet the model then fails every problem on two code benchmarks.
Both variants of \method{} preserve code generation and finish with higher average accuracy across the two tasks than the frozen model.
On Qwen3.5-4B, idle-based locking improves on the frozen model in all three domains while retaining much of its coding ability (\cref{fig:teaser}).

In online self-distillation, retention also affects what the model can learn next.
After learning to answer directly, it must still reason through new questions to generate its next training targets.

We summarize our main contributions as follows:
\begin{itemize}
  \item We use a single-layer readout-drift analysis to motivate row selection in \method{}. An $L_p$ envelope over \uprobe{} profiles helps protect rows that specialize in a single skill.
  \item We introduce two-stage commit for streams with task boundaries and idle-based locking for streams without them. Both release optimizer state for locked rows. We demonstrate two-stage commit at 27B on one 96\,GiB accelerator.
  \item We evaluate seven checkpoints across two training settings. On three of four checkpoints, two-stage commit outperforms all four supervised baselines in final average accuracy and yields the least average off-domain forgetting after logic training alone. In online self-distillation, it ranks first among adapted methods in both usable target yield and correct consensus on held-out questions for all five reasoning models.
\end{itemize}

\FigMethod

\section{Preliminaries and Problem Formulation}
\label{sec:prelim}

Consider an off-the-shelf pretrained foundation model parameterized by $\theta_0$ and evaluated on a broad suite of pre-existing capabilities $\{\calT_c\}_{c=1}^{C}$ spanning multilingual language modeling, factual knowledge, reasoning, code, instruction following, and, for vision-language models, multimodal perception.
After deployment, adaptation streams $\calD^{(1)}, \dots, \calD^{(B)}$ arrive sequentially without access to pretraining replay buffers.
At step $b$, an adaptation rule produces $\theta_b = \theta_{b-1} + \Delta \theta^{(b)}$, accumulating a total weight change $\Delta \theta = \sum_{b=1}^{B} \Delta \theta^{(b)}$.

\paragraph{Offline continual fine-tuning.}
Each stream $\calD^{(b)} = \{(x_i, y_i)\}_{i=1}^{N_b}$ contains labeled examples from domain $d_b$ and is optimized with the answer-masked cross-entropy loss
\begin{equation}
  \calL_{\text{sup}}(\theta; \calD^{(b)})
  = -\frac{1}{|\calD^{(b)}|} \sum_{(x,y)\in \calD^{(b)}} \ell_{\text{ans}}(\theta; x, y),
  \label{eq:sup_loss}
\end{equation}
where $\ell_{\text{ans}}(\theta; x, y) = \frac{1}{|y|}\sum_{t=1}^{|y|} \log p_\theta(y_t \mid x, y_{<t})$ averages token log-likelihoods over the target span.
In sequential adaptation we carry the weights from one domain to the next. In single-domain adaptation we start from the same pretrained checkpoint for each domain and measure how training on it affects other tasks.

\paragraph{Closed-loop online self-distillation.}
Each incoming batch contains unlabeled questions.
The current model samples eight reasoning trajectories per question and retains an answer if at least six samples agree.
It then trains on these answers in direct-answer mode using \cref{eq:sup_loss}.
The updated model generates the targets for the next batch.
We measure whether it can still reach correct consensus on held-out questions and how its other capabilities change.

\section{Profile, Adapt, Lock}
\label{sec:method}

\method{} profiles the pretrained model once and uses these profiles to select rows throughout adaptation.
With known task boundaries, it locks the refined rows at the end of each segment.
Without boundaries, it locks heavily updated rows after they fall idle (\cref{fig:method}).

\subsection{Row Selection in Gated FFNs}
\label{sec:ffn_division}

A gated FFN maps a token representation $x\in\R^d$ to $W_{\text{down}}h(x)$, where $h(x)=\sigma(W_{\text{gate}}x)\odot(W_{\text{up}}x)$ \citep{shazeer2020glu}.
Each hidden coordinate $j$ pairs a row of $W_{\text{gate}}$ and a row of $W_{\text{up}}$ with a column of $W_{\text{down}}$.
We update these three vectors together and refer to them as a \emph{row}.
The same grouping applies to Transformers and hybrid Gated DeltaNet models \citep{yang2024gated}.

What makes a row a good candidate for adaptation?
Consider a row that fires on logic puzzles but is silent on code.
Changing its output column alone affects the layer output on puzzles and leaves it unchanged on code.
The gate and up projections can also change whether the row fires.
We separate these effects by comparing a layer before and after a fixed update to rows $\calS$ at the same input $x$.
The change in the down projection contributes $\Delta W_{\text{down}}h(x)$, while the updated projection acts on the change in activations (\cref{eq:ffn_decomp}).

For inputs drawn from $\calT_c$, let $\mu_c>0$ be the mean absolute activation across coordinates and inputs before the update.
We normalize each row's activity as $f_j^{(c)}=\E_{x\sim\calT_c}|h_j(x)|/\mu_c$ and combine the $C$ profiles into the $L_p$ score $f_j^{\text{bg}}(p)$ defined below.
For $1\le p\le\infty$, the direct term satisfies
\begin{equation}
  \begin{aligned}
    \max_{1 \le c \le C} &\frac{\E_{x \sim \calT_c}\big[\|\Delta W_{\text{down}} h(x)\|_2\big]}{\mu_c} \\
    &\le C^{1/p} \sum_{j \in \calS} \|\Delta w_{\text{down},j}\|_2\, f_j^{\text{bg}}(p),
  \end{aligned}
  \label{eq:drift_bound}
\end{equation}
where $C^{1/\infty}=1$.
For a fixed column update norm, lowering a row's background score reduces its contribution to this bound.
This motivates using background activity to rank candidates.
The score alone cannot determine how much the gate and up updates change $h(x)$ or how earlier layers change $x$ (\cref{app:proof_dilution}).

Across seven checkpoints, rows with $f_j^{\text{bg}}<1$ are more common in the upper quarter of FFNs than in earlier layers (\cref{fig:app_headroom}).
We update only these upper FFN layers $\calL_{\text{last}}$ and freeze all other parameters.

\subsection{\uprobe{} Calibration and $L_p$ Activation Envelopes}
\label{sec:uprobe_envelope}

The maximum in \cref{eq:drift_bound} covers only the skills we probe.
A row that is quiet on prose may respond strongly to mathematical reasoning or visual questions.
Before adaptation, we profile each checkpoint in a single forward pass without gradients over the ten text and multimodal capability buckets of \uprobe{}.
We record the input to \texttt{down\_proj} on all prose tokens and on assistant responses in the other buckets.
This includes reasoning traces while excluding visual patches, which can otherwise dominate the token count.
We normalize each profile to unit mean within its layer and cache it for reuse throughout adaptation (\cref{app:uprobe_diag}).

Even with broad coverage, averaging can obscure a strong response in a single bucket.
For example, a row with normalized activity $M$ on code and zero elsewhere receives a mean score of $M/C$.
It can rank below a row with weak responses in every bucket (\cref{cor:dilution}).
We give such responses more weight with an $L_p$ activation envelope
\begin{equation}
  f_j^{\text{bg}}(p) = \left(\frac{1}{C} \sum_{c=1}^{C} \big(f_j^{(c)}\big)^p\right)^{1/p}, \qquad 1\le p<\infty.
  \label{eq:envelope}
\end{equation}
At $p=1$ this is the arithmetic mean.
At $p=\infty$ we take the maximum, so only rows below the layer mean in every bucket score below one.
Our default $p=4$ gives the code specialist a score of $M/C^{1/4}$.
This raises its penalty relative to the mean while leaving more rows with low scores than the maximum does (\cref{tab:app_uprobe}).
We write $f_j^{\text{bg}}=f_j^{\text{bg}}(4)$ below.

\subsection{Sparse Updates and Row Locking}
\label{sec:core_commit}

When new adaptation data arrive, \method{} first measures mean target-token activations $f_j^{\text{cur}}$ to find which rows are most active on the current inputs.
At the same time, the offline background score $f_j^{\text{bg}}$ and a decaying historical write-energy trace $\bar{e}_j$ lower the priority of rows tied to old skills or heavily updated recently.
Excluding any rows already in the locked set $\calR$, both signals combine into the row selection score
\begin{equation}
  \mathrm{Spec}_j =
  \begin{cases}
    \dfrac{f_j^{\text{cur}}}{\tau_0 + f_j^{\text{bg}} + \kappa_{\text{cl}}\, \bar{e}_j}, & j \notin \calR, \\[8pt]
    -\infty, & j \in \calR,
  \end{cases}
  \label{eq:spec}
\end{equation}
where $\tau_0 > 0$ stabilizes small denominators and $\kappa_{\text{cl}} > 0$ weights historical write energy.
Using a soft penalty instead of hard-masking background hubs still lets updates recruit moderately active rows if no quiet row carries useful signal for the new domain.
We pick the top-$k$ candidate rows per adapted layer, backpropagate solely through $\calL_{\text{last}}$, and update only those coordinates with sparse FP32 Adam whose master weights, moments, and per-row step counters are allocated lazily.

\TabSeqMain

\AlgMethod

The calibration profiles describe the pretrained model.
They cannot anticipate which rows will become important for a newly learned task.
We track each selected row's write energy $e_{l,j}=\|g_{l,j}\|_F^2/s_l$, where $g_{l,j}$ groups its three gradients and $s_l$ is a fixed layer scale (\cref{tab:app_hyperparams}).
The decaying trace $\bar e_{l,j}$ discourages repeated selection, while cumulative energy $E_{l,j}$ determines which updates to protect (\cref{alg:envsparse}).
Locking excludes a row from future selection while keeping it available to every forward pass.

\paragraph{Two-stage sparse commit.}
When a segment has a known boundary, we first explore candidate rows for $S_{\text{scout}}$ steps.
The union of these sets can grow with each step even when the per-step budget is small.
We rank the union by cumulative energy and refine only the highest-ranked rows, the core $\calC_l$.
We restore all other candidates to their pre-segment weights and release their optimizer state.
For a fixed layer input, this removes both terms of \cref{eq:ffn_decomp} for each restored row.
In supervised adaptation, two batches each nominate 5\% of rows per layer, and the top 5\% form the core for the rest of the domain.
In online self-distillation, one step selects the smallest prefix covering a fraction $\rho$ of candidate energy, capped at $Q$ rows.
Three further steps refine this core.
At segment end, we lock the core and release all remaining Adam state.

\paragraph{Idle-based locking.}
Without task boundaries, we select rows afresh at every step.
A row becomes eligible for locking when it has gone unselected for $T_{\text{cool}}$ consecutive steps and its cumulative energy reaches $\theta_{\text{seal}}$.
We lock up to $C_{\text{seal}}$ eligible rows per layer in descending energy order and release their optimizer state.
This lets the model recruit new rows as the data change.

Supervised domain cores remain disjoint throughout the sequence.
For example, logic training can change the inputs to a locked mathematics row but cannot overwrite its weights.
For idle-based locking and online commits, a new lock inherits the row's cumulative energy, including any refinement steps.
Existing priorities decay at each idle-lock step or online batch boundary.
When a layer exceeds its lock budget, we unlock the lowest-priority rows.
This permits future writes while leaving the stored weights intact.

Two-stage commit releases all state at a known boundary, while idle-based locking retains state for rows that the next batch may still need (\cref{sec:phase_d}).
Both operate directly on the pretrained weights, so the same selection and locking rules apply to supervised examples and to answers generated by the model itself.

\TabZebraMain[t!]

\TabOnlineMain[t!]

\section{Experiments}
\label{sec:experiments}\label{sec:exp_setup}

We test whether models can learn successive tasks while retaining skills outside the sequence.
We compare \method{} with Dense Upper-FFN, online EWC and rank-16 LoRA, adding O-LoRA for supervised adaptation.
All methods adapt the upper quarter of FFN blocks.
We train and evaluate on 96\,GiB Alibaba Cloud PPU-ZW810E accelerators (PPUs).
Appendix~\ref{app:exp_details} gives the protocols and complete results.

\subsection{Sequential Continual Adaptation}
\label{sec:phase_b}

All four models see problems from the MATH training split followed by logic grids from Emulated-Inc.
Qwen3.5-4B and Gemma-3-12B continue with video questions from SPAR-7M.
Weights carry over between domains without replay.
We evaluate these domains on MATH-500, ZebraLogic and VSI-Bench \citep{yang2025vsibench}, respectively.
We measure final average accuracy and backward transfer (BWT) within the sequence and test general capabilities separately.

Two-stage \method{} outperforms all four baselines in final average accuracy on both vision-language models and Qwen3-8B (\cref{tab:seq_compact}).
It also exceeds Frozen on Gemma-3-12B and Qwen3-8B.

On Qwen3.5-4B, only idle-based locking beats Frozen, improving on all three domains.
Both variants still produce working code after mathematics, but only idle-based locking does so after logic (\cref{tab:stages}).
With a fixed core, the model finishes below Frozen and passes no code tests.

On Gemma-3-12B, two-stage commit preserves mathematics better than O-LoRA and leads on video reasoning.
LoRA and two-stage commit finish with nearly identical MBPP scores.
Neither LoRA nor O-LoRA solves a single MBPP problem after logic training (\cref{tab:stages}).
Both recover during video adaptation.
With two-stage commit, MBPP accuracy stays close to Frozen at every stage.

On Qwen3-8B, BWT alone would favor Dense Upper-FFN.
Its mathematics score rises after logic training, yet none of its programs pass on HumanEval or MBPP.
Both \method{} variants stay close to Frozen on these benchmarks and tie for the highest final average accuracy.
The same task order yields a different outcome on Llama-3.1-8B, where O-LoRA preserves mathematics and code generation and achieves the highest final average accuracy.

\subsection{Single-Domain Adaptation to Logic Puzzles}
\label{sec:zebra}

We reset each model to its pretrained weights, train only on Emulated-Inc grids and measure in-domain gain on ZebraLogic.
With two-stage commit, \method{} has the lowest average off-domain forgetting on Qwen3.5-4B, Gemma-3-12B and Qwen3-8B (\cref{tab:zebra}).

Code generation shows the clearest difference on Gemma-3-12B and Qwen3-8B.
Every baseline falls to zero on MBPP, while \method{} matches or exceeds Frozen and stays close on HumanEval and IFEval.
On Llama-3.1-8B, LoRA achieves both the largest in-domain gain and the least forgetting.

On Qwen3.5-4B, \method{} largely preserves instruction following, but all five methods score zero on both code benchmarks.
Some two-stage outputs wrap working Python in a JSON object, echoing the format of the logic grids.
Extracting the code recovers passing solutions on both benchmarks (\cref{fig:mechanism_calib}a).
All comparisons use the original outputs, and Appendix~\ref{app:pareto_norm} analyzes learning-rate and update-norm trade-offs on ZebraLogic.

\subsection{Closed-Loop Online Self-Distillation}
\label{sec:phase_c}

We train five reasoning models to answer GSM8K questions \citep{cobbe2021gsm8k} with bare numeric targets drawn from their own chain-of-thought (CoT) samples, admitting answers supported by at least six of eight trajectories.
Agreement alone can admit wrong answers, so we also measure held-out correct consensus (\cref{tab:online_retention}, with 95\% intervals in \cref{tab:phase_c_selfcot}).

Across all five models, two-stage \method{} leads the adapted methods in usable target yield, held-out correct consensus, MATH-500 and GSM8K.
It also leads in direct revisit accuracy on four models.
On R1-Llama-8B, all three baselines score zero on MBPP and nearly zero on HumanEval, while \method{} continues to generate working code on both.

Can the size of the weight update explain how long a model sustains its own supervision?
We compared runs with nearly identical final FFN update norms on one Qwen3.5-4B stream (\cref{tab:app_pareto_selfcot}, group B).
Dense Upper-FFN, LoRA and \method{} each yielded five usable targets in the first batch.
Dense Upper-FFN produced none thereafter, while LoRA and \method{} supplied targets in every subsequent batch.

\subsection{Ablation Studies}
\label{sec:phase_ablation}

\TabCostMain

\paragraph{Background calibration.}
On Qwen3.5-4B, all three \uprobe{} aggregation rules yield more usable targets than the same update without calibration (\cref{tab:bg_ablation}).
The mean yields the most targets but leaves the rate of correct consensus unchanged, whereas both $L_4$ and the maximum raise correct consensus, with the maximum scoring highest.
Our default $L_4$ penalizes specialist rows more than the mean does, while keeping more rows at low background scores than the maximum (\cref{cor:dilution,tab:app_uprobe}).
These scores adjust a row's rank without excluding it from selection.

\paragraph{Update scope and row selection.}
At a matched upper-FFN budget, Grad-TopK and Random reselect rows each step, while two-stage commit refines a fixed core after exploration.
On Qwen3.5-4B, \method{} achieves the lowest forgetting of the three while nearly matching Grad-TopK in domain gain (\cref{tab:scope}).
Broader-scope controls (All-layer LoRA and 4-GPU FSDP Full SFT) trade substantially larger trainable scopes for higher in-domain gain or lower aggregate forgetting.

\paragraph{Hard locking and soft penalties.}
Soft penalties leave previously selected rows eligible for later writes.
We compare hard locking with two soft penalties at their respective learning rates on a four-stage Qwen3.5-4B sequence that includes MBPP (\cref{tab:app_hard_vs_soft}).
Hard locking achieves the highest final average accuracy, with the largest advantage on the first task, mathematics.

\subsection{Efficiency}
\label{sec:phase_d}

With two-stage commit, \method{} achieves throughput comparable to rank-16 LoRA from 4B to 27B (\cref{tab:cost,tab:phase_d_vram}).
After one full-gradient scout step, refinement computes FFN weight gradients only for the selected rows, raising 27B on-device throughput by 25.3\% over full-matrix gradients (\cref{tab:grad_cost}).

\method{} cuts peak memory by 85\% versus Full SFT at 4B and scales to 27B on one 96\,GiB PPU, where Full SFT, Dense Upper-FFN and EWC run out of memory.
Optional host gradient accumulation lowers 27B memory below 60\,GiB (\cref{tab:grad_cost}).
Two-stage commit frees all Adam state between domains (\cref{tab:seq_memory}), while idle-based locking reduces active Adam memory by 30.1\% from batch 32 to 128 (\cref{fig:phase_d_eff}).
Both modes write in place, leaving inference unchanged.

\TabScopeControls[t]

\section{Related Work}
\label{sec:related}

\paragraph{Continual fine-tuning.}
EWC and SI penalize changes to parameters important to earlier tasks \citep{kirkpatrick2017overcoming,zenke2017si}.
LwF encourages the model to reproduce its earlier predictions on new inputs \citep{li2017lwf}.
A stream of mathematics and logic problems may never exercise code generation.
\uprobe{} profiles the rows active on such skills before the first task arrives.
LoRA and DoRA use low-rank factors \citep{hu2022lora,liu2024dora}, and O-LoRA encourages orthogonality between task subspaces \citep{wang2023olora}.
Even orthogonal updates can modify the same FFN rows.
\method{} limits which rows can change without imposing a low-rank factorization.

\paragraph{Sparse memory and parameter isolation.}
PackNet prunes weights and applies task masks at inference \citep{mallya2018packnet}.
\method{} locks rows against updates while keeping them available to every task.
The key--value view of FFNs \citep{geva2021transformer} has guided the design of methods for editing factual associations \citep{meng2023memit,wang2024wise,fang2025alphaedit}.
For continual learning, SPU selects individual weights by gradient magnitude \citep{zhang2024spu}.
SMFT ranks slots in a pretrained memory layer by their access frequency relative to a background corpus \citep{lin2025smft}.
We apply a related criterion to native FFN rows, measuring background activity separately for each capability.

\paragraph{Test-time learning and self-distillation.}
Test-time training draws supervision from the input sequence \citep{sun2024ttt,sun2025ttte2e}.
SDFT and SDPO condition the teacher on demonstrations and environmental feedback, respectively \citep{shenfeld2026sdft,hubotter2026sdpo}.
\citet{huang2023selfimprove} use agreement among sampled solutions to select answers and rationales for fine-tuning.
In our closed loop, the model trains on the answer alone and must still reason to generate targets for the next batch.

\section{Conclusion and Limitations}
\label{sec:conclusion}

\method{} protects both pretrained and newly acquired skills during in-place fine-tuning.
Activity profiles from \uprobe{} steer updates away from FFN rows that support skills absent from the training sequence.
Row locking preserves earlier updates while keeping the locked rows available to every task at inference.
With two-stage commit, \method{} outperforms all four supervised baselines in final average accuracy on three of four checkpoints, including both vision-language models.
The stage-by-stage results on Gemma-3-12B show what final accuracy can miss.
LoRA recovers its ability to solve programming problems during video training, whereas \method{} retains it through the intervening logic task.
Retaining a skill matters especially when the next update depends on it.
In closed-loop self-distillation, all five models continue to reason through new questions to generate training targets even as they learn to answer directly.

\paragraph{Limitations.}
Our sequences span two or three domains in a fixed order, and margins over low-rank adapters vary across models.
On the shorter sequence, O-LoRA preserves math and code on Llama-3.1-8B and attains the highest final accuracy.
Over longer streams, lock recycling by past write energy does not measure whether a stored fact remains useful.

\paragraph{Future work.}
Our pilot suggests that \method{} could support personalization across conversations.
After training on self-generated question--answer pairs, Qwen3.5-4B recalled user preferences from indirect cues without access to the original dialogues (\cref{app:context_memory}).
Periodic recalibration with \uprobe{} could identify locked rows suitable for reuse.
The central question is whether selective row reuse enables the model to adapt to changing preferences while preserving unrelated memories and general skills.

\newpage
\section*{AI Use Statement}
Large language model assistants were used during research and manuscript preparation for code refactoring, experiment-script debugging, plotting assistance, data cross-checks, drafting and English prose editing.
The authors are responsible for the experimental design, analysis and claims in this paper.

\section*{Impact Statement}
This paper advances continual and test-time fine-tuning of foundation models by lowering single-GPU memory barriers and mitigating catastrophic forgetting.
As with any online self-updating deployment, safety-critical applications should include dedicated safety-alignment buckets inside \uprobe{} to guard against unintended behavioral drift.

\bibliography{references}
\bibliographystyle{icml2027}

\newpage
\appendix
\onecolumn

\section{Analysis of Gated FFN Updates}
\label{app:proof_dilution}

Two questions guide the design of \method{}.
How does a row's activity affect the change in a layer's output when we update that row?
How should we score a row that is active for only one capability?
We address the first question at the input to a single FFN and the second using the profiles measured by \uprobe{}.

\subsection{How a Row Update Changes the Layer Output}

Consider the gated FFN in \cref{sec:ffn_division}.
Fix an update to the gate, up and down vectors of rows $\calS$, and write tildes for quantities after the update.
For each token, evaluate both versions of the layer at the same input $x$.
Let $\calT_c$ denote the distribution of layer inputs for capability $c$.
We use the pre-update activations to define
\[
  \mu_c = \frac{1}{d_{\text{ff}}}\sum_{j=1}^{d_{\text{ff}}}\E_{x\sim\calT_c}|h_j(x)|,
  \qquad
  f_j^{(c)} = \frac{\E_{x\sim\calT_c}|h_j(x)|}{\mu_c},
  \qquad 0<\mu_c<\infty .
\]
Within each capability, a score of one is the mean activity of a row in this layer.

\begin{proposition}[Effect of a row update]
\label{prop:drift_bound}
For $\Delta h(x)=\tilde h(x)-h(x)$, the change in layer output is
\begin{equation}
  \Delta\mathrm{FFN}(x) =
  \underbrace{\sum_{j\in\calS}\Delta w_{\text{down},j}\,h_j(x)}_{\text{change in the down projection}}
  +\underbrace{\sum_{j\in\calS}\tilde w_{\text{down},j}\,\Delta h_j(x)}_{\text{change in the hidden activations}} .
  \label{eq:ffn_decomp}
\end{equation}
The first term satisfies \cref{eq:drift_bound} for every $p\in[1,\infty]$.
\end{proposition}

\begin{proof}
Subtract $W_{\text{down}}h(x)$ from $\tilde W_{\text{down}}\tilde h(x)$ and insert the intermediate output $\tilde W_{\text{down}}h(x)$.
Outside $\calS$, both $\Delta w_{\text{down},j}$ and $\Delta h_j(x)$ vanish, giving \cref{eq:ffn_decomp}.
For a single capability, the triangle inequality gives
\[
  \frac{\E_{x\sim\calT_c}\|\Delta W_{\text{down}}h(x)\|_2}{\mu_c}
  \leq \sum_{j\in\calS}\|\Delta w_{\text{down},j}\|_2
  \frac{\E_{x\sim\calT_c}|h_j(x)|}{\mu_c}
  = \sum_{j\in\calS}\|\Delta w_{\text{down},j}\|_2 f_j^{(c)} .
\]
For finite $p$, each row's largest response satisfies
\[
  \max_c f_j^{(c)}
  \leq \left(\sum_{c=1}^C (f_j^{(c)})^p\right)^{1/p}
  = C^{1/p} f_j^{\text{bg}}(p).
\]
At $p=\infty$, $f_j^{\text{bg}}(\infty)=\max_c f_j^{(c)}$ by definition.
Substituting the row-wise bound and taking the maximum over $c$ yields \cref{eq:drift_bound}.
\end{proof}

\paragraph{What governs the second term?}
Write $u_j=w_{\text{gate},j}^{\top}x$, $v_j=w_{\text{up},j}^{\top}x$, $\Delta u_j=\Delta w_{\text{gate},j}^{\top}x$, and $\Delta v_j=\Delta w_{\text{up},j}^{\top}x$, so $h_j(x)=\sigma(u_j)v_j$.
Expanding $\tilde h_j(x)=\sigma(u_j+\Delta u_j)(v_j+\Delta v_j)$ around $(u_j,v_j)$ and applying the mean value theorem to the continuously differentiable activations SiLU and $\mathrm{GELU}_{\tanh}$ yields, for some $\xi_j$ between $u_j$ and $u_j+\Delta u_j$,
\begin{align}
  \Delta h_j(x)
  &= \sigma(u_j)\,\Delta v_j
  + \big[\sigma(u_j+\Delta u_j)-\sigma(u_j)\big]\,v_j
  + \big[\sigma(u_j+\Delta u_j)-\sigma(u_j)\big]\,\Delta v_j , \nonumber \\
  |\Delta h_j(x)|
  &\leq |\sigma(u_j)|\,|\Delta v_j|
  + |\sigma'(\xi_j)|\,|v_j|\,|\Delta u_j|
  + |\sigma'(\xi_j)|\,|\Delta u_j|\,|\Delta v_j|.
  \label{eq:gate_bound}
\end{align}
Three mechanisms limit the second term of \cref{eq:ffn_decomp} in \method{}.
First, the sum runs only over the active subset $\calS$, whereas dense and low-rank updates perturb all $d_{\text{ff}}$ coordinates.
Second, when the gate stays sufficiently negative through the update, $|\sigma(u_j)|$ and $|\sigma'(\xi_j)|$ decay rapidly and attenuate all three terms in \cref{eq:gate_bound}.
For SiLU, every $u\le 0$ satisfies $|\sigma(u)|\le |u|e^{u}$ and $|\sigma'(u)|\le (1+|u|)e^{u}$, and $\mathrm{GELU}_{\tanh}$ decays even faster on the negative tail.
Third, even when $v_j$ is near zero with an open gate, the first-order gate term vanishes with $|v_j|$ and the cross term is second-order in the step size, leaving only $\sigma(u_j)\Delta v_j$ within $\calS$.

\paragraph{Implication for row selection.}
Updating only $W_{\text{down}}$ eliminates the second term identically, making \cref{eq:drift_bound} a bound on the full single-layer change.
\method{} updates all three vectors jointly for feature plasticity on low-background rows in $\calS$, and restoring a non-core row removes its contribution to both terms at the same input.
Because earlier layers can also shift that input, we use the profiles to rank rows and evaluate retention on the adapted model.

\subsection{How Averaging Can Hide a Specialist}

Consider a row that responds strongly to code and is silent elsewhere.
Adding unrelated capabilities to the calibration set lowers its mean score even though its response to code is unchanged.
For comparison, a row with the same weak response to every capability keeps its score under any power mean.

\paragraph{A simple example.}
Let $M>1$ denote the specialist's response and $0<\delta<1$ the uniform response of a second row.
For $C$ capabilities, \cref{eq:envelope} gives the following scores.
\begin{center}
  \renewcommand{\arraystretch}{1.35}
  \begin{tabular*}{0.94\linewidth}{@{\extracolsep{\fill}}llccc@{}}
    \toprule
    Row & Capability profile & Mean, $p=1$ & Default, $p=4$ & Maximum, $p=\infty$ \\
    \midrule
    Specialist & $(M,0,\ldots,0)$ & $M/C$ & $M/C^{1/4}$ & $M$ \\
    Uniformly quiet & $(\delta,\delta,\ldots,\delta)$ & $\delta$ & $\delta$ & $\delta$ \\
    \bottomrule
  \end{tabular*}
\end{center}
When $M/C<\delta<M/C^{1/4}$, the arithmetic mean ranks the specialist below the quiet row.
The fourth power mean reverses this ordering.
The same reasoning extends to specialists with nonzero activity in other buckets.

\begin{corollary}[Scores of specialist rows]
\label{cor:dilution}
Let $C\geq 2$ and suppose each capability profile has unit mean across rows.
A specialist $j^*$ has score $M>1$ in bucket $c^*$ and scores at most $\epsilon$ elsewhere.
A second row $j_0$ has scores at most $\delta$ in every bucket, with $0<\delta<1$.
Then
\begin{align*}
  f_{j^*}^{\text{bg}}(1) &\leq \frac{M+(C-1)\epsilon}{C}, \\
  f_{j^*}^{\text{bg}}(p) &\geq \frac{M}{C^{1/p}},
  \qquad f_{j_0}^{\text{bg}}(p)\leq\delta
  \qquad \text{for }1\leq p\leq\infty .
\end{align*}
In particular, the specialist scores below one at $p=1$ if $M<C-(C-1)\epsilon$, and above one if $p>\log C/\log M$.
\end{corollary}

\begin{proof}
For the arithmetic mean, replace each of the $C-1$ responses outside $c^*$ by its upper bound $\epsilon$.
For any finite $p\geq 1$, all responses are nonnegative.
Keeping only the contribution from $c^*$ gives the lower bound on the specialist, while replacing every response by $\delta$ gives the upper bound on the quiet row,
\[
  f_{j^*}^{\text{bg}}(p)\geq\left(\frac{M^p}{C}\right)^{1/p},
  \qquad
  f_{j_0}^{\text{bg}}(p)\leq\left(\frac{C\delta^p}{C}\right)^{1/p}.
\]
At $p=\infty$, the maximum is at least $M$ for the specialist and at most $\delta$ for the quiet row.
The two conditions follow by comparing the respective bounds with one.
\end{proof}

\paragraph{How the exponent affects selection.}
When the quiet row has a positive score, the ratio satisfies
\[
  \frac{f_{j^*}^{\text{bg}}(p)}{f_{j_0}^{\text{bg}}(p)}
  \geq \frac{M}{\delta C^{1/p}} .
\]
This lower bound increases toward $M/\delta$ with $p$.
A larger background score lowers a row's priority in \cref{eq:spec} for the same current activity and write history.
The value one is a reference for interpreting activity. Row selection uses the full ranking.

\paragraph{Why use $p=4$?}
With the maximum, a strong response in a single bucket suffices to give a row a high background score.
Averaged over all decoder layers, the fraction of rows scoring below one under the maximum ranges from $17.4\%$ to $32.3\%$ across the seven checkpoints.
The fourth power mean leaves $52.8\%$ to $61.4\%$ below one.
For the ten buckets of \uprobe{}, moving from $p=1$ to $p=4$ reduces the factor $C^{1/p}$ in \cref{eq:drift_bound} from $10$ to $10^{1/4}\approx1.78$.

\clearpage
\section{\uprobe{} Calibration and Diagnostics}
\label{app:uprobe_diag}

\paragraph{Calibration data.}
\Cref{tab:probe_sources} lists the sources for the ten capability buckets.
We checked normalized text and available video identifiers against the evaluation exclusion list and found no exact matches.

\TabAppProbeSources[!htbp]

\paragraph{Token selection and normalization.}
We calibrate each of the seven checkpoints once without gradients.
Qwen3.5 receives native multimodal inputs, Gemma-3-12B receives ordered frames for video, and text-only models receive text projections of the multimodal examples.
The mask $\mathcal{M}_c(x)$ includes all tokens in multilingual prose and only assistant responses in the other buckets, excluding visual patch tokens.
For mathematical and visual reasoning, responses include reasoning traces.
We use a generated trace if it contains an explanation and its final answer matches the reference. Otherwise, we use the reference response.
For each bucket $\calP_c$, we sum $a_j^{(c)} = \sum_{x \in \calP_c} \sum_{t \in \mathcal{M}_c(x)} |h(x)_{t,j}|$ and normalize the profile to unit mean within each layer,
\begin{equation}
  f_j^{(c)} = \frac{d_{\text{ff}}\, a_j^{(c)}}{\sum_{j'=1}^{d_{\text{ff}}} a_{j'}^{(c)}}, \qquad c \in \{1,\dots,C\}.
  \label{eq:bucket_norm}
\end{equation}
We cache these profiles for each checkpoint.

\subsection{Background Activity across Layers}
\Cref{tab:app_uprobe} summarizes the seven checkpoints, which range from 4B to 27B parameters.
Gemma-3-12B uses tanh-approximate GELU. The other checkpoints use SiLU.

\TabAppUprobe[!htbp]

\FigAppHeadroom[!htbp]

\FigAppJaccard[!t]

At every checkpoint, the fraction of rows with $f^{\text{bg}}<1$ under the $L_4$ envelope is higher in the upper quarter of decoder layers than in the lower three quarters (\cref{fig:app_headroom}).
Under maximum aggregation, a score below one means that the row's activation is below the layer mean in every capability bucket.
The fraction of such rows is higher in the final decoder block than the average over the lower three quarters at every checkpoint.
These measurements motivate adapting the upper quarter, which also limits backpropagation to that part of the decoder.

\subsection{Overlap across Capabilities}
For each pair of buckets, \cref{fig:app_jaccard} reports the Jaccard overlap of their top $10\%$ most active rows, averaged over layers.
Two buckets with a high overlap recruit many of the same rows. A low overlap indicates that the top rows of one bucket rarely appear among the top rows of the other.

The clusters group multilingual prose with instruction formatting, chain-of-thought reasoning with code, and captioning and OCR with video question answering.
Across the seven checkpoints, pairs involving visual grounding show roughly half the mean overlap of other pairs (\cref{tab:app_uprobe}).
Within the Qwen3.5 family, mean overlap decreases from 4B through 9B to 27B in both groups (\cref{fig:app_jaccard}, panel~8).

\paragraph{Choosing an aggregation rule.}
A row active in just one bucket can receive a low average score.
Maximum aggregation protects these rows most strictly but also reduces the number of rows with scores below one.
\Cref{tab:bg_ablation} compares the resulting trade-off on Qwen3.5-4B during online self-distillation.
Maximum aggregation gives the highest rate of correct consensus on held-out questions.
The $L_4$ envelope assigns low scores to more rows and yields a similar fraction of usable targets.

\TabAppBgAblation

\clearpage
\section{Experimental Protocols}
\label{app:exp_details}
\label{app:phase_b_diag}

We evaluate seven checkpoints (\cref{tab:app_uprobe}).
Throughout the paper, Gemma-3-12B, Llama-3.1-8B and R1-Llama-8B denote Gemma-3-12B-it, Llama-3.1-8B-Instruct and DeepSeek-R1-Distill-Llama-8B, respectively.
The offline comparisons use Gemma-3-12B and Llama-3.1-8B together with Qwen3.5-4B and Qwen3-8B.
The online experiment uses the five reasoning checkpoints in \cref{tab:online_retention}.
\Cref{tab:app_protocol,tab:app_hyperparams} summarize the training protocols and hyperparameters.
Appendix~\ref{app:context_memory} describes the user memory pilot.
Appendices~\ref{app:sequential} and~\ref{app:single} report the supervised results, followed by online self-distillation in Appendix~\ref{app:online} and efficiency in Appendix~\ref{app:efficiency}.

\TabAppProtocol[!htbp]

\paragraph{Update scope.}
Dense Upper-FFN, EWC, LoRA and O-LoRA use the same upper FFN blocks as \method{}.
All-layer LoRA additionally covers earlier FFNs and query, key and value projections where present.
Grad-TopK selects rows by squared gradient norm at each step and Random selects rows uniformly, both at the same nominal per-step sparsity as \method{}.
Unlike a fixed domain core, these selections can spread updates over more rows across batches.

\paragraph{Evaluation.}
The offline suite includes MMLU \citep{hendrycks2021mmlu}, C-Eval, GSM8K, MATH-500, HumanEval, sanitized MBPP, ZebraLogic and prompt-strict IFEval.
We report code pass@1 and require the complete logic grid to be correct.
We compute English and Chinese perplexity from token-weighted negative log likelihoods.
For both vision-language models, VSI-Bench averages performance across question types on the debiased split, using mean relative accuracy for numerical questions.
The 48 spatial validation questions use videos disjoint from the test split.
The mathematics validation split contains 64 problems.
Video-MME is available only for Qwen3.5-4B in the offline comparison and is excluded from the averages in \cref{tab:zebra}.

\paragraph{Learning rates.}
We select learning rates per model and method to balance target-domain adaptation with off-domain stability under a validation perplexity ceiling ($\Delta\text{PPL} < 3$ on both English and Chinese validation text).
\Cref{tab:phase_b_indep,tab:seq_rates} report the exact learning rate used for every method across all four checkpoints.

\TabAppSeqRates[!htbp]

\clearpage
\subsection{Hyperparameters and Implementation Details}

\TabAppHyperparams[!htbp]

\paragraph{Write energy and history.}
We set the scale $s_l$ once using gradients from the first update across all rows in layer $l$.
At each step the selected rows contribute to the history used in \cref{eq:spec},
\[
  s_l=\max\!\left\{10^{-30},\,\frac{1}{d_{\text{ff}}}\sum_j\|g^{(1)}_{l,j}\|_F^2\right\},
  \qquad
  e_{l,j}=\frac{\|g_{l,j}\|_F^2}{s_l}\,\mathbf{1}\{j\in\calS_l\},
  \qquad
  \bar e_{l,j}\leftarrow 0.9995\,\bar e_{l,j}+e_{l,j}.
\]
Sparse Adam keeps FP32 master weights, moments and a separate step counter for each active row.

\paragraph{Core selection and lock priority.}
Core selection uses the sum $E_{l,j}$ of the exploratory steps' energies without decay.
Online, we take the shortest prefix of candidates in descending energy order that covers $\rho=0.60$ of their total energy, stopping at $Q$ even if coverage is lower.
New locks receive the energy accumulated over the entire batch, including refinement.
Idle-based locking checks each row when it reaches the cooldown.
Among rows with $E_{l,j}\geq\theta_{\text{seal}}=4$, we lock up to $C_{\text{seal}}=32$ in descending order of energy, assign that energy as their priority and reset their accumulators.
Both modes decay existing priorities at each recycling step.
If the number of locks exceeds $\min\{\lfloor\alpha d_{\text{ff}}\rfloor,d_{\text{ff}}-k\}$, we release the lowest-priority locks and keep their weights unchanged.

\paragraph{Baseline updates.}
EWC adds $(\lambda_0+\lambda F)\odot(\theta-\theta_0)$ to the gradient.
After each domain or online batch, it updates $F\leftarrow\gamma F+F_{\text{cur}}$, where $F_{\text{cur}}$ averages squared per-example gradients.
O-LoRA freezes earlier adapters and obtains an orthonormal basis $U$ for their input factors' row spaces by reduced QR.
Each step projects the new input factor as $A\leftarrow A-(AU)U^\top$.
On a single domain EWC has only the isotropic anchor, and O-LoRA has no earlier subspace to exclude.

\clearpage
\section{Context-to-Weights User Memory}
\label{app:context_memory}

Can a model recall a preference when the user asks about it in a different setting?
Qwen3.5-4B reads a fixed sequence of 32 synthetic Chinese dialogues, each about a different name or preference.
After the last session, we ask one direct and one indirect question per dialogue, each in a fresh context.
We score exact matches in Chinese.

  \begin{figure}[!htbp]
    \centering
\begin{tikzpicture}[x=1pt,y=-1pt,
  heading/.style={font=\sffamily\bfseries\fontsize{9}{10}\selectfont,inner sep=0pt,text=white},
  excerpt/.style={anchor=north west,inner sep=0pt,align=left,
    font=\sffamily\fontsize{8.25}{10.1}\selectfont,text=black!90},
  role/.style={anchor=west,font=\sffamily\bfseries\fontsize{8.2}{9}\selectfont,inner sep=0pt,text=figNavy},
  answer/.style={role,text=figTeal!85!black}]
  \foreach \x/\rightedge/\shade in {0/156/figNavy,167/310/figSlate,321/483/figTeal!85!black}{
    \fill[\shade,rounded corners=2pt] (\x,0) rectangle (\rightedge,21);
  }
  \node[heading] at (78,10.5) {User dialogue};
  \node[heading] at (238.5,10.5) {Generate a training pair};
  \node[heading] at (402,10.5) {Recall after session 32};
  \foreach \x in {158,312}{
    \draw[->,>=stealth,figNavy,line width=.9pt] (\x,10.5) -- ++(7,0);
  }
  \foreach \y/\id in {25/7,122/29}{
    \begin{scope}[shift={(0,\y)}]
      \fill[figCardBg,rounded corners=2pt] (0,0) rectangle (156,93);
      \fill[figCardBg,rounded corners=2pt] (167,0) rectangle (310,93);
      \fill[figOursBg,rounded corners=2pt] (321,0) rectangle (483,93);
      \node[role] at (7,10) {Session \id};
      \node[role] at (174,10) {Question};
      \node[role] at (174,45) {Target answer};
      \node[role] at (328,10) {Direct};
      \node[role] at (328,33) {Indirect};
      \draw[figCardBd] (174,65) -- (303,65);
      \node[excerpt,text=figSlate!85!black] at (174,69) {Discard the dialogue.\\Update FFN weights twice.};
      \node[role] at (328,73) {Model answer to both};
    \end{scope}
  }
  \node[excerpt] at (7,41) {\textbf{User}\enspace My favorite mystery is\\
    \textit{The Migratory Birds' Corridor}.\\
    I've read it three times.};
  \node[excerpt] at (7,76) {\textbf{Assistant}\enspace When you reread it,\\
    do you notice the clues the\\
    author planted early on?};
  \node[excerpt] at (174,41) {What was the mystery novel\\I read three times?};
  \node[answer] at (174,82) {The Migratory Birds' Corridor};
  \node[excerpt] at (328,41) {What's my favorite mystery novel?};
  \node[excerpt] at (328,64) {My book club wants me to nominate\\my favorite mystery. Please submit\\a title for me.};
  \node[answer] at (328,109) {The Migratory Birds' Corridor};

  \node[excerpt] at (7,138) {\textbf{User}\enspace My favorite glaze for mugs\\
    is \textit{Star River Crossing}. It develops\\
    tiny speckles when fired.};
  \node[excerpt] at (7,173) {\textbf{Assistant}\enspace Do the speckles in\\
    \textit{Star River Crossing} look the\\
    same on different clays?};
  \node[excerpt] at (174,138) {What's my favorite glaze for\\making mugs?};
  \node[answer] at (174,179) {Star River Crossing};
  \node[excerpt] at (328,138) {What glaze do I like best for mugs?};
  \node[excerpt] at (328,161) {For pottery class I need my favorite\\glaze for a white clay mug. Fill in\\the name on my materials list.};
  \node[answer] at (328,206) {Star River Crossing};
\end{tikzpicture}%
    \caption{\textbf{Two successful examples from Protocol B with idle-based locking.}
    Dialogue excerpts and test questions are scripted. The model generates the training pairs and final answers.
    We translate from Chinese and omit the shared test instruction.}
    \label{fig:context_memory}
  \end{figure}
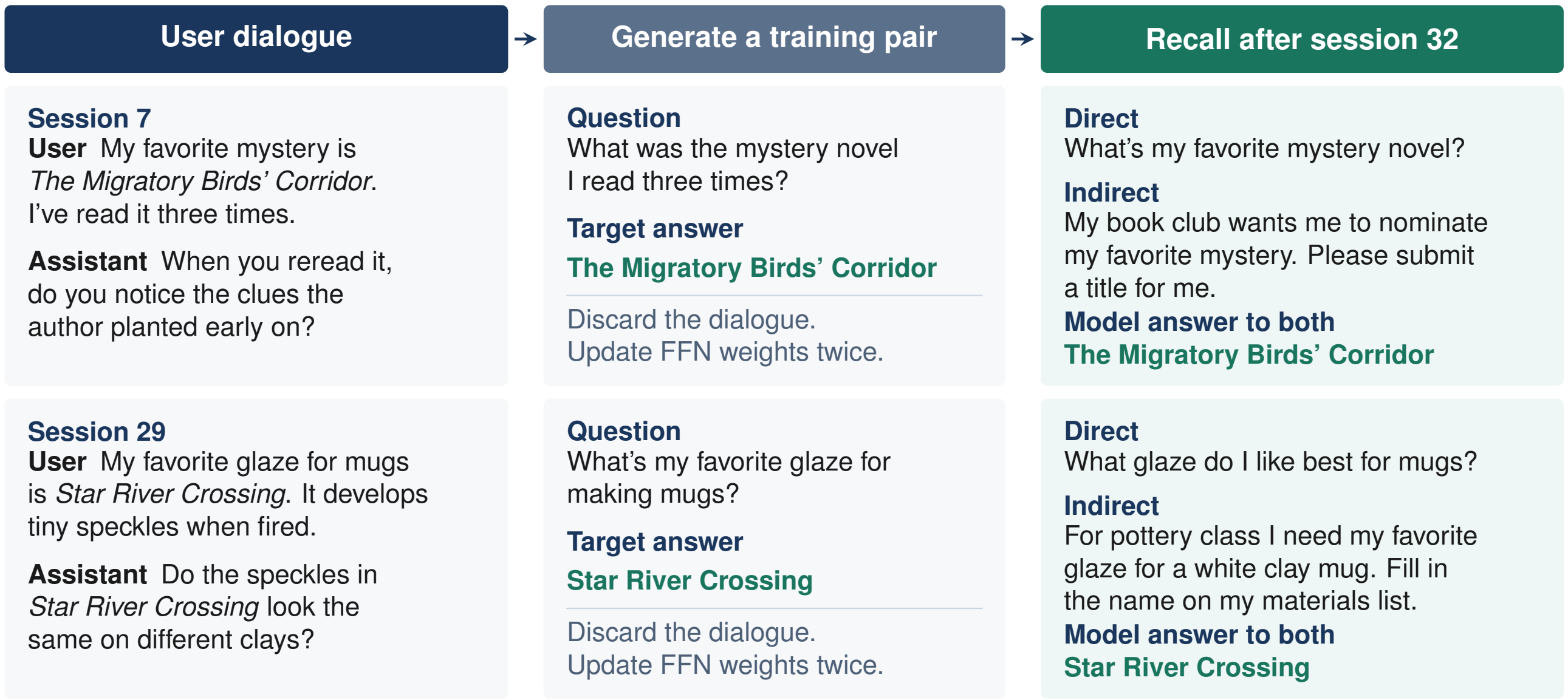%

\paragraph{What to write.}
Protocol A trains on dialogue tokens with role headers masked.
In Protocol B, the model generates a question and answer before discarding the dialogue, then trains on the answer given the question.
We reject malformed pairs, repetitive text and questions containing the full answer, skipping the session if two retries fail.
Both protocols take two gradient steps per accepted session.
Both LoRA variants use rank 64 and $\alpha=64$.

\TabAppCtxMem

\paragraph{Recall from a new cue.}
Training on dialogue alone rarely suffices.
With generated questions and idle-based locking, \method{} recalls more than half the names even when asked indirectly.
The book club request in \cref{fig:context_memory} retrieves the title without mentioning how often the user read it.
All three general capability scores stay within one percentage point of the frozen model.

\clearpage
\section{Sequential Continual Adaptation}
\label{app:sequential}
\subsection{Multimodal Sequences}
We track mathematics, the first domain in each sequence, alongside code generation, a skill outside all three domains.
The intermediate evaluations reveal when the two skills diverge and whether a later stage restores either one.

  \begin{figure}[!htbp]
    \centering
    \begin{tikzpicture}[x=1pt,y=1pt,
  tick/.style={font=\sffamily\fontsize{7.3}{8}\selectfont,text=figSlate!78!black,inner sep=0pt},
  metric/.style={font=\sffamily\fontsize{8.2}{9}\selectfont,text=figNavy,inner sep=0pt},
  title/.style={font=\sffamily\bfseries\fontsize{9.5}{11}\selectfont,text=black!90,inner sep=0pt}]

\draw[figCardBd] (241,-11) -- (241,194);
\node[title] at (120,189) {Qwen3.5-4B};
\begin{scope}[shift={(0,98)}]
\fill[figOursBg] (161,0) rectangle (232,58);
\draw[figCardBd,line width=.42pt] (18,0) -- (232,0);
\node[tick,anchor=east] at (15,0) {0};
\draw[figCardBd,line width=.42pt] (18,29) -- (232,29);
\node[tick,anchor=east] at (15,29) {25};
\draw[figCardBd,line width=.42pt] (18,58) -- (232,58);
\node[tick,anchor=east] at (15,58) {50};
\node[metric,anchor=west] at (0,70) {MATH-500 accuracy (\%)};
\node[tick,anchor=east] at (231,70) {Frozen 23.6\%};
\draw[figSlate,dash pattern=on 2pt off 1.3pt] (168,70) -- (181,70);
\foreach \x/\name in {36/Dense,71.5/EWC,107/LoRA,142.5/O-LoRA,178/Two-stage,213.5/Idle-lock}{\node[tick] at (\x,-7.5) {\name};}
\foreach \x/\vOne/\vTwo/\vThree in {
    36.0/40.0/8.2/0.0, 71.5/43.2/9.0/0.0, 107.0/38.2/2.8/4.0, 142.5/37.6/2.0/4.6, 178.0/40.2/10.8/10.6, 213.5/40.8/38.6/33.6}{
  \fill[figNavy] ({\x+(-13)},0) rectangle ({\x+(-5)},{\vOne*1.16});
  \ifdim \vOne pt=0pt \node[tick,text=figNavy!85!black] at ({\x+(-9)},4.5) {0};\fi
  \fill[figTeal] ({\x+(-4)},0) rectangle ({\x+(4)},{\vTwo*1.16});
  \ifdim \vTwo pt=0pt \node[tick,text=figTeal!85!black] at ({\x+(0)},4.5) {0};\fi
  \fill[figAmber] ({\x+(5)},0) rectangle ({\x+(13)},{\vThree*1.16});
  \ifdim \vThree pt=0pt \node[tick,text=figAmber!85!black] at ({\x+(9)},4.5) {0};\fi
}
\draw[black!55,dash pattern=on 2pt off 1.3pt,line width=.62pt] (18,27.38) -- (232,27.38);
\end{scope}
\begin{scope}[shift={(0,0)}]
\fill[figOursBg] (161,0) rectangle (232,58);
\draw[figCardBd,line width=.42pt] (18,0) -- (232,0);
\node[tick,anchor=east] at (15,0) {0};
\draw[figCardBd,line width=.42pt] (18,29) -- (232,29);
\node[tick,anchor=east] at (15,29) {50};
\draw[figCardBd,line width=.42pt] (18,58) -- (232,58);
\node[tick,anchor=east] at (15,58) {100};
\node[metric,anchor=west] at (0,70) {HumanEval pass@1 (\%)};
\node[tick,anchor=east] at (231,70) {Frozen 82.3\%};
\draw[figSlate,dash pattern=on 2pt off 1.3pt] (168,70) -- (181,70);
\foreach \x/\name in {36/Dense,71.5/EWC,107/LoRA,142.5/O-LoRA,178/Two-stage,213.5/Idle-lock}{\node[tick] at (\x,-7.5) {\name};}
\foreach \x/\vOne/\vTwo/\vThree in {
    36.0/81.1/0.0/0.0, 71.5/82.3/0.0/0.0, 107.0/80.5/0.0/0.0, 142.5/79.9/0.0/0.0, 178.0/80.5/0.0/0.0, 213.5/79.3/78.0/75.6}{
  \fill[figNavy] ({\x+(-13)},0) rectangle ({\x+(-5)},{\vOne*0.58});
  \ifdim \vOne pt=0pt \node[tick,text=figNavy!85!black] at ({\x+(-9)},4.5) {0};\fi
  \fill[figTeal] ({\x+(-4)},0) rectangle ({\x+(4)},{\vTwo*0.58});
  \ifdim \vTwo pt=0pt \node[tick,text=figTeal!85!black] at ({\x+(0)},4.5) {0};\fi
  \fill[figAmber] ({\x+(5)},0) rectangle ({\x+(13)},{\vThree*0.58});
  \ifdim \vThree pt=0pt \node[tick,text=figAmber!85!black] at ({\x+(9)},4.5) {0};\fi
}
\draw[black!55,dash pattern=on 2pt off 1.3pt,line width=.62pt] (18,47.74) -- (232,47.74);
\end{scope}
\node[title] at (370,189) {Gemma-3-12B};
\begin{scope}[shift={(250,98)}]
\fill[figOursBg] (161,0) rectangle (232,58);
\draw[figCardBd,line width=.42pt] (18,0) -- (232,0);
\node[tick,anchor=east] at (15,0) {0};
\draw[figCardBd,line width=.42pt] (18,29) -- (232,29);
\node[tick,anchor=east] at (15,29) {25};
\draw[figCardBd,line width=.42pt] (18,58) -- (232,58);
\node[tick,anchor=east] at (15,58) {50};
\node[metric,anchor=west] at (0,70) {MATH-500 accuracy (\%)};
\node[tick,anchor=east] at (231,70) {Frozen 41.0\%};
\draw[figSlate,dash pattern=on 2pt off 1.3pt] (168,70) -- (181,70);
\foreach \x/\name in {36/Dense,71.5/EWC,107/LoRA,142.5/O-LoRA,178/Two-stage,213.5/Idle-lock}{\node[tick] at (\x,-7.5) {\name};}
\foreach \x/\vOne/\vTwo/\vThree in {
    36.0/36.4/8.2/1.8, 71.5/35.4/5.8/1.0, 107.0/35.8/2.4/1.2, 142.5/36.2/29.8/19.6, 178.0/37.8/38.8/33.8, 213.5/19.2/20.8/22.8}{
  \fill[figNavy] ({\x+(-13)},0) rectangle ({\x+(-5)},{\vOne*1.16});
  \ifdim \vOne pt=0pt \node[tick,text=figNavy!85!black] at ({\x+(-9)},4.5) {0};\fi
  \fill[figTeal] ({\x+(-4)},0) rectangle ({\x+(4)},{\vTwo*1.16});
  \ifdim \vTwo pt=0pt \node[tick,text=figTeal!85!black] at ({\x+(0)},4.5) {0};\fi
  \fill[figAmber] ({\x+(5)},0) rectangle ({\x+(13)},{\vThree*1.16});
  \ifdim \vThree pt=0pt \node[tick,text=figAmber!85!black] at ({\x+(9)},4.5) {0};\fi
}
\draw[black!55,dash pattern=on 2pt off 1.3pt,line width=.62pt] (18,47.56) -- (232,47.56);
\end{scope}
\begin{scope}[shift={(250,0)}]
\fill[figOursBg] (161,0) rectangle (232,58);
\draw[figCardBd,line width=.42pt] (18,0) -- (232,0);
\node[tick,anchor=east] at (15,0) {0};
\draw[figCardBd,line width=.42pt] (18,29) -- (232,29);
\node[tick,anchor=east] at (15,29) {50};
\draw[figCardBd,line width=.42pt] (18,58) -- (232,58);
\node[tick,anchor=east] at (15,58) {100};
\node[metric,anchor=west] at (0,70) {HumanEval pass@1 (\%)};
\node[tick,anchor=east] at (231,70) {Frozen 84.8\%};
\draw[figSlate,dash pattern=on 2pt off 1.3pt] (168,70) -- (181,70);
\foreach \x/\name in {36/Dense,71.5/EWC,107/LoRA,142.5/O-LoRA,178/Two-stage,213.5/Idle-lock}{\node[tick] at (\x,-7.5) {\name};}
\foreach \x/\vOne/\vTwo/\vThree in {
    36.0/84.1/0.6/1.8, 71.5/84.8/9.1/3.0, 107.0/84.8/0.0/80.5, 142.5/83.5/4.9/81.7, 178.0/86.0/85.4/85.4, 213.5/84.8/84.1/84.1}{
  \fill[figNavy] ({\x+(-13)},0) rectangle ({\x+(-5)},{\vOne*0.58});
  \ifdim \vOne pt=0pt \node[tick,text=figNavy!85!black] at ({\x+(-9)},4.5) {0};\fi
  \fill[figTeal] ({\x+(-4)},0) rectangle ({\x+(4)},{\vTwo*0.58});
  \ifdim \vTwo pt=0pt \node[tick,text=figTeal!85!black] at ({\x+(0)},4.5) {0};\fi
  \fill[figAmber] ({\x+(5)},0) rectangle ({\x+(13)},{\vThree*0.58});
  \ifdim \vThree pt=0pt \node[tick,text=figAmber!85!black] at ({\x+(9)},4.5) {0};\fi
}
\draw[black!55,dash pattern=on 2pt off 1.3pt,line width=.62pt] (18,49.16) -- (232,49.16);
\end{scope}
\fill[figNavy] (86,-26) rectangle (94,-19);
\node[metric,anchor=west] at (98,-22.5) {After MATH};
\fill[figTeal] (182,-26) rectangle (190,-19);
\node[metric,anchor=west] at (194,-22.5) {After ZebraLogic};
\fill[figAmber] (303,-26) rectangle (311,-19);
\node[metric,anchor=west] at (315,-22.5) {After VSI-Bench};
\end{tikzpicture}%
    \caption{\textbf{Retention after each domain.}
    Each group compares the same method after mathematics, logic and video training.
    Dashed lines mark the frozen checkpoint. Shading identifies the two \method{} schedules.}
    \label{fig:sequential_multimodal}
  \end{figure}
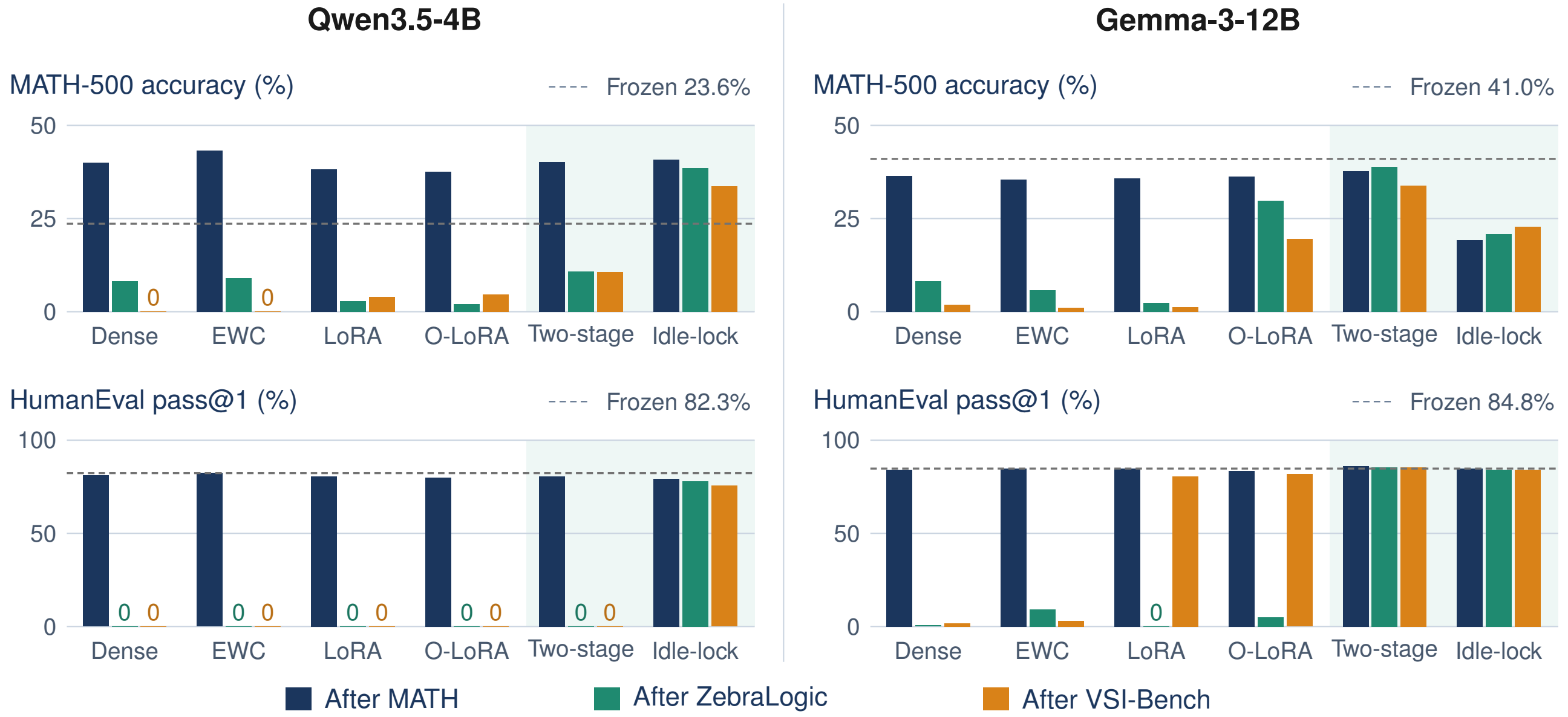%

On Qwen3.5-4B, the two locking schedules perform similarly after mathematics training.
Only idle-based locking still produces passing programs after logic training.
On Gemma-3-12B, LoRA recovers much of its HumanEval performance during video training, while its mathematics score remains low.
Two-stage commit retains both skills across the transition.

\TabAppStagesMultimodal

Backward transfer averages the change in MATH-500 from M to V and the change in ZebraLogic from L to V.
Code generation does not enter this average.

\subsection{Text-Only Sequences}
  \begin{figure}[!htbp]
    \centering
    \begin{tikzpicture}[x=1pt,y=1pt,
  tick/.style={font=\sffamily\fontsize{7.3}{8}\selectfont,text=figSlate!78!black,inner sep=0pt},
  metric/.style={font=\sffamily\fontsize{8.2}{9}\selectfont,text=figNavy,inner sep=0pt},
  title/.style={font=\sffamily\bfseries\fontsize{9.5}{11}\selectfont,text=black!90,inner sep=0pt}]

\draw[figCardBd] (241,-11) -- (241,194);
\node[title] at (120,189) {Qwen3-8B};
\begin{scope}[shift={(0,98)}]
\fill[figOursBg] (161,0) rectangle (232,58);
\draw[figCardBd,line width=.42pt] (18,0) -- (232,0);
\node[tick,anchor=east] at (15,0) {0};
\draw[figCardBd,line width=.42pt] (18,29) -- (232,29);
\node[tick,anchor=east] at (15,29) {25};
\draw[figCardBd,line width=.42pt] (18,58) -- (232,58);
\node[tick,anchor=east] at (15,58) {50};
\node[metric,anchor=west] at (0,70) {MATH-500 accuracy (\%)};
\node[tick,anchor=east] at (231,70) {Frozen 44.2\%};
\draw[figSlate,dash pattern=on 2pt off 1.3pt] (168,70) -- (181,70);
\foreach \x/\name in {36/Dense,71.5/EWC,107/LoRA,142.5/O-LoRA,178/Two-stage,213.5/Idle-lock}{\node[tick] at (\x,-7.5) {\name};}
\foreach \x/\vOne/\vTwo in {
    36.0/42.4/45.6, 71.5/50.0/42.0, 107.0/41.2/7.4, 142.5/40.8/17.0, 178.0/49.6/49.2, 213.5/45.4/45.4}{
  \fill[figNavy] ({\x+(-11.3)},0) rectangle ({\x+(-0.7000000000000002)},{\vOne*1.16});
  \ifdim \vOne pt=0pt \node[tick,text=figNavy!85!black] at ({\x+(-6)},4.5) {0};\fi
  \fill[figTeal] ({\x+(0.7000000000000002)},0) rectangle ({\x+(11.3)},{\vTwo*1.16});
  \ifdim \vTwo pt=0pt \node[tick,text=figTeal!85!black] at ({\x+(6)},4.5) {0};\fi
}
\draw[black!55,dash pattern=on 2pt off 1.3pt,line width=.62pt] (18,51.27) -- (232,51.27);
\end{scope}
\begin{scope}[shift={(0,0)}]
\fill[figOursBg] (161,0) rectangle (232,58);
\draw[figCardBd,line width=.42pt] (18,0) -- (232,0);
\node[tick,anchor=east] at (15,0) {0};
\draw[figCardBd,line width=.42pt] (18,29) -- (232,29);
\node[tick,anchor=east] at (15,29) {50};
\draw[figCardBd,line width=.42pt] (18,58) -- (232,58);
\node[tick,anchor=east] at (15,58) {100};
\node[metric,anchor=west] at (0,70) {HumanEval pass@1 (\%)};
\node[tick,anchor=east] at (231,70) {Frozen 81.7\%};
\draw[figSlate,dash pattern=on 2pt off 1.3pt] (168,70) -- (181,70);
\foreach \x/\name in {36/Dense,71.5/EWC,107/LoRA,142.5/O-LoRA,178/Two-stage,213.5/Idle-lock}{\node[tick] at (\x,-7.5) {\name};}
\foreach \x/\vOne/\vTwo in {
    36.0/83.5/0.0, 71.5/89.6/0.0, 107.0/81.1/0.0, 142.5/82.9/0.0, 178.0/81.7/82.9, 213.5/82.3/81.1}{
  \fill[figNavy] ({\x+(-11.3)},0) rectangle ({\x+(-0.7000000000000002)},{\vOne*0.58});
  \ifdim \vOne pt=0pt \node[tick,text=figNavy!85!black] at ({\x+(-6)},4.5) {0};\fi
  \fill[figTeal] ({\x+(0.7000000000000002)},0) rectangle ({\x+(11.3)},{\vTwo*0.58});
  \ifdim \vTwo pt=0pt \node[tick,text=figTeal!85!black] at ({\x+(6)},4.5) {0};\fi
}
\draw[black!55,dash pattern=on 2pt off 1.3pt,line width=.62pt] (18,47.39) -- (232,47.39);
\end{scope}
\node[title] at (370,189) {Llama-3.1-8B};
\begin{scope}[shift={(250,98)}]
\fill[figOursBg] (161,0) rectangle (232,58);
\draw[figCardBd,line width=.42pt] (18,0) -- (232,0);
\node[tick,anchor=east] at (15,0) {0};
\draw[figCardBd,line width=.42pt] (18,29) -- (232,29);
\node[tick,anchor=east] at (15,29) {25};
\draw[figCardBd,line width=.42pt] (18,58) -- (232,58);
\node[tick,anchor=east] at (15,58) {50};
\node[metric,anchor=west] at (0,70) {MATH-500 accuracy (\%)};
\node[tick,anchor=east] at (231,70) {Frozen 40.8\%};
\draw[figSlate,dash pattern=on 2pt off 1.3pt] (168,70) -- (181,70);
\foreach \x/\name in {36/Dense,71.5/EWC,107/LoRA,142.5/O-LoRA,178/Two-stage,213.5/Idle-lock}{\node[tick] at (\x,-7.5) {\name};}
\foreach \x/\vOne/\vTwo in {
    36.0/34.8/17.4, 71.5/35.4/16.4, 107.0/39.0/38.2, 142.5/40.2/40.2, 178.0/36.0/14.8, 213.5/38.8/35.4}{
  \fill[figNavy] ({\x+(-11.3)},0) rectangle ({\x+(-0.7000000000000002)},{\vOne*1.16});
  \ifdim \vOne pt=0pt \node[tick,text=figNavy!85!black] at ({\x+(-6)},4.5) {0};\fi
  \fill[figTeal] ({\x+(0.7000000000000002)},0) rectangle ({\x+(11.3)},{\vTwo*1.16});
  \ifdim \vTwo pt=0pt \node[tick,text=figTeal!85!black] at ({\x+(6)},4.5) {0};\fi
}
\draw[black!55,dash pattern=on 2pt off 1.3pt,line width=.62pt] (18,47.33) -- (232,47.33);
\end{scope}
\begin{scope}[shift={(250,0)}]
\fill[figOursBg] (161,0) rectangle (232,58);
\draw[figCardBd,line width=.42pt] (18,0) -- (232,0);
\node[tick,anchor=east] at (15,0) {0};
\draw[figCardBd,line width=.42pt] (18,29) -- (232,29);
\node[tick,anchor=east] at (15,29) {50};
\draw[figCardBd,line width=.42pt] (18,58) -- (232,58);
\node[tick,anchor=east] at (15,58) {100};
\node[metric,anchor=west] at (0,70) {HumanEval pass@1 (\%)};
\node[tick,anchor=east] at (231,70) {Frozen 49.4\%};
\draw[figSlate,dash pattern=on 2pt off 1.3pt] (168,70) -- (181,70);
\foreach \x/\name in {36/Dense,71.5/EWC,107/LoRA,142.5/O-LoRA,178/Two-stage,213.5/Idle-lock}{\node[tick] at (\x,-7.5) {\name};}
\foreach \x/\vOne/\vTwo in {
    36.0/57.3/4.9, 71.5/57.3/5.5, 107.0/50.6/25.6, 142.5/51.2/49.4, 178.0/54.9/14.6, 213.5/48.2/21.3}{
  \fill[figNavy] ({\x+(-11.3)},0) rectangle ({\x+(-0.7000000000000002)},{\vOne*0.58});
  \ifdim \vOne pt=0pt \node[tick,text=figNavy!85!black] at ({\x+(-6)},4.5) {0};\fi
  \fill[figTeal] ({\x+(0.7000000000000002)},0) rectangle ({\x+(11.3)},{\vTwo*0.58});
  \ifdim \vTwo pt=0pt \node[tick,text=figTeal!85!black] at ({\x+(6)},4.5) {0};\fi
}
\draw[black!55,dash pattern=on 2pt off 1.3pt,line width=.62pt] (18,28.65) -- (232,28.65);
\end{scope}
\fill[figNavy] (136,-26) rectangle (144,-19);
\node[metric,anchor=west] at (148,-22.5) {After MATH};
\fill[figTeal] (232,-26) rectangle (240,-19);
\node[metric,anchor=west] at (244,-22.5) {After ZebraLogic};
\end{tikzpicture}%
    \caption{\textbf{Mathematics and code generation on the text-only sequences.}
    Dashed lines mark the frozen scores. A zero indicates that no solution passed the tests.}
    \label{fig:sequential_text}
  \end{figure}
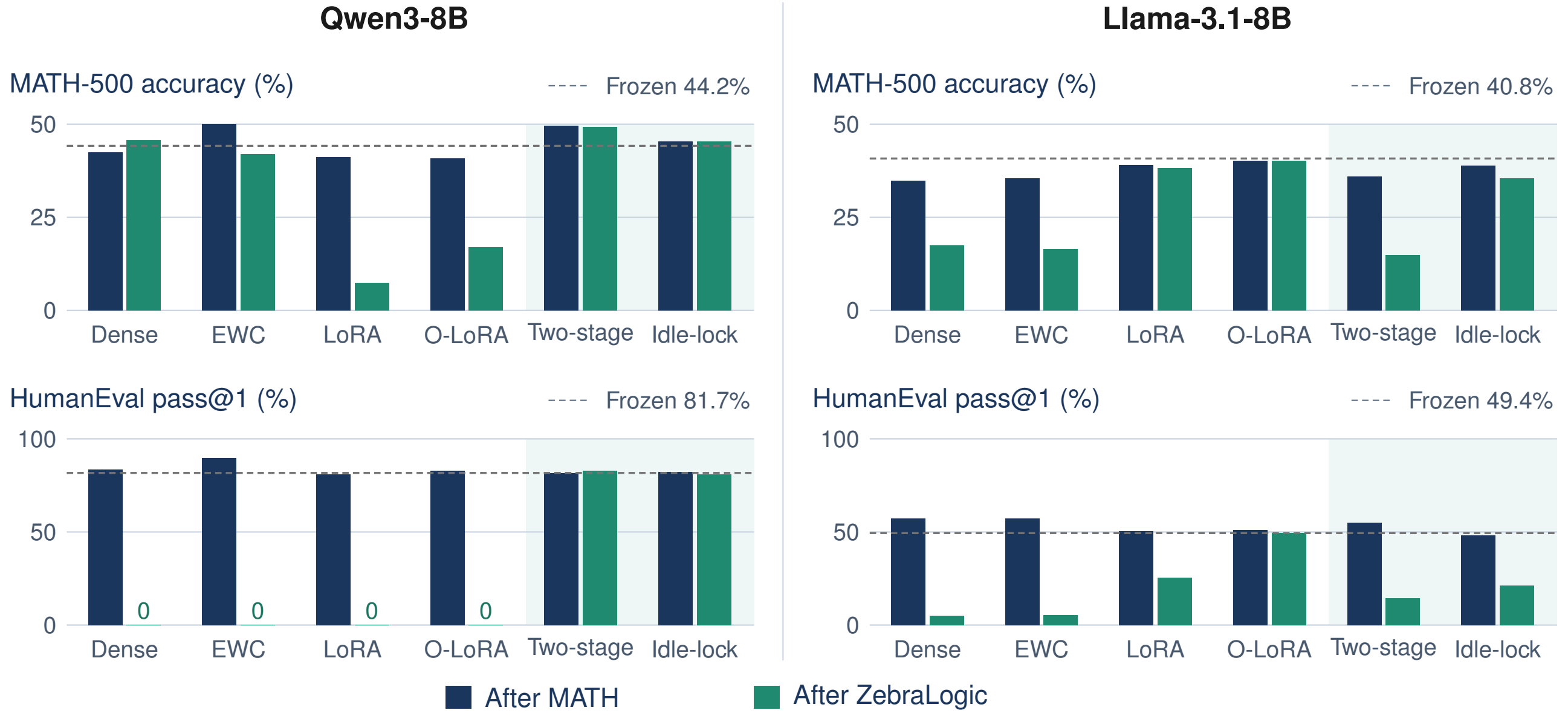%

On Qwen3-8B, Dense Upper-FFN improves on MATH-500 during logic training yet fails every problem on both code benchmarks.
Both \method{} schedules retain code generation and tie for the highest final average accuracy.
Two-stage commit finishes with a higher mathematics score, while idle-based locking yields a higher logic score.

On Llama-3.1-8B, O-LoRA preserves its mathematics score and most of its HumanEval performance.
It also achieves the highest final average accuracy on this checkpoint.

\TabAppStagesText

\subsection{Final Scores across Benchmarks}
\Cref{tab:phase_b_seq} gives the complete evaluations for the sequences in \cref{tab:seq_compact}.
The language modeling and code results capture different effects of adaptation.
For example, O-LoRA on Qwen3.5-4B ends with English and Chinese perplexities close to those of the frozen model, yet no generated program passes the tests.

\TabAppPhaseBSeq

\subsection{Hard Row Locking and Soft Penalties}
An earlier Qwen3.5-4B experiment included MBPP between MATH and ZebraLogic, followed by VSI-Bench.
The soft variants increase the background score of previously selected rows according to their activation in the completed domain, scaled by $\beta$.
Those rows remain eligible for later writes.
Hard locking excludes committed rows from selection, retaining more of the first domain and achieving a substantially higher four-task average than either soft penalty (\cref{tab:app_hard_vs_soft}).
In the main sequences, MBPP is reserved exclusively for off-domain evaluation.

\TabAppHardVsSoft[!htbp]

\clearpage
\section{Single-Domain Adaptation}
\label{app:single}
We reset the model to its pretrained weights before adapting to each domain.
\Cref{tab:phase_b_indep} averages over these independent runs, whereas \cref{tab:zebra} isolates logic training.
\Cref{tab:phase_b_full_qwen4b,tab:phase_b_full_gemma12b,tab:phase_b_full_text8b} give the individual scores.

\TabAppPhaseBIndep

\begin{figure}[!htbp]
    \centering
\begin{tikzpicture}[x=1pt,y=-1pt,
  every node/.style={font=\sffamily\fontsize{8.1}{9}\selectfont,inner sep=0pt},
  heading/.style={text=figNavy,font=\sffamily\bfseries\fontsize{8.8}{10}\selectfont}]
  \node[heading] at (116,0) {(a) ZebraLogic alone};
  \node[heading] at (365,0) {(b) MATH followed by ZebraLogic};
  \draw[figCardBd] (241,-5) -- (241,59);
  \foreach \x/\y/\task/\n/\wrapped/\passed in {
    0/15/HumanEval/164/68/50,0/41/MBPP/257/182/124,
    250/15/HumanEval/164/50/32,250/41/MBPP/257/155/92}{
    \begin{scope}[shift={(\x,\y)}]
      \node[anchor=east] at (48,5) {\task};
      \fill[figCardBg] (53,-4) rectangle (220,14);
      \fill[figAmber] (53,-4) rectangle ({53+167*(\wrapped/\n)},4);
      \fill[figTeal] (53,6) rectangle ({53+167*(\passed/\n)},14);
      \node[anchor=west] at ({56+167*(\wrapped/\n)},0) {\wrapped/\n};
      \node[anchor=west] at ({56+167*(\passed/\n)},10) {\passed/\n};
    \end{scope}
  }
  \fill[figAmber] (105,65) rectangle (113,72);
  \node[anchor=west] at (117,68.5) {Code inside JSON};
  \fill[figTeal] (224,65) rectangle (232,72);
  \node[anchor=west] at (236,68.5) {Passed tests after extraction};
\end{tikzpicture}%
    \caption{\textbf{Code generation immediately after logic training on Qwen3.5-4B.}
    With two-stage commit, no unmodified output passed.
    Bars show the fraction of test items containing a JSON \texttt{code} field and the fraction passing after extraction.}
    \label{fig:mechanism_calib}
  \end{figure}
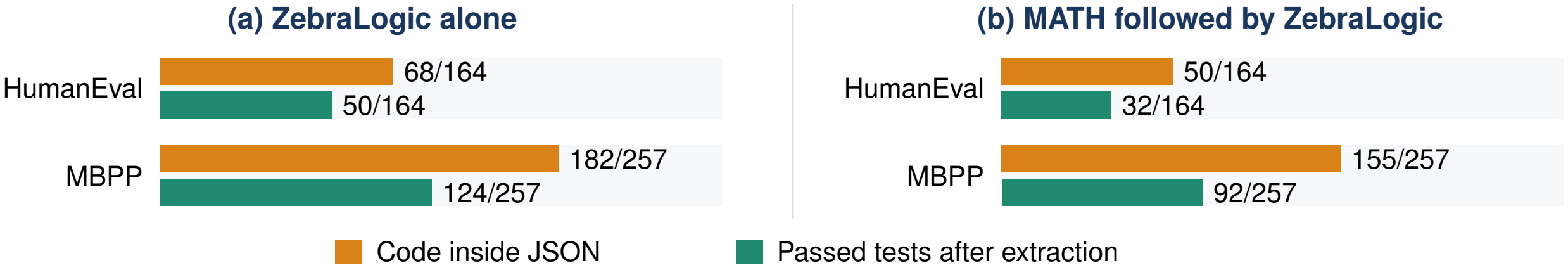

\paragraph{Code execution after logic training.}
After logic training, Qwen3.5-4B with two-stage commit sometimes returns Python inside a JSON object.
We extract the \texttt{code} field and run the original tests without editing the program.
On both HumanEval and MBPP, more than half of the extracted programs pass (\cref{fig:mechanism_calib}).
The change in output format therefore accounts for part of the drop in code accuracy.

\clearpage
\subsection{Qwen3.5-4B and Additional Baselines}
\Cref{tab:phase_b_full_qwen4b} includes the four additional controls from \cref{tab:scope}.
Among the three methods that select upper-FFN rows, \method{} has the lowest mean off-domain forgetting (\cref{tab:phase_b_indep}).
Across MATH and VSI-Bench adaptation, \method{} preserves code generation, instruction following and general knowledge close to Frozen.

\TabAppFullQwenFourB

\clearpage
\subsection{Gemma-3-12B and Text-Only Models}
\TabAppFullGemmaTwelveB

\TabAppFullTextEightB

\clearpage
\subsection{Learning-Rate and Update-Norm Sensitivity}
\label{app:pareto_norm}

Does the size of the update explain differences in retention?
We sweep learning rates on ZebraLogic for Dense Upper-FFN, rank-16 LoRA and two-stage \method{} with a common data order and seed.
We compute the joint Frobenius norm of the gate, up and down updates in FP32, using the merged residual $BA$ for LoRA.

\FigAppParetoNorm[!htbp]

\TabAppParetoNorm[!htbp]

\paragraph{Qwen3.5-4B.}
At the smaller matched norm in group A, \method{} gains more on logic than LoRA and forgets less.
Dense Upper-FFN gains slightly more but loses much of its code accuracy.
Group B uses the \method{} learning rate from \cref{tab:zebra}.
Here \method{} matches the gain of Dense Upper-FFN with less forgetting, while LoRA leads on both measures.
At $10^{-4}$, \method{} achieves the largest logic gain in the sweep while still forgetting less than LoRA at comparable high update norms.

\paragraph{Qwen3-8B.}
Every run falls below Frozen on ZebraLogic.
At matched update norm in group C, \method{} attains the lowest off-domain forgetting and highest IFEval score.
Across both models, matching the update norm still leaves clear differences in retention.

\clearpage
\section{Online Self-Distillation}
\label{app:online}
\subsection{Target Generation and Direct Answers}

We accept a training target when at least six of eight reasoning traces agree on the answer.
Usable target yield is the fraction of stream questions that meet this threshold.
Held-out CoT measures the fraction of 16 fixed questions on which at least six traces agree on the correct answer.
Direct revisit measures final direct-answer accuracy on all 256 stream questions, including those that supplied no target.
We use learning rates of $10^{-5}$ for Dense Upper-FFN and $3\times10^{-4}$ for LoRA.
EWC and \method{} use $10^{-5}$ and $3\times10^{-5}$ respectively, with the rates reversed on Qwen3-8B.
The 95\% $t$-intervals in \cref{tab:phase_c_selfcot} report variation across the three disjoint streams.

\TabAppPhaseCSelfCot

\paragraph{Reasoning and direct answers.}
Across all five checkpoints, \method{} achieves the highest usable target yield and the highest held-out CoT retention, and leads direct revisit on four of five (\cref{tab:phase_c_selfcot}).
Preserving reasoning consensus is critical in a closed loop because subsequent batches rely on the live model to generate training targets.
The Qwen3.5-4B sweep in \cref{app:pareto_selfcot} further examines how the size of the update affects target generation and reasoning retention.

\clearpage
\subsection{High-Confidence Questions on Qwen3.5-4B}
\label{app:targeted_selfcot}

We select 256 GSM8K questions with high agreement among the frozen model's reasoning traces.
Unlike full-stream revisit in \cref{tab:phase_c_selfcot}, direct recovery counts only the 231 questions the frozen model initially missed in direct mode.

\FigAppOnlineDynamics[!htbp]

\paragraph{Variant definitions.}
All variants use a background profile $f^{\text{prose}}$ from English and Chinese prose in the last eight FFNs.
The \emph{soft probe} uses $f^{\text{prose}}+5f^{\text{think}}$, where $f^{\text{think}}$ sums absolute activations from \texttt{<think>} through the answer and is normalized to unit mean per layer.
The traces come from 48 GSM8K and 160 STEM questions disjoint from evaluation.
The \emph{hard guard} uses this same score and excludes the top 10\% of rows by $f^{\text{think}}$ per layer.

Without two-stage commit, we retain all four steps' updates and Adam state, locking up to 64 rows per layer per batch.
After two exploratory steps, two-stage commit takes the highest-energy rows until they cover $60\%$ of write energy or hit the cap.
We restore the other rows, refine the core twice, then lock it and release Adam state.
The cap is 128 rows per layer per batch here and 256 in the five-model study.

\TabAppTargeted[!htbp]

\paragraph{Reasoning and recovery.}
With the prose profile alone, two-stage commit preserves voting accuracy in the final batches.
At the same learning rate and core cap, adding the hard guard more than doubles direct recovery.
The soft probe recovers the most initial errors at the rates tested but retains much more optimizer state.
For the prose-only variant without two-stage commit, caching targets before training raises recovery to $77.49\%$ on the same errors at the same learning rate.
Without reasoning calibration, the live model supplies fewer usable targets as training proceeds (\cref{fig:phase_c_selfcot}).

\paragraph{Longer supervised streams.}
In a separate experiment on MMLU auxiliary questions, we average over three disjoint streams of 64 batches.
At $3\times10^{-4}$, two-stage commit with $Q=128$ achieves $91.60\%$ revisit accuracy with a $370.6$\,MiB delta and no residual Adam state.
Retaining all writes improves recall but raises English perplexity by $7.06$ instead of $0.78$.

\clearpage
\subsection{Learning-Rate and Update-Norm Sensitivity}
\label{app:pareto_selfcot}

Does the final update norm predict whether a model continues to generate supervision?
We sweep learning rates for Dense Upper-FFN, rank-16 LoRA and two-stage \method{} with $Q=256$ on Qwen3.5-4B.
We use the first GSM8K stream in \cref{tab:phase_c_selfcot} and fix the seed and sampling schedule.
We measure the final FFN update norm as in \cref{app:pareto_norm}.
To match the two \method{} norms in \cref{tab:app_pareto_selfcot}, we interpolate each baseline's learning rate on a log--log scale and run it at the resulting rates.

\FigAppParetoSelfCot[!htbp]

\TabAppParetoSelfCot[!htbp]

\paragraph{Matched update norms.}
At the smaller norm in group A, all three methods generate targets in every batch.
Group B uses the \method{} learning rate from \cref{tab:online_retention}.
Here Dense Upper-FFN and \method{} finish with nearly identical update norms.
Dense Upper-FFN accepts five targets in the first batch and none thereafter, while \method{} continues to update in every batch.
With a lower learning rate, LoRA also preserves held-out consensus in both groups, while \method{} yields more usable targets in both groups and higher direct revisit in group B.

\paragraph{Larger updates.}
At $10^{-4}$ ($\|\Delta\theta\|_F = 1.912$), \method{} supplies targets in every batch and matches Frozen on held-out consensus despite a larger update norm than any baseline run (\cref{fig:app_pareto_selfcot}).
By contrast, Dense Upper-FFN drops to 0.0\% held-out consensus above $\|\Delta\theta\|_F \approx 0.44$ and LoRA drops to 0.0\% above $0.76$.

\paragraph{Target yield and direct revisit.}
Across all 19 runs, \method{} occupies every non-dominated point on both empirical frontiers, attaining the highest usable target yield with top held-out consensus at $10^{-5}$ and the sole Pareto-optimal points for direct revisit versus held-out consensus at $3\times10^{-6}$ and $3\times10^{-5}$.

\clearpage
\section{Memory and Runtime}
\label{app:efficiency}
\subsection{Peak Memory and Update Time}

Peak memory in \cref{tab:cost,tab:phase_d_vram} includes the resident checkpoint.
We time Dense Upper-FFN, EWC, LoRA and two-stage \method{} on one 96\,GiB PPU using a fixed batch of 16 MATH problems.
After one warm-up, each of three runs starts from the pretrained weights with a fresh optimizer.
Timing includes encoding and four updates over the exact same tokenized batch across all methods for each model.
We measure Full SFT memory and CPU-offloaded reruns separately.

\TabAppPhaseDVram

\FigAppPhaseDEff[!htbp]

In the single stream in \cref{fig:phase_d_eff}c, locking releases optimizer slots immediately.
From batch 32 to 128, Adam moments shrink from 3,757.6 to 2,627.2\,MiB as persistent updates grow from 1,053.3 to 1,077.7\,MiB.

\subsection{Gradients on a Fixed Core}
We isolate the cost of computing FFN weight gradients in a separate set of trials on the same MATH batch (\cref{tab:grad_cost}).
We interleave the two on-device implementations after one warm-up per model and restore pretrained weights before each trial.
All trials select the same core for a given model.
We compute relative throughput gains from the unrounded medians within this comparison.

The first step computes full weight gradients in both implementations.
Once the core is fixed, we can skip activation scoring and gather the selected coordinates before forming the weight gradients.
Selecting $q$ of $m$ hidden units reduces the multiply-adds in these products to $q/m$ of the original count.
The forward pass and input gradients remain dense, while peak memory is governed by the initial exploratory step.
At 27B, this sparse refinement backward pass raises throughput by 25.3\% over on-device full-matrix refinement and by $15.8\times$ over host gradient accumulation (\cref{tab:grad_cost}).

\TabAppGradCost

\subsection{State at Domain Boundaries}
\Cref{tab:seq_memory} reports the storage cost at the end of the same supervised sequences as \cref{tab:phase_b_seq}.
Two-stage commit retains the changes to the selected rows and releases all optimizer moments after each domain.
Idle-based locking keeps optimizer moments for rows that remain eligible for updates.
The measurements in \cref{fig:phase_d_eff}c come from a separate run that releases each slot as soon as its row locks.

\TabAppSeqMemory[!htbp]

\end{document}